\documentclass[hidelinks,onefignum,onetabnum]{siamart251216}

\usepackage{lipsum}
\usepackage{amsfonts}
\usepackage{graphicx}
\usepackage{epstopdf}
\usepackage{algorithmic}
\usepackage{amsopn}
\usepackage{multirow}%
\usepackage{amsmath,amssymb}%
\usepackage{mathrsfs}%
\usepackage{subfig}%
\usepackage[title]{appendix}%
\usepackage{xcolor}%
\usepackage{textcomp}%
\usepackage{manyfoot}%
\usepackage{booktabs}%
\usepackage{enumitem}%
\usepackage{algorithm}%
\usepackage{todonotes}%
\usepackage{listings}%
\usepackage{graphicx}%
\usepackage{tikz}%
\usepackage{bbold}%
\usepackage{url}%
\usepackage{tikz-3dplot}%
\usetikzlibrary{arrows.meta,positioning,calc,backgrounds}%
\newcommand{\1}{\mathbb{1}}

\newcommand{\AEE}{\text{AEE}}
\newcommand{\argmax}{\mathsf{argmax}}

\newcommand{\bbl}{\begin{block}}
\newcommand{\ebl}{\end{block}}
\newcommand{\bc}{\begin{center}}

\newcommand{\bea}{{\begin{align}}}
\newcommand{\beq}{\begin{equation}}
\newcommand{\beqa}{\begin{eqnarray}}
\newcommand{\bi}{\begin{itemize}}
\newcommand{\bu}{\bold{u}}
\newcommand{\bitem}{\begin{itemize}}
\newcommand{\bpm}{\begin{pmatrix}}      
\newcommand{\BV}{\tmop{BV}}

\newcommand{\C}{C}
\newcommand{\Cal}{\text{cal}}
\newcommand{\Cyl}{\text{Cyl}}

\newcommand{\cur}{\text{cur}}

\newcommand{\ddiv}{\tmop{div}}

\newcommand{\dist}{\mathrm{dist}}

\newcommand{\ec}{\end{center}}
\newcommand{\eea}{{\end{align}}}
\newcommand{\eeq}{\end{equation}}
\newcommand{\eeqa}{\end{eqnarray}}
\newcommand{\ei}{\end{itemize}}

\newcommand{\id}{\mathrm{id}}

\newcommand{\eitem}{\end{itemize}}

\newcommand{\epm}{\end{pmatrix}}

\newcommand{\F}{\mathcal{F}}

\newcommand{\GG}{\mathcal{G}}

\newcommand{\Int}{\text{Int}}

\newcommand{\Leb}{\mathcal{L}}

\newcommand{\M}{\mathcal{M}}

\newcommand{\PMVF}{\text{PMVF}}

\newcommand{\Prob}{\mathcal{P}}
\newcommand{\prob}{\text{prob}}

\newcommand{\R}{\mathbb{R}}

\newcommand{\T}{\mathcal{T}}
\newcommand{\tm}[1]{}

\newcommand{\tmop}[1]{\ensuremath{\operatorname{#1}}}

\newcommand{\tr}{\mathsf{tr}}

\newcommand{\veps}{\varepsilon}

\newcommand{\zeros}{{0}}

\newcommand{\borel}{\mathcal{B}}

\newcommand{\LL}{{\mathcal{L}}}

\newcommand{\bpf}{\begin{proof}}
\newcommand{\epf}{\end{proof}}

\newcommand{\be}{\begin{enumerate}}
\newcommand{\ee}{\end{enumerate}}

\newcommand{\eps}{\veps}

\newcommand{\downto}{\searrow}

\DeclareMathOperator{\softmax}{softmax}

\DeclareMathOperator{\sgn}{sgn}
\DeclareMathOperator{\MC}{MC}
\DeclareMathOperator{\OEE}{OE}

\usepackage{soul}

\definecolor{oceangreen}{RGB}{0,57,74}
\definecolor{oceangreen-90}{RGB}{0,73,90}
\definecolor{oceangreen-80}{RGB}{0,90,107}
\definecolor{oceangreen-70}{RGB}{17,107,123}
\definecolor{oceangreen-60}{RGB}{60,126,142}
\definecolor{oceangreen-50}{RGB}{93,146,160}
\definecolor{oceangreen-40}{RGB}{126,168,178}
\definecolor{oceangreen-30}{RGB}{157,188,198}
\definecolor{oceangreen-20}{RGB}{189,210,216}
\definecolor{oceangreen-10}{RGB}{222,233,236}
\definecolor{red-lightest}{RGB}{233,191,173}
\definecolor{red-light}{RGB}{227,32,50}
\definecolor{red-medium}{RGB}{182,22,32}
\definecolor{red-dark}{RGB}{126,20,24}
\definecolor{orange-lightest}{RGB}{240,205,178}
\definecolor{orange-light}{RGB}{236,117,4}
\definecolor{orange-medium}{RGB}{202,81,25}
\definecolor{orange-dark}{RGB}{129,53,18}
\definecolor{yellow-lightest}{RGB}{236,217,186}
\definecolor{yellow-light}{RGB}{251,186,0}
\definecolor{yellow-medium}{RGB}{191,134,21}
\definecolor{yellow-dark}{RGB}{117,83,17}
\definecolor{green-lightest}{RGB}{219,215,187}
\definecolor{green-light}{RGB}{149,187,12}
\definecolor{green-medium}{RGB}{126,133,37}
\definecolor{green-dark}{RGB}{50,89,74}
\definecolor{turquoise-lightest}{RGB}{205,219,216}
\definecolor{turquoise-light}{RGB}{59,178,160}
\definecolor{turquoise-medium}{RGB}{36,143,133}
\definecolor{turquoise-dark}{RGB}{0,90,91}
\definecolor{ocean-lightest}{RGB}{198,220,226}
\definecolor{ocean-light}{RGB}{0,174,198}
\definecolor{ocean-medium}{RGB}{0,145,167}
\definecolor{ocean-dark}{RGB}{0,97,122}
\definecolor{cyan-lightest}{RGB}{195,217,229}
\definecolor{cyan-light}{RGB}{60,169,213}
\definecolor{cyan-medium}{RGB}{0,131,173}
\definecolor{cyan-dark}{RGB}{0,87,119}
\definecolor{blue-lightest}{RGB}{195,217,236}
\definecolor{blue-light}{RGB}{111,165,206}
\definecolor{blue-medium}{RGB}{0,105,163}
\definecolor{blue-dark}{RGB}{0,70,114}
\definecolor{gray-cold-lightest}{RGB}{215,223,228}
\definecolor{gray-cold-light}{RGB}{191,203,213}
\definecolor{gray-cold-medium}{RGB}{140,157,171}
\definecolor{gray-cold-dark}{RGB}{87,105,120}
\definecolor{gray-neutral-lightest}{RGB}{226,228,228}
\definecolor{gray-neutral-light}{RGB}{208,208,210}
\definecolor{gray-neutral-medium}{RGB}{156,157,160}
\definecolor{gray-neutral-dark}{RGB}{100,100,102}
\definecolor{gray-warm-lightest}{RGB}{237,236,227}
\definecolor{gray-warm-light}{RGB}{218,214,203}
\definecolor{gray-warm-medium}{RGB}{162,159,145}
\definecolor{gray-warm-dark}{RGB}{118,115,105}
\definecolor{blue-icy}{RGB}{103,148,150}

\newcommand{\firstcol}[1]{\begin{columns}[T]\begin{column}{#1}}

\newcommand{\lastcol}{\end{column}\end{columns}}

\usepackage{pgfplots}
\pgfplotsset{compat=1.13}
\usepgfplotslibrary{fillbetween}

\newlength{\logoheightinline}
\newcommand{\helm}[1]{}
\newcommand{\hamb}[1]{}

\ifpdf
  \DeclareGraphicsExtensions{.eps,.pdf,.png,.jpg}
\else
  \DeclareGraphicsExtensions{.eps}
\fi

\newsiamremark{remark}{Remark}
\newsiamremark{hypothesis}{Hypothesis}
\crefname{hypothesis}{Hypothesis}{Hypotheses}
\newsiamthm{claim}{Claim}
\newsiamremark{fact}{Fact}
\crefname{fact}{Fact}{Facts}

\headers{Young measures for sublabel-accurate  lifting methods 
}{Johannes Bostelmann, Sofie Saier, and Jan Lellmann}

\title{Young measures for sublabel-accurate lifting methods
beyond TV regularization}

\author{
Johannes Bostelmann\thanks{Institute of Mathematics and Image Computing,
University of Luebeck, 23562 Lübeck, Germany
(\email{johannes.bostelmann@uni-luebeck.de},
\email{sofie.saier@uni-luebeck.de},
\email{jan.lellmann@uni-luebeck.de})}
\and
Sofie Saier\footnotemark[1]
\and
Jan Lellmann\footnotemark[1]
}
\usepackage{amsopn}%

\ifpdf
\hypersetup{
  pdftitle={Young Measures for Sublabel-Accurate Lifting Methods beyond TV Regularization},
  pdfauthor={J. Bostelmann, S. Saier, and J. Lellmann}
}
\fi

\begin{document}

\maketitle
\begin{abstract}
We investigate the use of Young measures in functional lifting for solving non-convex problems. 
In many cases, non-convex problems can be convexified by reformulating them in a higher-dimensional space. 
We propose lifting original integral-type energies into the space of Young measures by maximizing the residual of a generalized Hamilton-Jacobi equation. We prove that this lifting agrees with the original energy on graph measures and discuss the conditions under which this lifted energy behaves linearly. We implement this formulation to address the non-convex task of optical flow estimation/image registration. We show that our parametrization can achieve accurate solutions below the label spacing that often concentrate on the graph of a function, and discuss the corresponding discretization scheme. 
\end{abstract}



\section{Introduction}\label{sec1}

Convex optimization is a well-established field that often enables the computation of global minimizers. For nonconvex problems, which are common in variational image processing and computer vision, this can be significantly more challenging. Local optimization techniques such as gradient descent, Adam, BFGS, and Newton methods are widely used for their efficiency and speed~\cite{ruder2017overviewgradientdescentoptimization}. However, such methods do not fully explore the search space, often require smooth derivatives, and are prone to getting trapped in local minima~\cite{venter2010review}. As such, these methods require proper initialization and carefully tuned models to succeed. 

\begin{figure}[tbp]
    \centering
    \subfloat[reference]{
    \includegraphics[height=50pt,width=0.3\linewidth]{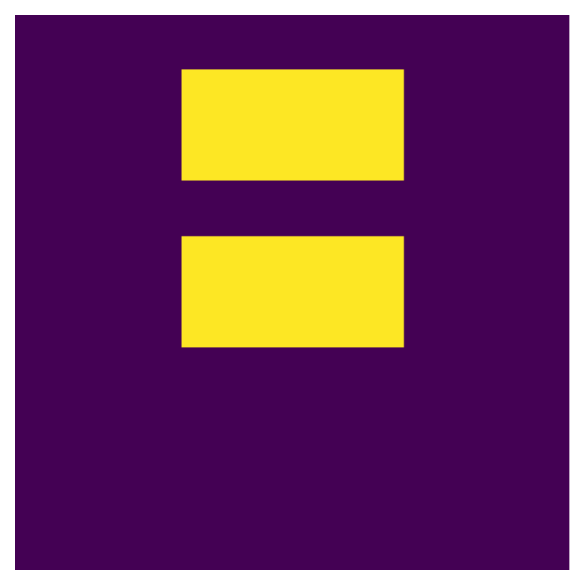}   } 
    \subfloat[template]
    {\includegraphics[height=50pt,width=0.3\linewidth]{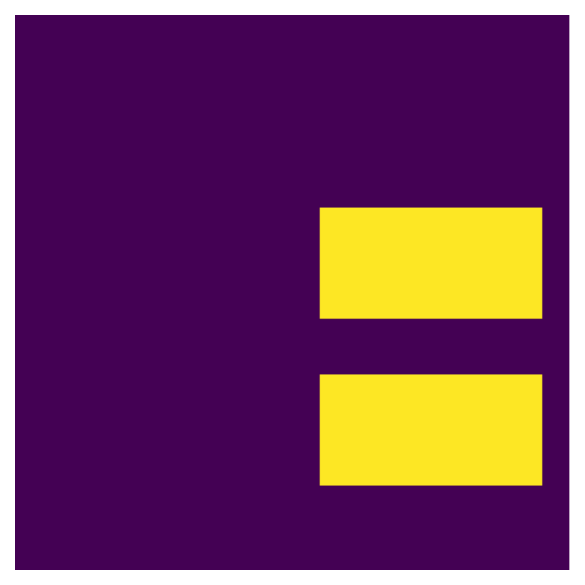}  }
    \subfloat[difference image]{
    \includegraphics[height=50pt,width=0.3\linewidth]{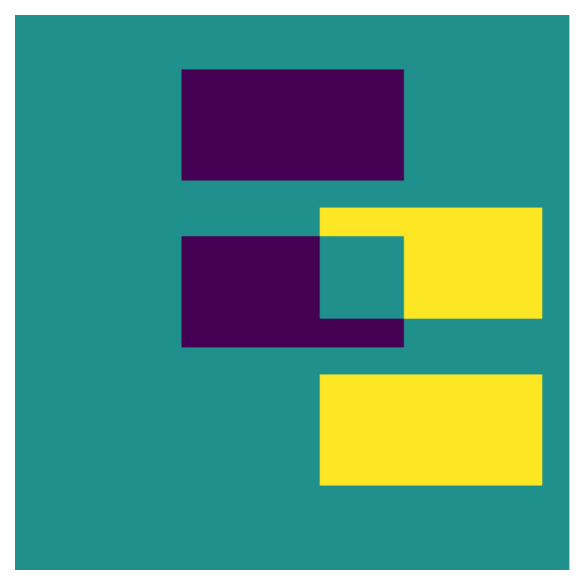}}\\
    \subfloat[deformed template (SyN)]{
    \includegraphics[height=50pt,width=0.3\linewidth]{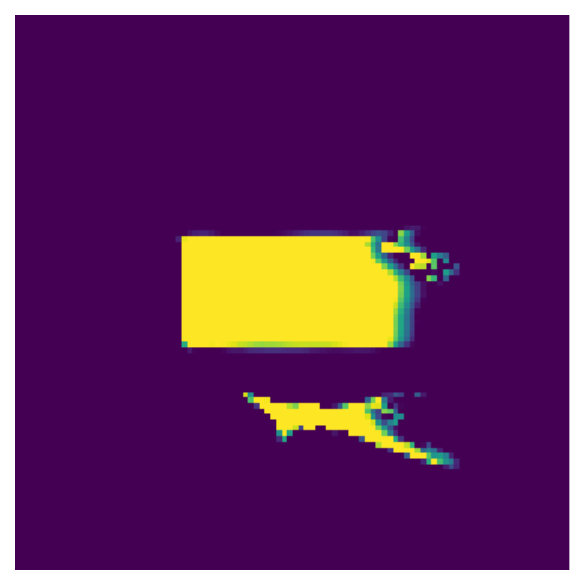}   } 
    \subfloat[deformation (SyN)]
    {\includegraphics[height=50pt,width=0.3\linewidth]{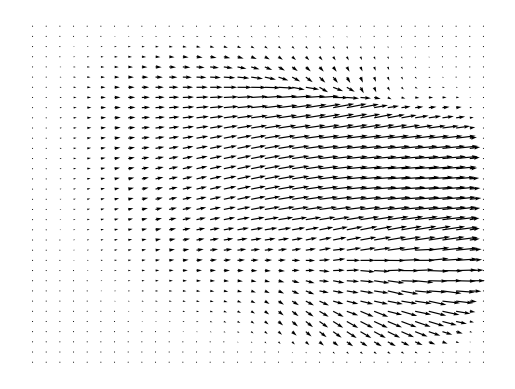}  }
    \subfloat[difference (SyN)]{
    \includegraphics[height=50pt,width=0.3\linewidth]{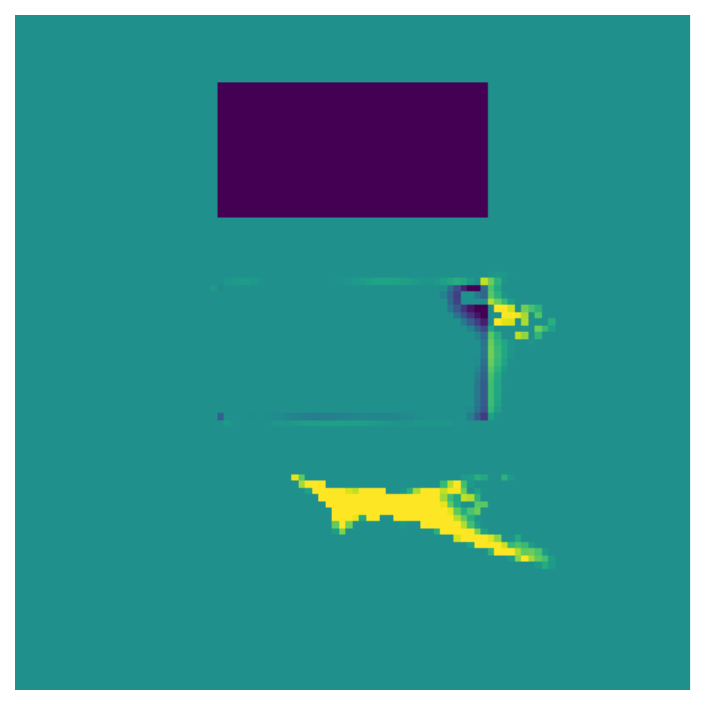}}\\
    \subfloat[deformed template (ours)]{
    \includegraphics[height=50pt,width=0.3\linewidth]{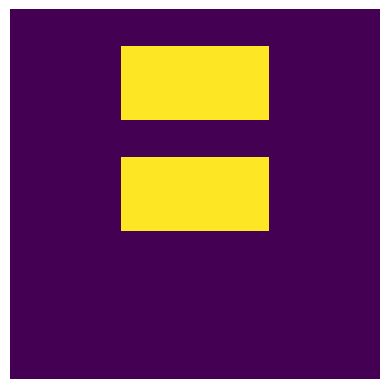}} 
    \subfloat[deformation (ours)]
    {\includegraphics[height=50pt,width=0.3\linewidth]{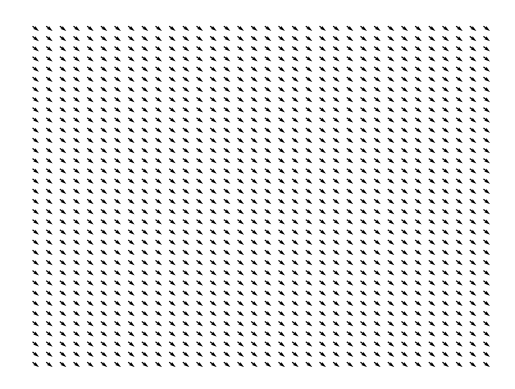}  }
    \subfloat[difference (ours)]{
    \includegraphics[height=50pt,width=0.3\linewidth]{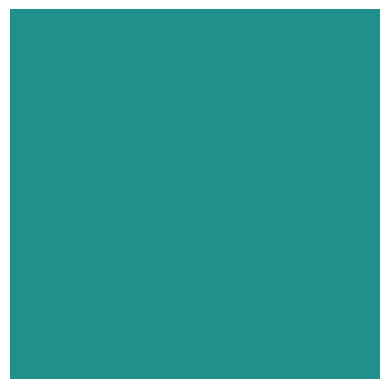}}\\

    \caption{Finding a general \emph{non-rigid} deformation $\phi$ that aligns image data in the template image (b) to the reference image (a) is a surprisingly difficult problem in image analysis:    
    In this example, the ``intuitive'' solution is a simple translation; however,
    the missing small-scale texture makes this a difficult and highly under-determined image registration problem.
    Local registration methods such as SyN~\cite{avants2008symmetric}
    can get stuck in a local minimum (middle) and erroneously align the lower reference rectangle with the incorrect upper template rectangle. In contrast, lifting the optimization problem into the space of Young measures and collapsing the lifted solution back to a function nearly perfectly aligns the images (bottom). In this example, the regularizer consists of the squared $\LL^2$ norm of the derivative $\|D(\phi-\id)\|_{\LL^2}^2$.
    }  
    \label{fig:motivating-example}
\end{figure}

Current relaxation approaches lift the original problem into a higher-dimensional setting where such local minima disappear by enforcing a parametrization that methodically explores the search space in a more global manner. This enables a form of ``tunneling'' through the range, often arriving at a near-global optimum (Fig.~\ref{fig:motivating-example}), while retaining the appeal of local optimization techniques. By carefully formulating regularization terms that incorporate derivative information in the \emph{lifted domain}, smoothness priors can be incorporated, enabling these methods to handle ill-posed problems as well. 

In the context of \emph{lifting} variational problems with one-dimensional range, this leads to the so-called calibration method~\cite{pock2010global}. Generalizations for a multidimensional range include lifting functions to currents \cite{mollenhoff2019lifting} or probability-measure-valued functions (\PMVF s) \cite{lellmann2013total}.
In this work, we investigate the concept of \emph{Young measures}~\cite{young1942generalized} for functional lifting, also addressing the multidimensional range. This combines the geometrically motivated viewpoint of current-based lifting with the more accessible, computationally easier \PMVF-style formulation in terms of probability measures.

Our approach is particularly well-suited to problems of the following structure: Let the image domain $\Omega \subset \R^n$ be an \emph{open and bounded} set and the range $\Gamma \subset \R^k$ be \emph{convex} and \emph{compact} with $C^1$ boundary $\partial \Gamma$. Given some function $g: \Omega \times \Gamma \times \R^{k \times n} \to \R$ so that $x \mapsto g(x,u(x),Du(x))$ is measurable for every $u \in C^1(\Omega,\Gamma)$, we consider the variational problem
\begin{align} 
    \inf_{u \in C^1(\Omega,\Gamma)} f(u), & \quad f(u):=\int_\Omega g(x,u(x), Du(x)) \; dx. \label{eq:orig_prob}
\end{align}
Note that since the integrand $g$ can be nonconvex, this formulation also includes nonconvex problems. This general setting encompasses many variational formulations arising in inverse problems and image processing, including 
image denoising, stereo disparity estimation, and image registration with pointwise data terms.

We employ the correspondence between a function and its function graph by assigning to each function a graph measure on $\Omega \times \Gamma$ concentrated on its function graph. We can embed these measures in the vector space $\M(\Omega \times \Gamma, \borel(\Omega \times \Gamma))$, where  $\Omega \times \Gamma$ is equipped with its Borel $\sigma$-algebra $\borel(\Omega \times \Gamma)$.
An even smaller convex superset of these graph measures is given by the \emph{convex set} of \emph{Young measures} \cite{buttazzo2014variational}, see Section~\ref{sec:young} for the full definition. We define the corresponding lifted problem on this set, which we denote by $A$.

In order to extend the energy to this set, we take the supremum over continuously differentiable and compactly supported vector fields $p\in C_c^1(\Omega \times \Gamma, \R^n)$ 
to define the inf-sup problem
\begin{align}
    \inf_{\mu \in A} &\F(\mu),\nonumber\\
    &\F(\mu) := \sup_{p \in C_c^1(\Omega \times \Gamma, \R^n)} \left\{ \int_{\Omega \times \Gamma} -\ddiv_x p(x,y) -g^*(x,y,D_yp(x,y)) \; d\mu(x,y)\right\}, \label{eq:lifted_prob}
\end{align}
where the derivatives of $p$ have to be understood as one-sided on the boundary $\partial \Gamma$. 
In this expression, $g^*$ denotes the convex conjugate of $g$ with respect to the last component, which takes the value of the Jacobian $Du(x)$ in the original problem.
In the following, we will refer to the Young measures $\mu$ as the \emph{primal} variables and the vector fields $p$ as the \emph{dual} variables.

The functional $\F$ is defined as the supremum of a linear expression in $\mu$, so $\F$ is convex. Therefore, if solutions of \eqref{eq:lifted_prob} can be related to solutions of the original problem \eqref{eq:orig_prob}, this provides a way to replace the original nonconvex problem by a much easier convex one. 
The main reason of choosing $\F$ this way, is to ensure the agreement with $f$ on graph measures:
\begin{align}
    f(u) = \F(\mu_u).
\end{align}
We will explore in Section~\ref{sec4} under which conditions this agreement can be guaranteed and the additional structure of $\F$.

Due to the proximity of lifting techniques to segmentation approaches, where $\Gamma$ is a finite set of class labels, the nodes that discretize the range $\Gamma$ are also denoted as \emph{labels} in the literature; see \ref{sec:measure_param} for a more detailed discussion. If the lifting approach can generate solutions whose accuracy lies significantly below the label spacing, they are referred to as \emph{sublabel-accurate}.
If the solution in the lifted setting is in a one-to-one correspondence with a function of the original problem, this solution is said to be \emph{integral}, again due to the proximity to the idea of relaxing \emph{integer} linear programs in the field of combinatorial optimization. 

\section{Related Work}
Relaxing problems by embedding them into a larger space has been used for combinatorial problems, including NP-complete problems such as Integer Linear Programming, since the 1950s \cite{agmon54}. Applications toward image segmentation were subsequently studied, including \cite{hansen2002relaxation, komodakis2007approximate, schoenemann2009curvature, alberti2003calibration,pock2009convex}.  
The authors of \cite{pock2010global} proposed to convexify scalar-valued variational problems with a possibly non-convex data term by lifting to a higher-dimensional space of calibrations; see \cite{harvey1982calibrated} for a broader geometric background. These methods were applied and further investigated in \cite{bouchitte2018duality}. 
The authors of \cite{mora2002calibration,strekalovskiy2014convex} investigated relaxations of vectorial problems.
In \cite{mollenhoff2016sublabel}, these approaches were extended to sublabel-accurate methods. 
An even more accurate parametrization using a polynomial lifting approach was developed in \cite{bauermeister2023functional}.
The authors of \cite{mollenhoff2019lifting} extended the scalar-valued case by embedding possible vector-valued functions into the space of currents and allowing for polyconvex regularization terms, building on tools in geometric measure theory \cite{federer1974real}.  These general current settings, however, lack results showing the existence of minimizers \cite{mollenhoff2019lifting}.

Most similar to our approach, \cite{lellmann2013total, Vogt2020} developed a lifting via probability measures and extended the models to a manifold-valued setting, with applications to diffusion tensor imaging and phase unwrapping.
In a discretized setting, these methods are closely related to graphical models and Markov Random Fields~\cite{ishikawa2003exact, komodakis2007approximate,komodakis2008beyond, zach12}.

Especially for a class of separable regularizers, the structure of product label spaces has been exploited in the works of \cite{goldluecke2013tight} and \cite{ye2023cutting}.
Young measures \cite{young1942generalized} were developed to guarantee generalized solutions in terms of measures to a wide class of variational problems. By the fundamental theorem of Young measures \cite{ball2005version}, the limiting behavior of many sequences of functions can be captured by a Young measure. Subsequently, these measures were applied in PDEs \cite{tartar1979compensated,diperna1987oscillations}, optimal control theory \cite{matache2003higher,pogodaev2016optimal}, and variational problems \cite{carstensen2000numerical}.

We identify that existing relaxation methods for variational problems have the following issues:
\begin{itemize}
    \item The calibration method in \cite{pock2010global} and many similar methods are developed only for a one-dimensional range~$\Gamma$ and are difficult to generalize to higher dimensions. This is problematic for tasks such as image registration, where a vector field must be determined. 
    \item Current-based formulations effectively represent not only the lifted function graph itself but also its orientation. This requires numerically dealing with vector fields in $C\left(\Omega \times \Gamma, \R^{\binom{n+k}{n}}\right)$, 
    which quickly becomes high-dimensional and requires working with orientation maps. 
    \item Finally, methods for numerically solving the lifted problem typically rely on computing a projection operator onto the feasible set, for example by using \cite{chambolle2011first}.
        In general, no closed-form expression is known for the common operators \cite{mollenhoff2019lifting}. Instead, the constraints are typically satisfied only at sampled points $(x_i,y_i) \in \Omega \times \Gamma$ by using expensive epigraphical projections \cite{chierchia2012epigraphical,laude2016sublabel}, either on a finer grid or randomly \cite{ye2023cutting}.
\end{itemize} 
Most closely related to our approach is the setting of probability measure-valued functions (\PMVF s) \cite{lellmann2013total,vogt2018measure}. In their work, the graph of the underlying function is represented by a \PMVF\, that is a Dirac measure at every point. Such functions can be interpreted as Young measures of the form \eqref{eq:Measureset} on the product space $\Omega \times \Gamma$ and vice versa (Section \ref{sec:connection}).
\section{Contribution}
In order to address these issues, we present a method for lifting non-convex problems of the form \eqref{eq:orig_prob} with a non-scalar domain and non-scalar range:

\begin{itemize}
    \item We introduce a formulation based on Young measures for lifting nonconvex variational problems into a higher-dimensional convex setting. This links the previous setting of \PMVF s and currents more closely and yields a proof of the existence of minimizers in our lifted setting. We show that the original functional agrees with our lifted representation 
    $\F$~\eqref {eq:lifted_prob} under weak conditions.
    This demonstrates that including \emph{orientation}, as done in the setting of currents \cite{mollenhoff2019lifting}, is often not necessary. For a multidimensional range~$\Gamma$, our approach does not require orientation maps yet still exactly represents the original energy. 
    
    \item  Most previous approaches arrive at a fully linear term in the lifted energy, which in general
    includes a kind of specific dual pairing, and absorbs the nonlinearity of $g^*$ completely into the constraint set of the feasible dual variables. In contrast, we keep the non-linearity explicitly inside the integrand of the lifted energy. Except for boundary conditions, this makes the method unconstrained in the dual variables $p$, allowing us to construct an optimization method free of expensive projections. 
    
    An appealing by-product is that the proposed lifting technique can be more effortlessly integrated into recent neural architectures. Moreover, its formulation is arguably simpler and establishes a connection to Hamiltonian mechanics~(Section~\ref{sec:Hamiltonian}).  
    
    These advantages come at a numerical cost: While our lifted continuous energy remains convex, the discretized problem is nonconvex–nonconcave in the optimization parameters; see Section~\ref{sec:measure_param}.
    \item To demonstrate the practical viability of the approach, we introduce and discuss discretization schemes for the Young measures $\mu$ (Section~\ref{sec:measure_param}) and dual potentials $p$ (Section~\ref{sec:vecfield_param}). We apply this method to optical flow estimation on the Sintel dataset~\cite{Butler:ECCV:2012} and compare it with \cite{ye2023cutting} on the Middlebury dataset \cite{baker2011database}, achieving sublabel-accurate and near-integral solutions.
\end{itemize}
Compared with the previous setting of \PMVF s, we argue that our formulation is analytically  easier and allows us to 
    prove agreement on integral solutions (Lemma~\ref{lemma:1}), the linear behavior of the lifted energy on the convex hull of ($C^1$-)graph measures (Lemma~\ref{lemma:lifting-equality}), and the existence of minimizers (Lemma~\ref{lemma:minimizers}). 
\section{Theoretical Formulation}\label{sec4}
\subsection{Introduction to Young measures}\label{sec:young}
\begin{figure}[tbp]
    \centering
\begin{tikzpicture}
  \begin{axis}[
      axis lines = middle,
      xlabel = {$\Omega$},
      ylabel = {$\Gamma$},
      domain = -1.2*pi:1.2*pi,
      samples = 300,
      enlargelimits = true,
      width = 12.5cm,
      height = 6.4cm,
      xmin = -4.6, xmax = 4.6,
      ymin = -2.2, ymax = 3.2,
      xtick = \empty,
      ytick = \empty,
      clip = false,
      axis line style = {black},
      xlabel style = {below right},
      ylabel style = {above left},
    ]

    \addplot[name path=irreg, draw=none, domain=-1.2*pi:1.2*pi] {sin(deg(x)) + 0.3*cos(deg(3*x))};

    \addplot[name path=upper, draw=none, domain=-1.5:1.5] {sin(deg(x)) + 0.3*cos(deg(3*x)) + abs(x*x-2.25)};
    \addplot[name path=lower, draw=none, domain=-1.5:1.5] {sin(deg(x)) + 0.3*cos(deg(3*x)) - abs(x*x-2.25)};

    \addplot[name path=upper2, draw=none, domain=2:2.7] {sin(deg(x)) + 0.3*cos(deg(3*x)) + 2};
    \addplot[name path=lower2, draw=none, domain=2:2.7] {sin(deg(x)) + 0.3*cos(deg(3*x)) - 2};
    \addplot[
      orange!40,
      opacity=0.6,
    ] fill between[
      of=upper and lower,
    ];

    \addplot[teal, thick, domain=-1.7*pi:1.7*pi] {sin(deg(x/3)) + 0.3*cos(deg(x))};

    \addplot[dashed, red, thick, domain=-1.16:1.36] {sin(deg(x/3)) + 0.3*cos(deg(x))};

    \draw[dashed, red] (axis cs:-1.16,0) -- (axis cs:-1.16,{sin(deg(-1.16)) + 0.3*cos(deg(3*-1.16))});
    \draw[dashed, red] (axis cs:1.36,0) -- (axis cs:1.36,{sin(deg(1.36)) + 0.3*cos(deg(3*1.36))});

    \filldraw[red] (axis cs:-1.16,{sin(deg(-1.16)) + 0.3*cos(deg(3*-1.16))}) circle (1pt);
    \filldraw[red] (axis cs:1.36,{sin(deg(1.36)) + 0.3*cos(deg(3*1.36))}) circle (1pt);
    \draw[red] (axis cs:-1.16,0) -- (axis cs:1.36,0);

    \node[teal!70!black, anchor=west] at
      (axis cs:3.1,1.2) {$\mathcal{G}(u)$};

    \node[orange!60!black, anchor=west] at
      (axis cs:1.0,3.15) {$B \subset \Omega \times \Gamma$};

    \node[red!75!black, anchor=north] at
      (axis cs:0,-0.22)
      {$\pi_{x}\bigl(B\cap \mathcal{G}(u)\bigr)$};

    \node[red!75!black, anchor=south east] at
      (axis cs:1.15,0.55)
      {$B\cap \mathcal{G}(u)$};
  \end{axis}
\end{tikzpicture}
\caption{We can assign to each function $u: \Omega \to \Gamma$ a Young measure $\mu_u$ on $\Omega \times \Gamma$ in the following way: We define $\mu_u(B)$ by intersecting the shaded area $B \subset \Omega \times \Gamma$ 
with the graph of $u$ (dashed red line) and measure the length of its projection onto $\Omega$ (red horizontal line) using the Lebesgue measure.} 
    \label{fig:measure_def}
\end{figure}
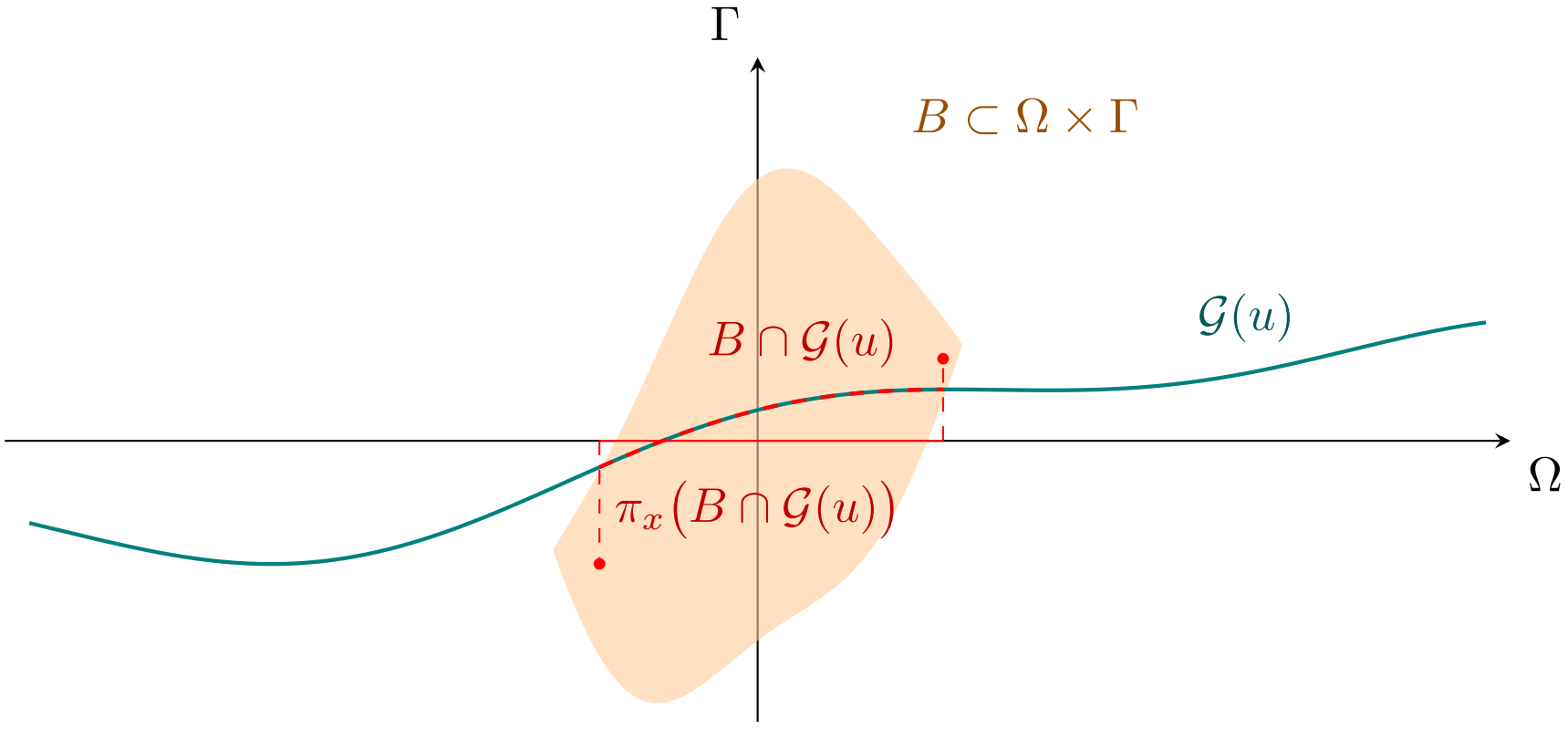
Let $\borel(\Omega \times \Gamma)$ denote the Borel $\sigma$-algebra on $\Omega \times \Gamma$ and $\M(\Omega \times \Gamma, \borel(\Omega \times \Gamma))$ the vector space of finite signed measures on~$(\Omega \times \Gamma, \borel(\Omega \times \Gamma))$.
The convex subset of Young measures  $A$ can be defined as \cite{buttazzo2014variational} 
\begin{align}
    A:= \{\mu \in \M(\Omega \times \Gamma, \borel(\Omega \times \Gamma)): \mu \geq 0, \pi_x\#\mu=\mathcal{L}\}, \quad \pi_x(x,y) := x, \label{eq:Measureset}
\end{align}
using the pushforward $\pi_x\#$ of measures, which enforces that the measures correspond to some measure $\Leb$ over $\Omega$ in a sensible way. For simplicity, we consider $\Leb$ to be the Lebesgue measure, but this concept can be easily extended to other measure spaces. 
These Young measures assign a notion of size to every set in  $\borel(\Omega \times \Gamma)$.
To connect the original problem \eqref{eq:orig_prob} to its lifted formulation \eqref{eq:lifted_prob}, we briefly summarize the classical connection between functions $u \in C^1(\Omega,\Gamma)$ and Young measures $\mu_u \in A$, that are concentrated on the graph of a function. 
Lifting functions $u$ to measures $\mu_u$ in $A$ is based on two (one-to-one) correspondences:
\begin{itemize}
    \item Firstly, we identify $C^1-$functions $u$ with their \emph{graph} 
    
    $\mathcal{G}(u):=\{(x,u(x)) \in \Omega \times \Gamma: x \in \Omega\}$.
    \item Secondly, we identify function graphs with measures $\mu_{u}$ on the product space $\Omega \times \Gamma$ that are concentrated on the graph of the function.
\end{itemize}
The second step is achieved by computing the projection onto the first component, $\pi_x: \Omega \times \Gamma \to \Omega$, and taking the Lebesgue measure on $\Omega$:
\begin{align}
    \mu_{u}(B) := \Leb( \pi_x(B\cap \mathcal{G}(u))) \quad \text{ for } B \subset \Omega \times \Gamma, B \in \borel(\Omega \times \Gamma),
\end{align}
see also \cite{buttazzo2014variational} [Section
4.3.4] for an equivalent definition.
This formulation defines a measure on $\borel(\Omega \times \Gamma)$ so that $\mu_u \in A$ \cite{buttazzo2014variational} (Fig.~\ref{fig:measure_def}).
The set of all such graph measures is denoted as
\begin{align}
    \M_{\GG}=\{\mu_u: u \in C^1(\Omega,\Gamma)\}.
\end{align}
Note that this definition differs from simple Hausdorff surface measures of the graph due to the projection onto $\Omega$: The measure $\mu_u$ does not directly account for the slope of the graph of $u$. As an example, the length of the dotted-red line in Fig.~\ref{fig:measure_def} differs from its projection onto $\Omega$.
In contrast, in calibration-based lifting, a Hausdorff measure is used, but the effect of the projection is explicitly accounted for by an additional denominator~\cite[(3.20)]{pock2010global}; in the sense that
\begin{align}
    d\mu_u (x,y) = \frac{d\mathcal{H}|_{\mathcal{G}(u)}(x,y)}{\sqrt{1+|\nabla u(x)|^2 }}.
\end{align}
for $k=1$, see also \eqref{eq:Hausdorfmeasure}.

The construction based on Young measures results in information loss. In general, while convex combinations of multiple graph measures form a Young measure, there may be more than one way to disentangle such a measure into its constituent graph measures. As an example, consider the functions $u,w \in C^1(\Omega, \Gamma)$, defined by:
\begin{figure}[tbp]
\centering
\begin{tikzpicture}[>=latex]
\node (A) at (0,0) {
\begin{tikzpicture}
  \begin{axis}[
    width=0.3\textwidth,
    height=0.3\textwidth,
    axis lines=middle,
    xmin=-2.4, xmax=2.4,
    ymin=-4.5, ymax=4.5,
    samples=200,
    domain=-2.2:2.2,
    xlabel={$x$},
    ylabel={$y$},
    enlargelimits=false,
    clip=false,
  ]
    \addplot[teal, thick] {sign(x)*x^2};
    \addplot[orange, thick] {-sign(x)*x^2};
  \end{axis}
\end{tikzpicture}
};
\node (B) at (4,0) {
\begin{tikzpicture}
  \begin{axis}[
    width=0.3\textwidth,
    height=0.3\textwidth,
    axis lines=middle,
    xmin=-2.4, xmax=2.4,
    ymin=-4.5, ymax=4.5,
    samples=200,
    domain=-2.2:2.2,
    xlabel={$x$},
    ylabel={$y$},
    enlargelimits=false,
    clip=false,
  ]
    \addplot[black, thick] {sign(x)*x^2};
    \addplot[black, thick] {-sign(x)*x^2};
  \end{axis}
\end{tikzpicture}
};
\node (C) at (8,0) {
\begin{tikzpicture}
  \begin{axis}[
    width=0.3\textwidth,
    height=0.3\textwidth,
    axis lines=middle,
    xmin=-2.4, xmax=2.4,
    ymin=-4.5, ymax=4.5,
    samples=200,
    domain=-2.2:2.2,
    xlabel={$x$},
    ylabel={$y$},
    enlargelimits=false,
    clip=false,
  ]
    \addplot[teal, thick] {x^2};
    \addplot[orange, thick] {-x^2};
  \end{axis}
\end{tikzpicture}
};
\draw[->, thick] (A.east) -- (B.west);
\draw[->, thick] (C.west) -- (B.east);
\end{tikzpicture}
\caption{It is not always possible to uniquely infer the constituting functions solely from the Young measure alone, even for a simple convex combination of graph measures stemming from $C^1$ functions. In this example, there are two pairs of functions (left and right) that result in the same Young measure (center).}\label{fig:disentangle}
\end{figure}
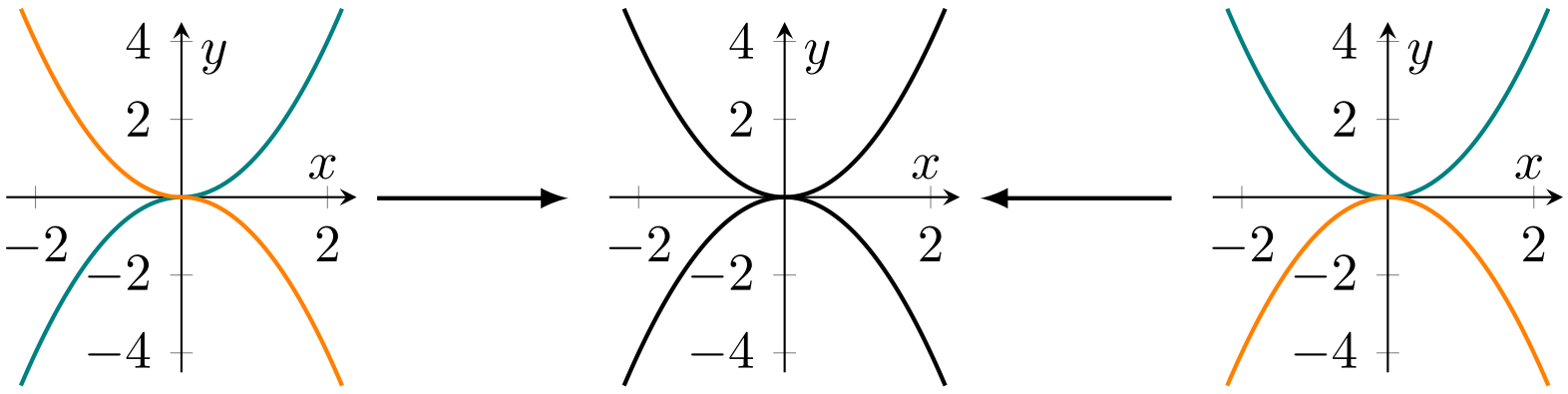
\begin{align}
    u(x):= x^2, \quad w(x):= \sgn(x) \cdot x^2.
\end{align}%
In this case, the convex combinations $\frac{\mu_{w}}{2}+\frac{\mu_{-w}}{2}$ and $\frac{\mu_{u}}{2}+\frac{\mu_{-u}}{2}$ define the same measure (Fig.~\ref{fig:disentangle}, center). This makes it impossible to decide, based on the combined Young measure, which pair of functions it was originally constituted from. Even if one assumes that it is composed of graph measures of $C^1$ functions, there is an ambiguity in the origin as to which of the two branches to follow.
On the other hand, this information loss 
reduces the complexity to a computationally manageable amount: Ideally, in order to perfectly capture the original problem, one could imagine performing a ``brute-force'' convexification of the problem by embedding it into the set of probability measures of the full function space itself, so that each Dirac measure corresponds to one entire function. However, even after discretization, this set is exceedingly large. In contrast, Young measures are formulated on the finite-dimensional product space $\Omega\times\Gamma$, which is much easier to handle.

To illustrate this behavior with a finite-dimensional calculation, consider a finite domain and finite range,
\begin{align}
    \Omega := [m]= \{1,\hdots, m\}, \quad \Gamma := [n] = \{1, \hdots, n\},
\end{align}
with the counting measure replacing the Lebesgue measure on $\Omega$. The set of functions $f: [m] \to [n]$ has the exponential cardinality $n^m$, so that a fully equivalent ``brute-force'' convexification of the problem would require an embedding into the space of $n^m$-dimensional probability measures over all possible functions, which is generally infeasible.

In contrast, the set of graph measures is embedded in a much smaller space of dimension $mn$. This reduction in complexity 
enables the calculation of these lifted problems in a feasible time and also distinguishes these lifting approaches from plain brute-force methods.
However, the accompanying loss of information also complicates the analysis and, in general, does not guarantee recovery of the true solution of the original problem \cite{bauermeister2023functional}. Discretizing problems of the type \eqref{eq:orig_prob} on a graph subsumes metric labeling problems \cite{chekuri2001approximation}, for which NP-hardness was proven \cite{chuzhoy2007hardness}.

\subsection{Agreement on integral solutions}
We still expect that the lifted solution contains valuable information for the original problem. To this end, it is important that the energies in \eqref{eq:orig_prob} and \eqref{eq:lifted_prob} are related. Typically, the energy $f(u)$ of the original function should match that of its lifted representation~$\F(\mu_u)$. This was proven for calibrations in \cite{pock2010global} and for currents in \cite{mollenhoff2019lifting}. 

Unlike \cite{pock2010global} , we address a non-scalar range, and unlike currents, we do not need to specify an explicit orientation. 
In the context of \PMVF s, results are available for integrands that separate into a data and regularizer term; \cite{lavenant2023lifting} and \cite{2020-PhD-Vogt} showed that, in the special case of (second-order) Laplacian regularization, the lifted formulation bounds the original problem from below. 
 
Lemma~\ref{lemma:1} provides such a connection in our setting.
For the following results, we define the $\epsilon$-neighborhood of the boundary of a set $\Omega$ as
\begin{align}
    B_\epsilon(\partial \Omega) := \{ x \in \Omega: \dist(x,\partial \Omega) < \epsilon\}.
\end{align}
\begin{lemma}\label{lemma:1}
Let $\Omega \subset \R^n$ be open and bounded and $\Gamma \subset \R^k$ be a compact set with $C^1$ boundary. Let $u \in C^1(\Omega,\Gamma)$ and the functional $f$ with integrand $g: \Omega \times \Gamma \times \R^{k \times n} \to \R$  and $\F$  be defined as in \eqref{eq:orig_prob}--\eqref{eq:lifted_prob}.
Then the inequality
    \begin{align}
        \F(\mu_u) \leq f(u)
    \end{align}
holds.
If additionally $g$ is convex in the last argument, jointly continuously differentiable in the last argument in the sense that 
\begin{align}
    (x,y,q) \longmapsto D_qg(x,y,q)
\end{align}
is jointly continuous
and there exists an $\epsilon'>0$ such that both of the integrals 
\begin{align}
    \int_{B_{\epsilon'}(\partial \Omega)} |g(x,u(x), Du(x))|\; dx &< \infty \label{eq:finitness_one} \\
    \int_{B_{\epsilon'}(\partial \Omega)} |g^*(x,u(x), 0)|\; dx &< \infty \label{eq:finitness_two} 
\end{align}
are finite,
then the original energy $f(u)$ agrees with its lifted representation $\F(\mu_u)$:
\begin{align}
       \F(\mu_u) = f(u).
\end{align}
\end{lemma}
The assumption about the boundary behavior is only required in a final approximation step that uses Beppo Levi's theorem (monotone convergence) and should hold for common functions, integrands, and their convex conjugates. For example, if $g$ is bounded from below and $f(u)<\infty$ -- as is the case for any minimizer of $f$ -- then \eqref{eq:finitness_one}--\eqref{eq:finitness_two} both hold. 
\begin{proof}
For brevity, we introduce the following notations:
\begin{align}
    \langle A,B \rangle_F := \tr(AB) \in \R
\end{align}
is the dual pairing of $A \in \R^{n \times k}, B \in \R^{k \times n}$. For the integrand $g$, its convex conjugate
\begin{align}
    g^*&: \Omega \times \Gamma \times \R^{n \times k} \to \R \cup \{\infty\} \\ 
    g^*(x,y,N) &:= \sup_{M \in \R^{k \times n}} \{ \langle N,M \rangle_F - g(x,y,M)\}
\end{align}
and subdifferential are always understood to be taken with respect to the last (matrix-valued) argument only. 

We first show that the lifted functional bounds the original one from below:
\begin{align}
        \F(\mu_u) \leq f(u).  \label{eq:fleqf}
\end{align}
We start by using the multidimensional chain rule to calculate the total differential of the vector potential $p\in C^1_c(\Omega \times \Gamma,\R^n)$ for its $i$-th component:
\begin{align}
    \frac{\partial p_i(\cdot,u(\cdot))}{\partial x_i}(x) = \frac{\partial p_i}{\partial x_i}(x,u(x)) + \left\langle \frac{\partial p_i}{\partial y}(x,u(x)), \frac{\partial u}{\partial x_i}(x) \right\rangle. \label{eq:total_differrential}
\end{align}
Due to the compact support of $p$, integrating in $x$ results in 
\begin{align}
    0 = \int_{\Omega} \frac{\partial  p_i(\cdot,u(\cdot))}{\partial x_i}(x) dx &= \int_{\Omega}\frac{\partial  p_i}{\partial x_i}(x,u(x)) + \left\langle \frac{\partial p_i}{\partial y}(x,u(x)), \frac{\partial u}{\partial x_i}(x) \right\rangle \;dx \\
    \Leftrightarrow \int_{\Omega} -\frac{\partial  p_i}{\partial x_i}(x,u(x)) dx &= \int_{\Omega} \left\langle \frac{\partial p_i}{\partial y}(x,u(x)), \frac{\partial u}{\partial x_i}(x) \right\rangle \;dx,
\end{align}
after applying Fubini's theorem and the fundamental theorem of calculus. 
In other words, since the function values of $p_i$ are always zero near the boundary $\partial \Omega \times \Gamma$, the change of $p_i$ in the $x_i$-direction has to be countered by the change of $p_i$ in the $y$-direction weighted with the slope of the graph of $u$. 
Summing over $i$ yields
\begin{align}
 \sum_{i=1}^n \int_{\Omega} -\frac{\partial  p_i}{\partial x_i}(x,u(x))\; dx &= \sum_{i=1}^n \int_{\Omega} \left\langle \frac{\partial p_i}{\partial y}(x,u(x)), \frac{\partial u}{\partial x_i}(x) \right\rangle dx \\
 \Leftrightarrow \int_{\Omega} -\ddiv_x p (x,u(x))\; dx &= \int_{\Omega} \left\langle D_y p(x,u(x)), D_x u(x) \right\rangle_F dx. \label{eq:divergenceformula}
\end{align}
Thus, we can relate the divergence of the dual potential $p \in C^1_c(\Omega \times \Gamma,\R^n)$ to the differential of $u$, which affects the energy of the unlifted functional.
In order to bound $\F$, consider the term
\begin{align}
E:=\int_{\Omega \times \Gamma} -\ddiv_xp (x,y) - g^*(x,y,D_yp(x,y))\; d\mu_u(x,y). 
\end{align}
Note that $\mu_u$ is a Young measure that is concentrated on the graph of the function $u$; therefore, the equality
\begin{align}
E&= \int_{\Omega} -\ddiv_xp (x,u(x)) - g^*(x,u(x),D_yp(x,u(x)))\; dx
\end{align}
holds.
Using \eqref{eq:divergenceformula}, we arrive at
\begin{align}
E &= \int_{\Omega} \langle D_y p(x,u(x)), D_x u(x) \rangle_F -g^*\left(x,u(x),D_yp(x,u(x))\right)\; dx. 
\end{align}
By the definition of the convex biconjugate,
\begin{align}
    E &\leq \int_{\Omega} g^{**}(x,u(x),D_x u(x))\; dx, 
\end{align}
follows, which is also pointwise a lower bound of the original integrand:
\begin{align}
   E &\leq \int_{\Omega} g(x,u(x),D_x u(x))\; dx = f(u). 
\end{align}
We can now pass to the supremum and obtain
\begin{align}
    \F(\mu_u) &=\! \sup_{p \in C_c^1(\Omega \times \Gamma, \R^n)} \left\{ \int_{\Omega \times \Gamma} -\ddiv_xp (x,y) - g^*(x,y,D_yp(x,y))\; d\mu_u(x,y) \right\} \leq f(u).
\end{align}
This proves the first part of Lemma~\ref{lemma:1}.
Note that for this inequality, the convexity of $g$ in the third variable is not required. However, for the equality of the original and lifted functional to hold, one should expect that it is necessary that the equality $g^{**}=g$ is fulfilled, which requires $g$ to be convex in the third variable by the Fenchel-Moreau theorem.
We now sketch how -- assuming that $g$ is convex and continuously differentiable in the last argument -- a formal dual potential $p$ can be approximated to achieve equality, such that 
\begin{align}
    f(u) = \F(\mu_u).
\end{align}
We start by seeking a vector field $p \in C_c^1(\Omega \times \Gamma, \R^n)$ that satisfies the system of partial and partly non-linear differential equations
\begin{align}
    -\ddiv_x p(x,u(x)) -g^*(x,u(x),D_y p(x,u(x))) &= g(x,u(x),Du(x)) 
    \label{eq:equalityintegrand}\\
    \frac{\partial p_i}{\partial x_j}(x,u(x)) + \left\langle \frac{\partial p_i}{\partial y}(x,u(x)), \frac{\partial u}{\partial x_j}(x) \right\rangle &= 0 \quad  \forall x \in \Omega, i,j \in [n] \label{eq:constrant_equation}.
\end{align}
 The first equation equates the integrands in the original problem \eqref{eq:orig_prob} and in the lifted problem~\eqref{eq:lifted_prob} on $\mathcal{G}(u)$. The second equation is motivated by the idea of enforcing that $p$ is constant (even zero in the further course of this proof) on the graph of $u$, i.e. $\frac{\partial p_i( \cdot, u(\cdot))}{\partial x_j}(x) = 0$ for all $i,j \in [n]$. This will ultimately allow us to approximate $p$ with a sequence of compactly supported functions as required in the supremum in \eqref{eq:lifted_prob}. 
 
 Summing over the spatial dimensions $i \in [n]$ and substituting the second equation into the first one yields: 
\begin{align}
   \langle D_y p(x,u(x)), Du(x) \rangle_F &= g(x,u(x),Du(x))+g^*(x,u(x),D_y p(x,u(x))) &\forall x \in \Omega. \nonumber 
\end{align}
By the Fenchel–Young inequality, we get the equivalent formulation:
\begin{align}
D_y p(x,u(x)) &\in \partial_q g(x,u(x),Du(x)) \subset \R^{n \times k} &\forall x \in \Omega, 
\end{align}
where $\partial_q g$ denotes the subdifferential of $g$ with respect to the last argument. 
As $g$ is convex and continuously differentiable with respect to the last argument by assumption, 
\begin{align}
    \partial_q g(x,u(x),Du(x)) = \{D_qg(x,u(x),Du(x))\},
\end{align} and we arrive at the system
\begin{align}
D_y p(x,u(x)) &= D_q g(x,u(x),Du(x)) \label{eq:decoupled0}\\
\frac{\partial p_i}{\partial x_i}(x,u(x))  &=  -\langle (D_q g)_{i,\cdot}(x,u(x),Du(x)), Du_{\cdot,i}(x) \rangle \quad \forall x \in \Omega \label{eq:decoupled}.
\end{align}
Thus \eqref{eq:decoupled0}--\eqref{eq:decoupled} implies \eqref{eq:equalityintegrand}, the remaining conditions in \eqref{eq:constrant_equation} determine the off-diagonal derivatives. Since \eqref{eq:decoupled0}--\eqref{eq:decoupled} is decoupled, we know what the derivatives must look like for a $p$ that satisfies \eqref{eq:equalityintegrand}--\eqref{eq:constrant_equation}.

Up to this point, it is not guaranteed that such a $p$ actually exists and has compact support.
We now construct a suitable family of compactly supported functions $\tilde{p}$ with a zero gradient near the boundary $(\partial \Omega) \times \Gamma$ by approximating the system \eqref{eq:decoupled0}--\eqref{eq:decoupled}.
For this end, we define a smooth cutoff function $h_\epsilon \in C^\infty_c(\Omega)$:
\begin{align}
    h_\epsilon &\equiv 1 \text{ on } \Omega \setminus B_{2\epsilon} \\
    h_\epsilon &\equiv 0 \text{ on } \Omega \cap B_{\epsilon} \\
    h_\epsilon(x) &\in [0,1] \text{ else },  \label{eq:cutoff}
\end{align} 
which always exists due to mollification. Applying this cutoff function to~\eqref{eq:decoupled0}-\eqref{eq:decoupled} results in 
\begin{align}
D_y \tilde{p}(x,u(x)) &= h_\epsilon(x) D_q g(x,u(x),Du(x)) \label{eq:mollified_decoupled0}\\
\frac{\partial \tilde{p}_i}{\partial x_i}(x,u(x))  &=  -h_\epsilon(x) \langle (D_q g)_{i,\cdot}(x,u(x),Du(x)), Du_{\cdot,i}(x) \rangle \quad \forall x \in \Omega,\label{eq:mollified_decoupled}
\end{align}
setting the gradient of $\tilde{p}$ on $\GG(u)$ to zero near the boundary $\partial \Omega \times \Gamma$.
So far, we only specified the derivatives of $\tilde{p}$, which affect the energy of the lifted functional $\F$. The off-diagonal derivatives $\frac{\partial p_i}{\partial x_j}$ for $j \neq i$, which do not enter the divergence part $\ddiv_x p$, remained unspecified. Hence, we can specify them without changing the lifted energy. In order to enforce $\tilde{p}$ to be zero on $\GG(u)$, the corresponding equation reads for the off-diagonal derivatives:
\begin{align}
    \frac{\partial \tilde{p}_i}{\partial x_j}(x,u(x))  &=  -h_\epsilon(x) \langle (D_q g)_{i,\cdot}(x,u(x),Du(x)), Du_{\cdot,j}(x) \rangle \quad \forall x \in \Omega.\label{eq:off_diagonal}
\end{align}
Putting \eqref{eq:mollified_decoupled} and \eqref{eq:off_diagonal} together results in the compact matrix formulation
\begin{align}
    D_y \tilde{p}(x,u(x)) &= h_\epsilon(x) D_q g(x,u(x),Du(x)) \label{eq:fully_y}\\
    D_x\tilde{p}(x,u(x)) &= -h_\epsilon(x) D_qg(x,u(x),Du(x)) Du(x)\\
    \overset{\eqref{eq:mollified_decoupled0}}{\Leftrightarrow} D_x\tilde{p}(x,u(x)) &= -D_y\tilde{p}(x,u(x)) Du(x) \label{eq:fully_constant}
\end{align}
on $\GG(u)$.
The last equation is a collection of transport equations and ensures that the vector field $\tilde{p}$ does not change locally along the graph of $u$.
Hence, we prescribe the function values
$\tilde{p}$ and the derivative matrices $D\tilde{p}$ by
\begin{align}
    \tilde{p}(x, u(x))&:=0,\\
    D\tilde{p}(x, u(x))
    &:= h_\epsilon(x)\bigl(- D_qg(x,u(x),Du(x))Du(x),\,
              D_q g(x,u(x),Du(x)) \bigr).    
\end{align}
To ensure compact support, let
\begin{align}
K_\epsilon=\{(x,u(x)): x \in \operatorname{supp}(h_\epsilon)\}
\end{align}
and choose an open neighborhood $V_\epsilon$ of $K_\epsilon$ with
$K_\epsilon\subset V_\epsilon\subset(\bar{\Omega}\times\Gamma)$.
We additionally prescribe zero values and zero first derivatives on the closed set
$(\bar{\Omega}\times \Gamma) \setminus V_\epsilon$.
The combined data on the union
\begin{align}
\GG(u) \cup
\bigl(\mathbb (\bar{\Omega}\times \Gamma) \setminus V_\epsilon\bigr)
\end{align}
satisfy the Whitney compatibility conditions (3.1) and (3.2) in \cite{whitney1992analytic}, since all nonzero derivative data are only supported in $K_\epsilon$ and the necessary derivative compatibility assumptions for this theorem also hold along $\GG(u)$ because we construct the derivatives to ensure \eqref{eq:fully_constant}.
These functions admit a continuously differentiable extension to $\Omega \times \Gamma$ by applying Whitney's extension theorem \cite[Theorem I]{whitney1992analytic} componentwise with $m=1$.  By a slight abuse of notation, we denote the extended vector field also by $\tilde{p}$.
Inserting this compactly supported potential $\tilde{p}$ in the definition of $\F$ leads to:
\begin{align}
    \F(\mu_u) & \qquad\! \geq \quad\int_{\Omega \times \Gamma}  -\ddiv_x\tilde{p} (x,y) - g^*(x,y,D_y\tilde{p}(x,y))\; d\mu_u(x,y) \\
    &\qquad\!= \quad\int_{\Omega}  -\ddiv_x\tilde{p} (x,u(x)) - g^*(x,u(x),D_y\tilde{p}(x,u(x)))\; dx \\
    &\overset{\eqref{eq:cutoff},\eqref{eq:equalityintegrand}}{=}\! \! \!\int_{\Omega \setminus B_{2\epsilon}(\partial \Omega)}  g(x,u(x),Du(x))\; dx \\
    &\qquad \qquad + \int_{\Omega \cap B_{2\epsilon}(\partial \Omega)}    -\ddiv_x\tilde{p} (x,u(x)) - g^*(x,u(x),D_y\tilde{p}(x,u(x))) \; dx.
\end{align}
Since $g^*$ is convex with respect to the third variable, we have
\begin{align}
    g^*(x,u(x),D_y\tilde{p}(x,u(x))) 
    = g^*(x,u(x),h_\epsilon(x) D_y p(x,u(x))) \\
    \leq h_\epsilon(x) g^*(x,u(x), D_y p(x,u(x))) + (1 - h_\epsilon(x))g^*(x,u(x),0) \label{eq:convexity}.
\end{align}
Inserting this inequality results in
\begin{align}
     &\int_{\Omega \cap B_{2\epsilon}(\partial \Omega)}    -\ddiv_x\tilde{p} (x,u(x)) - g^*(x,u(x),D_y\tilde{p}(x,u(x))) \, dx \\
     \geq &\int_{\Omega \cap B_{2\epsilon}(\partial \Omega)}  h_\epsilon(x)  (-\ddiv_x p (x,u(x)) - g^*(x,u(x),D_yp(x,u(x)))) \\
     & \qquad- (1-h_\epsilon(x)) g^*(x,u(x),0) \, dx \\
    \overset{\eqref{eq:equalityintegrand}}{=}  &\int_{\Omega \cap B_{2\epsilon}(\partial \Omega)}  h_\epsilon(x)  g(x,u(x),Du(x)) - (1-h_\epsilon(x)) g^*(x,u(x),0) \, dx.  \label{eq:lowerboundint}
\end{align}
We can finally gather all terms and obtain
\begin{align}
      \F(\mu_u) &\geq  \int_{\Omega \setminus B_{2\epsilon}(\partial \Omega)}  g(x,u(x),Du(x)) \, dx \\
      &+ \int_{\Omega \cap B_{2\epsilon}(\partial \Omega)}  h_\epsilon(x)  g(x,u(x),Du(x)) - (1-h_\epsilon(x)) g^*(x,u(x),0) \,dx.
\end{align}
Assumptions~\eqref{eq:finitness_one}--\eqref{eq:finitness_two} ensure that the terms involving $g$ and $g^*$ are absolutely integrable for $\eps<\eps'$, therefore we can apply monotone convergence and pass to the limit $\eps \to 0$ to obtain
\begin{align}
    \F(\mu_u) &\geq \int_{\Omega} g(x,u(x),Du(x)) dx = f(u),
\end{align}
which together with \eqref{eq:fleqf} shows the claim $\F(\mu_u)=f(u)$.
\end{proof}
This also yields directly 
\begin{align}
    \inf_{\mu \in A} \F(\mu) \leq \inf_{u \in C^1(\Omega,\Gamma)} f(u).
\end{align}
However, equality of the infima is not expected to hold in general.
The local construction of optimal dual variables in \eqref{eq:decoupled0}--\eqref{eq:decoupled} also underpins the next result, which shows that the lifted energy is linear between any two sufficiently smooth graph measures; see \cite[Theorem 3.10]{carioni2016convex} for a similar discussion in the scalar case. Therefore, the lifting process cannot introduce artificial minimizers that lie ``in between'' two graph measures, unless these correspond to solutions of the original problem.
This provides intuition for why we often obtain nearly integral solutions in our experiments.

\begin{lemma}\label{lemma:lifting-equality}
    Let the assumptions of Lemma \ref{lemma:1} hold. Consider a finite family of continuously differentiable functions $(u_j)$ on $\Omega$, and $\lambda_j \geq 0$, $j \in [m]$.
    We define the intersection sets for $j\neq \ell$
    \begin{align}
        I_{j\ell} := \{x \in \Omega: (u_j-u_\ell)(x)=0\} \subset \Omega
    \end{align}
    and the union of their boundaries,
    \begin{align}
        J := \bigcup_{j,\ell} \partial I_{j\ell} \cup  \partial \Omega.
    \end{align}
    Assume that $\mathcal{L}(J) = 0$ and there exists an $\epsilon>0$ such that
    \begin{align}
    \int_{B_\epsilon(J)} |g(x,u_j(x), Du_j(x))|\; dx &< \infty \quad\text{and}\label{eq:finitness_three} \\
    \int_{B_\epsilon(J)} |g^*(x,u_j(x), 0)|\; dx &< \infty. \label{eq:finitness_four}
    \end{align}
    Then
    \begin{align}
        \F\, \bigg(\sum_{j \in [m]} \lambda_j \mu_{u_j}\bigg) = \sum_{j \in [m]}\lambda_j \F(\mu_{u_j}) \label{eq:linearity}
    \end{align}
    holds.
\end{lemma}
\begin{proof}
\begin{figure}[tbp]
    \centering
 \def\eps{0.12}
\def\xmin{-2.5}
\def\xmax{2.5}
\def\ymax{2.5}

\definecolor{teal}{HTML}{2A9D8F}
\definecolor{orange}{HTML}{E76F51}
\pgfmathdeclarefunction{window}{1}{%
  \pgfmathparse{%
    ifthenelse(
      abs(#1) <= \eps,
      0,
      ifthenelse(
        abs(#1) >= 2*\eps,
        1,
         0.5*(1-cos(((abs(#1)-\eps)*pi/\eps) r))
      )
    )
  }%
}

\begin{tikzpicture}[scale=1]

\begin{scope}[xshift=0cm]


\foreach \x in {-1,0,1}{
    \fill[yellow!25, opacity=0.45]
        (\x-2*\eps,0) rectangle (\x+2*\eps,\ymax);

    \fill[orange!35, opacity=0.55]
        (\x-\eps,0) rectangle (\x+\eps,\ymax);

    \draw[dashed, yellow!70!orange] (\x-2*\eps,0) -- (\x-2*\eps,\ymax);
    \draw[dashed, yellow!70!orange] (\x+2*\eps,0) -- (\x+2*\eps,\ymax);
    \draw[dashed, orange!80] (\x-\eps,0) -- (\x-\eps,\ymax);
    \draw[dashed, orange!80] (\x+\eps,0) -- (\x+\eps,\ymax);
}

\draw[orange!80, {|[width=3pt]}-{|[width=3pt]}]
    (1,\ymax+0.15) -- node[above] {$\varepsilon$}
    (1+\eps,\ymax+0.15);

\draw[yellow!70!orange, {|[width=3pt]}-{|[width=3pt]}]
(-1,\ymax+0.15) -- node[above] {$2 \varepsilon$}
(-1-2*\eps,\ymax+0.15);

\draw[->] (\xmin,0) -- (\xmax,0) node[right] {$\Omega$};
\draw[->] (0,0) -- (0,\ymax+0.3) node[above] {$\Gamma$};

\draw[thick, teal, domain=-1.5:1.5, samples=120]
    plot (\x,{0.6*\x*\x}) node[right] {$\GG(u_1)$};

\draw[thick, orange, domain=-1.5:1.5, samples=120]
    plot (\x,{1.2 - 0.6*\x}) node[right] {$\GG(u_2)$};

\draw[thick, purple, domain=-1.5:1.5, samples=120]
    plot (\x,{1.2 + 0.6*\x}) node[right] {$\GG(u_3)$};

\filldraw[fill=white,draw=black] (-1,0.6) circle (2pt);
\filldraw[fill=white,draw=black] (0,1.2) circle (2pt);
\filldraw[fill=white,draw=black] (1,0.6) circle (2pt);

\draw[dashed, gray] (-1,0.6) -- (-1,0);
\draw[dashed, gray] (0,1.2) -- (0,0);
\draw[dashed, gray] (1,0.6) -- (1,0);

\fill (-1,0) circle (1.5pt);
\fill (0,0) circle (1.5pt);
\fill (1,0) circle (1.5pt);

\node[below] at (-1,0) {$\partial I_{1,3}$};
\node[below] at (0,0) {$\partial I_{2,3}$};
\node[below] at (1,0) {$\partial I_{1,2}$};


\begin{scope}[yshift=-2.6cm]

\foreach \x in {-1,0,1}{
    \fill[yellow!25, opacity=0.45]
        (\x-2*\eps,0) rectangle (\x+2*\eps,1.25);

    \fill[orange!35, opacity=0.55]
        (\x-\eps,0) rectangle (\x+\eps,1.25);

    \draw[dashed, yellow!70!orange] (\x-2*\eps,0) -- (\x-2*\eps,1.25);
    \draw[dashed, yellow!70!orange] (\x+2*\eps,0) -- (\x+2*\eps,1.25);
    \draw[dashed, orange!80] (\x-\eps,0) -- (\x-\eps,1.25);
    \draw[dashed, orange!80] (\x+\eps,0) -- (\x+\eps,1.25);
}
\draw[->] (\xmin+0.2,0) -- (\xmax,0) node[right] {$x$};
\draw[->] (\xmin+0.2,0) -- (\xmin+0.2,1.35)
    node[above] {$h_\varepsilon(x)$};

\draw[dashed, gray] (\xmin+0.2,1) -- (\xmax-0.3,1);
\node[left] at (\xmin+0.2,1) {$1$};
\node[left] at (\xmin+0.2,0) {$0$};


\draw[thick, blue, domain=-2.1:2.1, samples=300]
    plot (\x,{window(\x+1)*window(\x)*window(\x-1)});

\fill (-1,0) circle (1.5pt);
\fill (0,0) circle (1.5pt);
\fill (1,0) circle (1.5pt);

\node[below] at (-1,0) {$\partial I_{1,3}$};
\node[below] at (0,0) {$\partial I_{2,3}$};
\node[below] at (1,0) {$\partial I_{1,2}$};


\end{scope}
\end{scope}

\begin{scope}[xshift=6.5cm] 


\foreach \x in {-1,1}{
    \fill[yellow!25, opacity=0.45]
        (\x-2*\eps,0) rectangle (\x+2*\eps,\ymax);

    \fill[orange!35, opacity=0.55]
        (\x-\eps,0) rectangle (\x+\eps,\ymax);

    \draw[dashed, yellow!70!orange] (\x-2*\eps,0) -- (\x-2*\eps,\ymax);
    \draw[dashed, yellow!70!orange] (\x+2*\eps,0) -- (\x+2*\eps,\ymax);
    \draw[dashed, orange!80] (\x-\eps,0) -- (\x-\eps,\ymax);
    \draw[dashed, orange!80] (\x+\eps,0) -- (\x+\eps,\ymax);
}

\draw[->] (\xmin,0) -- (\xmax,0) node[right] {$\Omega$};
\draw[->] (0,0) -- (0,\ymax+0.25) node[above] {$\Gamma$};

\draw[very thick, black] (-1,1) -- (1,1);

\draw[thick, teal, domain=-2.1:-1, samples=100]
    plot (\x,{1 + 0.45*(\x+1)*(\x+1)});

\draw[thick, orange, domain=-2.1:-1, samples=100]
    plot (\x,{1 - 0.45*(\x+1)*(\x+1)});

\draw[thick, teal, domain=1:1.9, samples=100]
    plot (\x,{1 + 0.75*(\x-1)^2});

\draw[thick, orange, domain=1:1.9, samples=100]
    plot (\x,{1 - 0.75*(\x-1)^2});

\node[teal,right] at (1.9,{1 + 0.75*(0.9)^2}) {$\GG(u_1)$};
\node[orange,right] at (1.9,{1 - 0.75*(0.9)^2}) {$\GG(u_2)$};

\filldraw[fill=white,draw=black] (-1,1) circle (2pt);
\filldraw[fill=white,draw=black] (1,1) circle (2pt);


\fill (-1,0) circle (1.5pt);
\fill (1,0) circle (1.5pt);

\node[below] at (-1,0) {$\partial I_{1,2}$};
\node[below] at (1,0) {$\partial I_{1,2}$};


\draw[orange!80, {|[width=3pt]}-{|[width=3pt]}]
    (1,\ymax+0.15) -- node[above] {$\varepsilon$}
    (1+\eps,\ymax+0.15);

\draw[yellow!70!orange, {|[width=3pt]}-{|[width=3pt]}]
(-1,\ymax+0.15) -- node[above] {$2 \varepsilon$}
(-1-2*\eps,\ymax+0.15);

\begin{scope}[yshift=-2.7cm]

\foreach \x in {-1,1}{
    \fill[yellow!25, opacity=0.45]
        (\x-2*\eps,0) rectangle (\x+2*\eps,1.25);

    \fill[orange!35, opacity=0.55]
        (\x-\eps,0) rectangle (\x+\eps,1.25);

    \draw[dashed, yellow!70!orange] (\x-2*\eps,0) -- (\x-2*\eps,1.25);
    \draw[dashed, yellow!70!orange] (\x+2*\eps,0) -- (\x+2*\eps,1.25);
    \draw[dashed, orange!80] (\x-\eps,0) -- (\x-\eps,1.25);
    \draw[dashed, orange!80] (\x+\eps,0) -- (\x+\eps,1.25);
}

\draw[->] (\xmin,0) -- (\xmax,0) node[right] {$x$};
\draw[->] (\xmin,0) -- (\xmin,1.35)
    node[above] {$h_\varepsilon(x)$};


\draw[thick, blue, domain=-1.8:1.8, samples=300]
    plot (\x,{window(\x+1)*window(\x-1)});

\fill (-1,0) circle (1.5pt);
\fill (1,0) circle (1.5pt);

\node[below] at (-1,0) {$\partial I_{1,2}$};
\node[below] at (1,0) {$\partial I_{1,2}$};


\end{scope}
\end{scope}

\end{tikzpicture}
    \caption{
    One-dimensional example ($n,k=1$) for the intersection sets $I_{j,l}$ and the window function $h_\epsilon$ as used in the proofs: Assuming that the Young measure is composed of the graph measures $\mathcal{G}(u_j)$ of individual functions $u_j$, we aim to exclude ``singular'' points, which can be identified as the boundary points of the sets $I_{j,l}$ where two functions $u_i,u_j$ agree. The window function $h_\epsilon$ excludes a safety margin around the singular points.
    This construction works for both intersecting (left) and bifurcating (right) function graphs and generalizes to higher dimensions with $n,k>1$.} \label{fig:bifurkation}
\end{figure}
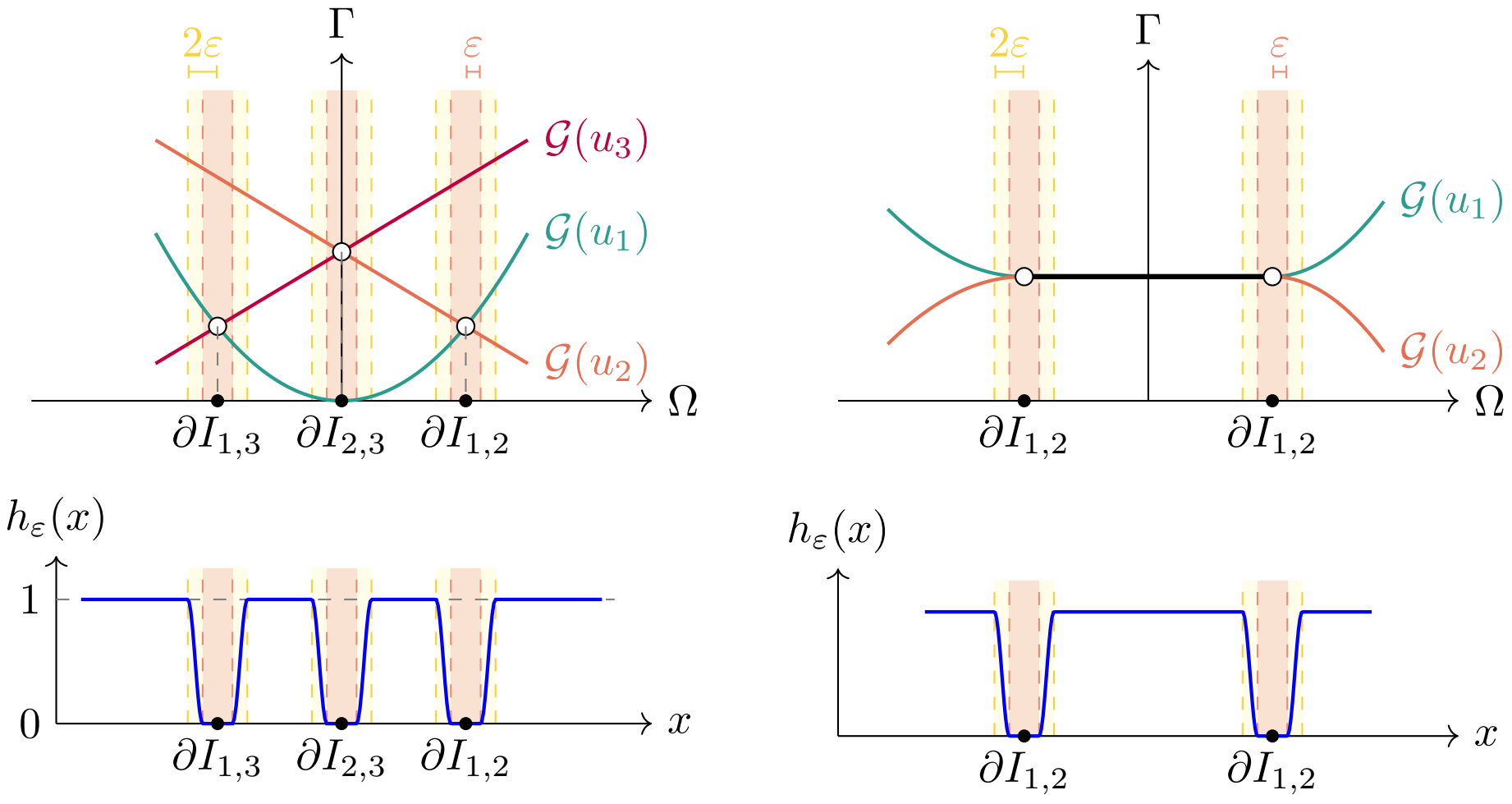
    The inequality 
    \begin{align}
        \F\, \bigg(\sum_{j \in [m]} \lambda_j \mu_{u_j}\bigg) \leq \sum_{j \in [m]}\lambda_j \F(\mu_{u_j}).
    \end{align}
    follows immediately from the convexity and positive one-homogeneity of $\F$, which is defined as the supremum of dual pairings \eqref{eq:lifted_prob}.
    Therefore, it suffices to prove the reverse inequality 
    \begin{align}
        \F\, \bigg(\sum_{j \in [m]} \lambda_j \mu_{u_j}\bigg) \geq \sum_{j \in [m]}\lambda_j \F(\mu_{u_j}).
    \end{align}
    Our strategy for the proof is as follows: 
    \begin{itemize}
        \item We take a geometric viewpoint to divide the support of the combined measure $\sum_{j \in [m]} \lambda_j \mu_{u_j}$ into disconnected segments, separated by neighborhoods around the intersection/bifurcation points/surfaces of function graphs. This removes the singular points where the support of the combined measure does not locally look like $\R^n$, showing ``where" this set fails to be an $n$-dimensional submanifold in $\Omega \times \Gamma \subset \R^{n+k}$ (Fig.~\ref{fig:bifurkation}). 
        The derivatives of $p$ depend on $Du_j$ and therefore on the slope of the graphs of $u_j$, by equation~\eqref{eq:decoupled0}. If two or more function graphs with different slopes are crossing, it is not immediately clear which value the derivative of $p$ should admit at such points to maximize the lifted functional $\F$. 
        \item Thus, we define a sequence of dual vector potentials $\tilde{p}$ that yield optimal values on the combined measure outside of an $\epsilon$-neighborhood around these singular points. 
        \item We argue that these section-wise defined vector potentials can be extended to a continuously differentiable vector potential defined on the whole domain $\Omega \times \Gamma$.  
        \item We show that the lifted energy converges in the limit $\epsilon \to 0$ to the linear combination of energies on the right-hand side of \eqref{eq:linearity}. 
    \end{itemize}
    In this proof, we denote the interior of a set $A$ as $A^\circ$ and its closure as $\bar{A}$.
    
    We can divide the union of the function graphs 
    \begin{align}
        U:=\bigcup_j \GG(u_j)
    \end{align} into two different sets. 
    First, we define cylinders around the crossing and bifurcation points (for a one-dimensional $\Omega$) or, in the multidimensional case, around the crossing and bifurcation (hyper-)surfaces
    \begin{align}
        \Cyl:= J  \times \Gamma,
    \end{align} on the union of the function graphs.
    We will now dilate the set $J$, which includes the boundary $\partial \Omega$, by an open $\epsilon$-neighborhood to form the open sets  
    \begin{align}
        J_{\epsilon} &:= \{x \in \Omega: \dist(x, J) < \epsilon\} \subset \Omega \quad\text{and}\\
        \Cyl_{\epsilon} &:= J_\epsilon \times \Gamma.
    \end{align}
    These sets can be interpreted as the union of $\epsilon$-neighborhoods of $J$ or $\Cyl$, respectively. 
    As in Lemma~\ref{lemma:1}, we define a smooth cutoff function $h_\epsilon \in C^\infty(\Omega)$ (Fig.~\ref{fig:bifurkation}), such that
    \begin{align}
        h_\epsilon &\equiv 1 \text{ on } \Omega \setminus J_{2\epsilon} \\
        h_\epsilon &\equiv 0 \text{ on } \Omega \cap J_{\epsilon} \\
        h_\epsilon(x) &\in [0,1] \text{ else }.  \label{eq:cutoff}
    \end{align} 
    Then we set the derivatives of our vector-valued potential $\tilde{p}$ on the function graphs as 
    \begin{align}
    D_y \tilde{p}(x,u_j(x)) &= h_\epsilon(x) D_q g(x,u_j(x),Du_j(x)) \\
    D_x\tilde{p}(x,u_j(x)) &= -h_\epsilon(x) D_qg(x,u_j(x),Du_j(x)) Du_j(x) \label{eq:ptildeder2} \\
    \forall x &\in \Omega,\ j \in [m],\ i \in [n]
    \end{align}
    for each function graph $\GG(u_j)$. On the possible sets $I_{j\ell}$ where the function graphs may coincide ($u_j=u_\ell$), except $J$, their derivatives also coincide, so the system of differential equations is well-defined.  
    We now demonstrate that there exists a $C^1_c$ function on the whole $\Omega \times \Gamma$ with these derivatives on the individual function graphs, since the individual parts of different function graphs on which $\tilde{p}$ and its derivatives are not constantly zero are separated by a strictly positive distance. 
    We define
    \begin{equation}
    \delta_{j\ell} := \inf_{x,y \in \Omega \setminus (J_{\epsilon} \cup I_{j\ell})} \left\{\dist \left( \left(x,u_j \left( x \right) \right),\left( y,u_\ell\left( y \right) \right) \right)\right\}.   
    \end{equation}
    as the minimal distance between different function graphs, after removing the intersection set and the $\epsilon$-cylinders $\Cyl_\epsilon$.
    Each pair $((x, u_j(x)),(y, u_\ell(y)))$ has a strictly positive distance by construction, since we have removed the intersection points from the set over which we take the infimum.
    To show that $\delta_{j\ell}$ is strictly positive as well, we proceed to prove that $\Omega \setminus(J_{\epsilon} \cup I_{j\ell})$ is compact:

    As $J_{\epsilon}$ is a superset of $T_\epsilon:=\{x\in\Omega: \dist(x,\partial\Omega) < \frac{\eps}{2}\},$ we have 
    \begin{align}
        \Omega \setminus (J_{\epsilon} \cup I_{j\ell}) = (\Omega \setminus T_\epsilon) \setminus (J_{\epsilon} \cup I_{j\ell}).
    \end{align}
    The set $\Omega\setminus T_\epsilon=\{x\in\Omega:\dist(x,\partial \Omega) \geqslant \frac{\epsilon}{2}\}$ is compact due to the boundedness of $\Omega$. Moreover, $\partial I_{j\ell}\subseteq J_{\epsilon}$ by definition, therefore $J_{\epsilon} \cup I_{j\ell} = J_{\epsilon} \cup I_{j\ell}^\circ$, which is open as a union of open sets. Together, this shows compactness of $\Omega \setminus (J_{\epsilon} \cup I_{j\ell})$.
      
    Hence, $\delta_{j\ell}$ is strictly positive, as it is the infimum of a continuous and strictly positive function over the compact set $\left(\Omega \setminus (J_{\epsilon} \cup I_{j\ell})\right) \times \left(\Omega \setminus (J_{\epsilon} \cup I_{j\ell})\right)$.
    It follows that
    \begin{align}
        \delta := \inf_{j,\ell\in [m], j \neq \ell} \delta_{j\ell} > 0,
    \end{align}
    as the index sets of $j$ and $\ell$ are finite. 
    This shows that the parts of each graph $\GG(u_i)$ on which \eqref{eq:ptildeder2} prescribes non-zero derivatives of $\tilde{p}$ are uniformly separated from those of the other graphs $\GG(u_j)$ by a positive distance $\delta>0$, after removing $\Cyl_\epsilon$. Therefore, we can extend $\tilde{p}$, which so far is specified only on the individual function graphs, to a continuously differentiable potential defined on the whole domain $\Omega \times \Gamma$ by relying on the Whitney extension theorem \cite[Theorem I]{whitney1992analytic} as before.  
    More formally, $\tilde{p}=0$ on $U$ and the derivatives are given by \eqref{eq:ptildeder2}. On $U \cap \Cyl_\epsilon$, they are always zero, and apart from this set, the graphs are uniformly separated by a positive $\delta$ such that the compatibility condition of the function values and the derivatives, as required by the extension theorem, only needs to be checked on the individual function graphs. This compatibility on the function graphs follows again from \eqref{eq:constrant_equation}. 
    
    The remaining proof follows the approximation step in Lemma~\ref{lemma:1}:
    {\allowdisplaybreaks
    \begin{eqnarray}
        &&\F\left( \sum_{j \in [m]} \lambda_j \mu_{u_j} \right) \\
        &\geq& \int_{\Omega \times \Gamma}  -\ddiv_x\tilde{p} (x,y) - g^*(x,y,D_y\tilde{p}(x,y)) \; d \left(\sum_{j \in [m]} \lambda_j \mu_{u_j}\right) \\
        &=& \sum_{j \in [m]} \lambda_j \int_{\Omega \times \Gamma}  -\ddiv_x\tilde{p} (x,y) - g^*(x,y,D_y\tilde{p}(x,y))\; d \mu_{u_j} \\
        &=& \sum_{j \in [m]} \lambda_j \int_{\Omega}  -\ddiv_x\tilde{p} (x,u_j(x)) - g^*(x,u_j(x),D_y\tilde{p}(x,u_j(x)))\; dx \\
        &\overset{\eqref{eq:equalityintegrand}}{=}&  \sum_{j \in [m]} \lambda_j  \int_{\Omega \setminus J_{2\epsilon}}  g(x,u_j(x), Du_j(x))\; dx \\
        &&+ \sum_{j \in [m]} \lambda_j \int_{J_{2\epsilon}} -\ddiv_x\tilde{p} (x,u_j(x)) - g^*(x,u_j(x),D_y\tilde{p}(x,u_j(x)))\; dx   \\
        &\overset{\eqref{eq:convexity}}{\geq}  & \sum_{j \in [m]} \lambda_j \int_{\Omega \setminus J_{2\epsilon}}  g(x,u_j(x),Du_j(x))\; dx \\
        &&+ \sum_{j \in [m]} \lambda_j \int_{\Omega \cap J_{2\epsilon}}  h_\epsilon(x)  g(x,u_j(x),Du_j(x)) \\
        && \hspace{10em}- \;(1-h_\epsilon(x)) g^*(x,u_j(x),0)\; dx.
    \end{eqnarray}
    }
    The expression inside the second integral converges pointwise monotonically 
    to     
    $$g(x,u_j(x), Du_j(x)),$$ except on the null set $J$, so that monotone convergence applies by using \eqref{eq:finitness_three},\eqref{eq:finitness_four} analogously to Lemma \ref{lemma:1}.
    Hence, the integral converges in the limit $\epsilon \downto 0$  to 
    \begin{align}
        =  \sum_{j \in [m]} \lambda_j  \int_{\Omega}  g(x,u_j(x), Du_j(x))\; dx = \sum_{j \in [m]} \lambda_j f(u_j) \stackrel{\text{Lem. \ref{lemma:1}}}{=} \sum_{j \in [m]} \lambda_j \F(\mu_{u_j}),
    \end{align}
    which concludes the proof.   
\end{proof}

The assumption $\mathcal{L}(J) = 0$ in Lemma~\ref{lemma:lifting-equality} cannot be removed easily. In fact, there exists a $C^\infty(\R)$ function that is zero if and only if $x$ lies in the closed Smith-Volterra-Cantor set \cite{meyersmith}, which is its own boundary but still has positive measure. Intersecting this function with the zero function yields an example where the intersection set $I$ has a non-negligible boundary, so that the last approximation step fails. However, intersection sets of \emph{analytic} functions are of zero Lebesgue measure~\cite{mityagin2015zerosetrealanalytic}, which ensures that the lemma holds for any finite family of analytic functions.

Moreover, the requirement that $u_j \in \C^1(\Omega)$ cannot be softened to include discontinuous functions: A counterexample in $\Omega \subset \R$ can be built from two jump functions
\begin{align}
    u_1(x) := \begin{cases}
    1 & \text{ for } x < 0 \\
    0 & \text{ else,} \end{cases} \;
    \text{ and }
    u_2(x) := \begin{cases}
    1 & \text{ for } x \geq 0 \\
    0 & \text{ else,} \end{cases} 
\end{align}
and from lifting an energy of the form:
\begin{align}
    f(u)= \int_\Omega \|Du(x)\|^2\; dx.
\end{align}
For this case, $\F(\mu_{u_1})=\F(\mu_{u_2})=\infty$ holds, but $\F(\frac{\mu_{u_1}+\mu_{u_2}}{2})=0$. Similar to the example in Fig.~\ref{fig:disentangle}, the superposition 
$\frac{\mu_{u_1}+\mu_{u_2}}{2}$ of the graph measures of $u_1$ and $u_2$ coincides with the superposition $\frac{\mu_{0}+\mu_{1}}{2}$ of the graph measures of the constant zero- and one-functions. For the latter, convexity and agreement on integral solutions force the energy to be zero, $\F(\frac{\mu_{u_1}+\mu_{u_2}}{2})=0$, which violates \eqref{eq:linearity}.
\subsection{Connection to Hamiltonian mechanics}\label{sec:Hamiltonian}
In the field of physics, Hamiltonian mechanics describes the movement of particles that comply with Newton's equations of motion by introducing the Hamiltonian $H$.
In this section, we show that the integrand in \eqref{eq:lifted_prob} is closely connected to a generalized, multi-time variant of the Hamilton-Jacobi (H-J) equation.
Imagine the setting of a particle moving in a potential field, e.g., a gravitational or electric field.  
For a particle with symbolic mass $1$, the Lagrangian $L: [0,T] \times \Gamma \times \Gamma \to \R$ is defined as the difference of kinetic $K$ and potential energy $P$:
\begin{align}
    L(t,y(t),\dot{y}(t)) &= K(\dot{y}(t))-P(y(t)),
\end{align}
while the Hamiltonian $H: [0,T] \times \Gamma \times \Gamma$ stems from taking the convex conjugate with respect to the \emph{third} (velocity) component, which is analogous to the convex conjugates $g^*$ we encounter in our setting (\ref{eq:lifted_prob}), and corresponds to the total energy:
\begin{align}
    H(t,y(t),\dot{y}(t)) &= K(\dot{y}(t))+P(y(t)).
\end{align}
The action along a trajectory $\gamma:  [0,T] \to \Gamma$ is then defined as
\begin{align}
    \mathcal{S}(\gamma):= \int_0^T  L(t,\gamma(t),\dot{\gamma}(t))\; dt.
\end{align}
Hamilton's principle states that particles follow trajectories that are stationary points of the action functional $\mathcal{S}$. 
Setting the initial conditions by fixing a start time $t_0$ and start point $q_0$ one can define Hamilton's principal function $S: [0,T] \times \Gamma \to \R$ as
\begin{align}
    S(t_1,q_1) &:= \int_{t_0}^{t_1}  L(t,\gamma(t),\dot{\gamma}(t))\; dt  
\end{align}
along a stationary path $\gamma$ with $\gamma(t_0)=q_0, \gamma(t_1)=q_1$.

Hamilton's principal function $S$ returns the total action of a system with respect to its endpoints and time, calculated along a stationary path.
Theoretically, $S$ can be multivalued if multiple stationary paths exist, but we ignore such cases for simplicity and refer the interested reader to \cite{houchmandzadeh2020hamilton}.

This function $S$ is subject to the first-order non-linear Hamilton-Jacobi equation~\cite{safko2002classical}
\begin{align}
    -\frac{\partial S}{\partial t}(t,q) = H(t,q,D_qS(t,q)).
\end{align}
We can show that the integrand in $\eqref{eq:lifted_prob}$ is closely related to this equation. 
If $\Omega$ is one-dimensional, the lifted energy simplifies to
\begin{align}
    \F(\mu) &:= \sup_{p \in C_\zeros^1(\Omega \times \Gamma)} \left\{ \int_{\Omega \times \Gamma} -\frac{\partial p}{\partial x}(x,y) -g^*(x,y,D_yp(x,y)) \; d\mu(x,y)\right\}. \label{eq:lifted_prob_1D}
\end{align}
We can now consider $x$ as a time variable and rename it to $t$, such that the integrand of \eqref{eq:lifted_prob_1D} becomes
\begin{align}
    -\frac{\partial p}{\partial t}(t,y) -g^*(t,y,D_yp(t,y)),
\end{align}
which is the residual of the differential equation
\begin{align}
    -\frac{\partial p}{\partial t}(t,y) = g^*(t,y,D_yp(t,y)). 
\end{align}
Using a mechanical interpretation, $g$ is the Lagrangian of the system, and the Fenchel conjugate $g^*$ is precisely its Hamiltonian $H$. The dual variables $p$ correspond to Hamilton's principal function $S$ associated with the action functional. Renaming the variable in the range, $y$, to $q$, and interpreting them as the generalized coordinates leads to
\begin{align}
    -\frac{\partial S}{\partial t}(t,q) = H(t,q,D_qS(t,q)). 
\end{align}
This is exactly the form of the H-J equation. By moving the nonlinear term $g^*$ (or $H$) into the integrand, this connection is more obvious, whereas it was, in the previous formulations of \PMVF s~\cite{Vogt2020}, hidden in the constraint set.

In common physical settings and in our approach, the variables $y$ and $q$ can handle the multidimensional case. 
However, in contrast to the H-J equation, the domain $\Omega$ can be multi-dimensional in our setting, while time is naturally one-dimensional. Our formulation can therefore generalize to the multivariate setting, which is not covered by the classical H-J equation.

As seen in Lemma~\ref{lemma:1}, the supremum in \eqref{eq:lifted_prob} can be approximated by a vector potential $p$ that is constantly zero along the graph of the lifted function.
This is reminiscent of Hamilton's optical-mechanical analogy \cite{joas2009classical}, in which the isocontours of Hamilton's principal function are orthogonal to the trajectories of the particles in the mechanical system.

Therefore, we can summarize our lifting approach as follows: We propose lifting variational problems of integral form into the space of Young measures by maximizing the (signed) residual of a generalized (multi-time) Hamilton-Jacobi equation.
\subsection{Existence of minimizers}\label{sec:Minimizers}
To our knowledge, while some lifting ap\-proach\-es have demonstrated the existence of minimizers in the total-variation setting \cite{vogt2018measure}, 
the more general setting remains largely unexplored. We provide a proof for our formulation, leveraging existing theory for Young measures, most notably Prokhorov's theorem \cite{prokhorovstheorem}.    
\begin{lemma}\label{lemma:minimizers}
Let $A$ be the set of Young measures as defined in \eqref{eq:Measureset} and $f$, $\F$ as in \eqref{eq:orig_prob}--\eqref{eq:lifted_prob}.
Assume that there exists a $\mu \in A$ so that $\F(\mu) < \infty$, and assume that
\begin{align}
    \left( (x,y) \mapsto -g^* \left( x,y,D_yp(x,y)\right) \right) \in C_b(\Omega \times \Gamma),
\end{align}
holds for all $p \in C_c^1(\Omega \times \Gamma, \R^n)$, where $C_b(\Omega \times \Gamma)$ denotes the space of continuous and bounded (scalar) functions on $\Omega \times \Gamma$.
Then the lifted problem \eqref{eq:lifted_prob} has a minimizer $\mu^* \in A$ such that $|\mathcal{F}(\mu^*)| < \infty$.
\end{lemma}
\begin{proof}
We start with the definition of the lifted energy,
\begin{align}
    \F(\mu) := \sup_{p \in C_c^1(\Omega \times \Gamma, \R^n)} \left\{ \int_{\Omega \times \Gamma} -\ddiv_x p(x,y) -g^*(x,y,D_yp(x,y)) \; d\mu(x,y)\right\}. \label{eq:lifted_prob2}
\end{align}
Note that every globally finite measure in $\M(\Omega \times \Gamma,\borel(\Omega \times \Gamma))$ and therefore every measure in $A$ can be interpreted as an element in the dual space of $C_b(\Omega \times \Gamma)$. The divergence term $-\ddiv_x p$ is bounded since $p$ is continuously differentiable and has compact support.
Since the second term of the integrand in equation \eqref{eq:lifted_prob2} lies in $ C_b(\Omega \times \Gamma)$ by assumption, we can consider the integral in \eqref{eq:lifted_prob2} as the dual pairing
\begin{align}
    \langle \mu, -\ddiv_x p -g^*(\cdot,\cdot,D_yp(\cdot,\cdot)) \rangle_{\M(\Omega \times \Gamma,\borel(\Omega \times \Gamma)),C_b(\Omega \times \Gamma)}
\end{align}
which is continuous in $\mu$ with respect to the narrow convergence of measures by definition \cite{buttazzo2014variational}. 
As $\F$ \eqref{eq:lifted_prob} is the supremum of narrowly continuous functionals, it is lower semi-continuous (with respect to the narrow convergence) \cite[Proposition 1.26]{rockafellar1998variational}.

Furthermore, since the Lebesgue measure is regular from below, we can find, for an arbitrary $\epsilon > 0$, a compact set $K_\epsilon \subset \Omega$, such that
\begin{align}
    \Leb(\Omega \setminus K_\epsilon) \leq \epsilon.
\end{align}
As $\Gamma$ is compact, $K_\epsilon \times \Gamma$ is compact as well. 
By the definition of Young measures,
\begin{align}
    \mu((\Omega \times \Gamma) \setminus (K_\epsilon \times \Gamma)) =  \Leb(\Omega \setminus K_\epsilon) \leq \epsilon
\end{align}
is fulfilled for every $\mu \in A$.
Hence, the family of finite measures $A$ is tight as in \cite[Definition~4.3.2]{buttazzo2014variational}.
Therefore, we can apply Prokhorov's compactness theorem for Young measures ~\cite{prokhorovstheorem}~\cite[Theorem 4.3.2]{buttazzo2014variational}, which states that $A$ is sequentially compact with respect to the narrow convergence of measures. While the original Prokhorov's theorem only provides relative compactness, we use the explicit result for Young measures, which ensures that a tight sequence in $A$ has a convergent subsequence that converges to a Young measure in $A$.

Hence, we can apply the direct method. Let $(\mu_k)$ be a minimizing sequence with $\mu_k \in A$ such that
\begin{align}
    \lim_{k \to \infty} \F(\mu_k) = \inf_{\mu \in A} \F(\mu).
\end{align}
and define $\mu^* = \lim_{j\to \infty} (\mu_{k_j})$ for a narrowly convergent subsequence of $(\mu_k)$, which exists since $A$ is sequentially compact.
By the lower semicontinuity, it follows that 
\begin{align}
    \F(\mu^*) \leq \lim_{j \to \infty} \F(\mu_{k_j}) = \inf_{\mu \in A} \F(\mu).
\end{align}
As the supremum in \eqref{eq:lifted_prob2} is not empty and the integral is the dual pairing as discussed above and therefore finite, we know that $\F(\mu^\ast)>-\infty$. Finally, by assumption, we know that $\inf_{\mu \in A} \F(\mu) < \infty$. Therefore, $\F(\mu^*) < \infty$ and the problem admits a finite minimizer.
\end{proof}
Note that this argument uses the compactness of $\Gamma$. For a non-compact $\Gamma$ and without special coercivity constraints,  the measures could ``escape'' to the boundary $\partial \Gamma$ or drift to infinity, such that the existence of minimizers is not guaranteed.

\subsection{Connections to previous approaches}\label{sec:connection}
In this section, we provide a more in-depth discussion on how the formulation relates to alternative approaches: calibrations, currents, and probability measure-valued functions (\PMVF s).
\subsubsection{Calibrations}
    The calibration setting \cite{pock2010global} considers a one-dimensional range $\Gamma \subset \R$. A function $u$ is represented as the characteristic function of its subgraph 
    \begin{align}
        \1_{\leq u}(x,y)= \begin{cases}
            1 &\text{ if } y \leq u(x), \\
            0 &\text{ otherwise,}
        \end{cases}
    \end{align}
    which is embedded in the convex set 
    \begin{align}
       U:=\{\bu \in \BV(\Omega \times \Gamma): \lim_{y \to \Gamma_{\min}} \bu(x,y) = 1, \; \lim_{y \to \Gamma_{\max}} \bu(x,y) = 0 \quad \forall x \in \Omega \}.
    \end{align}
    The corresponding lifted energy is defined as
    \begin{align}
        \inf_{\bu \in U} \F_\Cal(\bu), \quad \F_\Cal(\bu) := \sup_{\phi \in         \mathcal{K}_\Cal} \int_{\Omega \times \Gamma} \phi\; d D\bu,
    \end{align}
    identifying the distributional derivative $D\bu$ as a measure, which is valid due to $\bu$ being of bounded variation.
    The supremum is taken over the constraint set 
    \begin{align}
        \mathcal{K}_\Cal:=\{&\phi=(\phi_x,\phi_y) \in C(\Omega \times \Gamma, \R^n \times \R): \\
       &\phi_y(x,y)-g^*(x,y,\phi_x(x,y)) \geq 0\quad \forall x\in\Omega,\ y\in\Gamma\}.
    \end{align}
    This approach is also defined in terms of duality and includes the convex conjugate of~$g$ with respect to the last argument in the definition of $K$. In contrast to our setting, derivative operators $D\bu$ are applied to the primal variables, while in our setting the derivative operators $\ddiv_x, D_y$ act on the dual potential $p$ \eqref{eq:lifted_prob}.
    
    It can be shown that, in the infimum, the functions $\bu \in \BV(\Omega \times \Gamma)$ must be \emph{decreasing a.e.} in the $y$-direction, as otherwise increasing $\phi_y$ would result in an increased lifted energy $\F_\Cal(\bu)$. Since $\phi_y$ is not bounded from above by $\mathcal{K}_\Cal$, this would yield $F_\Cal(\bu)=+\infty$. 
    Therefore, the partial distributional derivative  $-D_y{\bu}(x,\cdot)$ can be interpreted a.e. as a probability measure over $\Gamma$ and $\bu(x,\cdot)$ as the \emph{inverse cumulative distribution} of a given slice of a Young measure $\mu_x$. For the characteristic function of the subgraph of a differentiable function $u$, the distributional derivative reads
    \begin{align}
      D\bu = \begin{pmatrix}
          \nabla u \\
          -1\\
      \end{pmatrix} \frac{\mathcal{H}|_{\mathcal{G}(u)}}{\sqrt{1+|\nabla u|^2 }} = \begin{pmatrix}
          \nabla u \\
          -1\\
      \end{pmatrix} \mu_u,
      \label{eq:Hausdorfmeasure}
    \end{align}
    where $\mathcal{H}$ denotes the $n$-dimensional Hausdorff-measure. Consequently,
    $\nabla u$ can be inferred by normalizing the last component in $D\bu$.
    However, in our measure-based setting, we have no such direct access to the gradient of $u$ from the graph measure representation alone. 
    Fortunately, information about $\nabla u$ can still be recovered via duality in the supremum by integrating against the potential function and including the differential operators $\ddiv_x$ and $D_y$ in the lifted functional \eqref{eq:lifted_prob}; see also Lemma~\ref{lemma:1} and \eqref{eq:decoupled}. 

\subsubsection{Currents}
    In the setting of currents \cite{mollenhoff2019lifting}, a function $u:\Omega \to \Gamma$ is represented by its graph interpreted as an \emph{oriented} (sub-)manifold of dimension $n$ embedded in the $(n+k)$-dimensional space $\Omega \times \Gamma$. Considering the linear hull of such manifolds leads to the space of currents. This idea is theoretically underpinned by the following observation. Every smooth oriented submanifold $M$ induces a linear functional on the space of continuous compactly supported $n$-forms by integration:
    \begin{align}
        L_M(w) := \int_M w \;\;\in \R.
    \end{align}
    This way, oriented $n$-dimensional manifolds can be interpreted as elements in the dual space of $n$-forms. This space is called the space of currents.
    Our approach differs mainly from the current setting in that the elements in the lifted space do not directly encode the orientation of the lifted graph.
    In \cite{mollenhoff2019lifting}, the variational problem is lifted to the space of currents $\T(\Omega \times \Gamma)$, which are \emph{representable by integration}. This means, that $T \in \T(\Omega \times \Gamma)$ if there exists a measure $|T|\in \M(\Omega \times \Gamma,\borel(\Omega \times \Gamma))$ and a normalized \emph{orientation map} $\bar{T} \in C(\Omega \times \Gamma,\Delta_n\R^{n+k})$, such that 
    \begin{align}
        T(w) := \int_{\Omega \times \Gamma} \langle w(x,y), \bar{T}(x,y) \rangle\; d |T|(x,y)
    \end{align}
    for $n$-forms $w$. 
    After identifying a suitable, problem-specific subset of currents $L$, the lifted problem reads 
    \begin{align}
        \inf_{T \in L \subset \T(\Omega \times \Gamma)} \F_\cur(T), \quad  \F_\cur(T) := \sup_{w \in \mathcal{K}_\cur} \{ T(w) \}
    \end{align}
    with 
    \begin{align}
    \mathcal{K}_\cur:=\{w \in C_c^0(\Omega \times \Gamma, \Delta^n\R^{n+k}): \bar{g}^*(x,y,w(x,y)) \leq 0 \quad  \forall (x,y) \in \Omega \times \Gamma\}, 
    \end{align}
    for which a generalized polyconvex extension $\bar{g}$ of the integrand $g$ is needed. 
    Intuitively, the space of $n$-currents can be understood as the formal vector space of $n$-dimensional oriented submanifolds. As such, there also exists a boundary operator on the space of currents. This approach is useful if one is interested in lifting boundary terms or if the integrand is only polyconvex with respect to the third component. Here, we do not deal with problems of this kind, so we arrive at a more efficient formulation. Indeed, our theoretical results (Lemma~\ref{lemma:1} and Lemma~\ref{lemma:minimizers}) show that including the graph orientation in the lifted energy, which entails computational overhead, is often unnecessary. 
    
\subsubsection{Probability Measure-Valued Functions (\PMVF s)}
    Our approach is most closely aligned with the \PMVF \,formulation \cite{lellmann2013total,Vogt2020}. 
    \begin{definition}[Probability-measure-valued function]
    \label{def:PMVF}
    A probability-measure-valued function (\PMVF) is an
    almost everywhere defined map
    \[
        v:\Omega\to\Prob(\Gamma)
    \]
    such that
    \[
        x\longmapsto v_x(B)
    \]
    is Lebesgue measurable for every
    $B\in\borel(\Gamma)$. 
    \end{definition}
    In this setting, the original function $u$ is represented by defining a family of Dirac measures via the \PMVF \,$v_u$ as
    \begin{equation}
        v_u(x) := \delta_{u(x)} \in \Prob(\Gamma, \borel(\Gamma)).
    \end{equation} As the space of probability measures is convex, \PMVF s form a convex superset of these Dirac measure-valued functions.    
    The corresponding lifted problem reads:
    \begin{gather}
    \inf_{v} \; \F_{\PMVF}(v), \nonumber \\
    \F_{\PMVF}(v):=\! \!\! \sup_{\substack{p \in C_c^1(\Omega \times \Gamma, \R^n) \\q \in C(\Omega \times \Gamma,\R)}}  \left\{\int_\Omega \langle -\ddiv_x p(x,\cdot)+ q(x,\cdot), v(x) \rangle \; dx : (D_y p, q) \in \mathcal{K}_{\PMVF} \right\}, \label{eq:previous_lifted_setting}
    \end{gather}
    where the infimum is taken over the set of \PMVF s  $v: \Omega \to \Prob(\Gamma, \borel(\Gamma))$ and the constraints of the dual variables are defined as
    \begin{align}
        \mathcal{K}_{\PMVF}:= \big\{ (P,q) &\in C(\Omega \times \Gamma, \R^{n \times k} \times \R): \label{eq:previous_lifted_setting_constraint}\\
        & g^*(x,y,P(x,y)) + q(x,y) \leq 0 \quad \forall x \in \Omega, \ y \in \Gamma \big\}. \nonumber
    \end{align}
    The same differential operators for $p$ as in our setting appear.
    However, there are two primary differences:
    \begin{itemize}
        \item Instead of the pointwise approach of \PMVF s, we emphasize the geometric viewpoint by considering measures concentrated on entire function graphs. This shift in viewpoint led to our proof of the existence of minimizers and to a connection between PMVF-based and current-based lifting, which treats function graphs as oriented manifolds in the lifted domain.
        \item In all previous approaches, the dual variables appear in the lifted energy in a fully linear term, mostly in the form of a specific dual pairing.  
        Instead, one obtains nonlinear constraints for the dual variables of a similar kind, including the convex conjugate $g^*$ with respect to the third component. 
        By considering integrands with a continuous convex conjugate, we can shift this nonlinear term into the lifted energy, thereby eliminating the need to apply a projection operator. This shift also establishes the connection to Hamiltonian mechanics (Sec.~\ref{sec:Hamiltonian}), which was obfuscated by the previous formulations. 
    \end{itemize}
    Nevertheless, the formulations are largely equivalent in the sense that -- apart from potential regularity issues -- we can map each Young measure to a probability measure-valued function defined almost everywhere and vice versa without changing the energy functional $\F$. 

    As the precise definition and regularity assumption on \PMVF s vary slightly throughout the literature, we follow here a definition compatible with~\cite{Vogt2020}: We require that \PMVF s $v:\Omega \to \Prob(\Gamma)$ are defined almost everywhere so that $x \mapsto v_x(B)$ is (Lebesgue-)measurable for every measurable $B \in \borel(\Gamma)$. For $\Gamma$ being separable and completely metrizable, as is the case for $\Gamma \subset \R^k$, this coincides with the concept of weak measurability in \cite{vogt2018measure}.

    With this definition, we can identify PMVFs with Young measures using disintegration \cite{ambrosio2005gradient}, a well-known result that we repeat here in our setting for completeness:

\begin{lemma}\label{lemma:3}
Assume that $-g^*(\cdot,\cdot,\nabla_y p(\cdot,\cdot)) \in C(\Omega \times \Gamma)$ for every $p \in C^1(\Omega \times \Gamma)$. Then, for every \PMVF~ $v:\Omega \to \Prob(\Gamma)$ defined as above, we can find a Young measure $\mu \in A$ and vice versa, so that 
\begin{align}
    \F_{\mathrm{\PMVF}}(v)=\F(\mu)
\end{align} for the lifted energies in 
\eqref{eq:lifted_prob} and \eqref{eq:previous_lifted_setting}.
\end{lemma}
\begin{proof}
    
    We repeat the main steps in \cite{ambrosio2005gradient,michel1994large} using our notation.
    Let $v:\Omega \to \Prob(\Gamma)$ be a \PMVF~as in Definition \ref{def:PMVF}. 
    We define the corresponding measure $\mu_v$ by
    \begin{align}
        \mu_v(B):= \int_\Omega \int_\Gamma \mathbf{1}_B(x,y) \; d v_x(y) \; dx \label{eq:probtoA}\quad \forall  B \in \borel(\Omega \times \Gamma).
    \end{align}
    As $\mathbf{1}_{B}$ is nonnegative and measurable, we can invoke the monotone class theorem~\cite{ambrosio2005gradient}, and immediately guarantee measurability of the inner integrand
    \begin{align}
        x \mapsto \int_\Gamma \mathbf{1}_B(x,y) \; d v_x(y),
    \end{align}
    which shows that the expression \eqref{eq:probtoA} is well-defined.
    Take now an arbitrary measurable set  $C \subset \Omega$. Then $\pi_x^{-1}(C) = C \times \Gamma$ and 
    \begin{align}
        \mu_v(C \times \Gamma):= \int_\Omega \int_\Gamma \mathbf{1}_{C \times \Gamma}(x,y) \; d v_x(y) \; dx = \int_\Omega \mathbf{1}_{C}(x) dx = \Leb(C),
    \end{align}
    hence $\mu_{v}$ fulfills the projection condition $\pi_x \# (\mu_v)= \Leb$.
    Moreover, since $v_x$ is a non-negative measure, it follows that:
    \begin{align}
        \int_\Gamma \mathbf{1}_B(x,y) \; d v_x(y) &\geq 0 \quad &\forall B \in \borel(\Omega \times \Gamma)\\
        \implies \quad \mu_v(B) &= \int_\Omega \int_\Gamma \mathbf{1}_B(x,y) \; d v_x(y)\; dx \geq 0 &\forall B \in \borel(\Omega \times \Gamma). 
    \end{align}
    Thus, the positivity of $\mu_v(B)$ is also guaranteed.

    The backward step follows from the disintegration theorem \cite[Theorem~5.3.1]{ambrosio2005gradient}.
    Technically, this theorem is often only defined for probability measures, but can easily be extended to finite measures on $\Omega \times \Gamma$ by a reparameterization trick, turning Young measures $\mu \in A$ into a probability measure: 
    \begin{align}
        \mu_{\prob} := \frac{1}{|\Omega|} \mu, \quad \Leb_{\prob} := \frac{\Leb}{|\Omega|} \quad \text{ so that }  \pi_x \# \mu_{\prob} = \Leb_{\prob}.
    \end{align}
    These are indeed probability measures, since $\mu(\Omega \times \Gamma)= \Leb(\Omega)=: |\Omega|$ for every $\mu \in A$.
    This step makes the disintegration theorem applicable, which ensures that we can find a family of probability measures $v(x):=\mu_x \in \Prob(\Gamma,\borel(\Gamma))$ for a.e. $x \in \Omega$ so that the equality
    \begin{align}
        \int_{\Omega \times \Gamma} g(x,y)\; d\mu_{\prob}(x,y) = \int_\Omega \left( \int_\Gamma g(x,y) d\mu_x(y) \right)\; d\Leb_{\prob}(x) 
    \end{align}
    holds for every measurable $g: \Omega \times \Gamma \to \R_{\geq 0}$.
    Multiplying everything by $|\Omega|$ yields
    \begin{align}
        \int_{\Omega \times \Gamma} g(x,y)\; d\mu(x,y) = \int_\Omega \left( \int_\Gamma g(x,y) d\mu_x(y) \right)\; dx. \label{eq:main_equality}
    \end{align}
    However, in our setting, we also need to allow negative integrands. 
    Fortunately, the disintegration theorem \cite{ambrosio2005gradient} can be extended to integrable functions $g$ on $\Omega \times \Gamma$, following the classical approach by splitting such functions $g$ into a positive $g^+$ and a negative $ g^-$ part:
    \begin{align}
        \int_{\Omega \times \Gamma} g(x,y)\; d\mu(x,y) &:= \int_{\Omega \times \Gamma} g^+(x,y)\; d\mu(x,y) \\
        & \qquad \qquad - \int_{\Omega \times \Gamma} g^-(x,y)\; d\mu(x,y), \nonumber \\
        \int_\Omega \left( \int_\Gamma g(x,y)\; d\mu_x(y) \right)\; dx &:= \int_\Omega \left( \int_\Gamma g^+(x,y)\; d\mu_x(y) \right) dx \\
        & \qquad \qquad - \int_\Omega \left( \int_\Gamma g^-(x,y) d\mu_x(y) \right) dx. \nonumber
    \end{align}
    Afterward, the disintegration can be applied separately for each term in the sum, which shows that the equality also holds for integrable functions. 
    Note that we use the compact left-hand side of \eqref{eq:main_equality} \emph{before disintegration}, while the \PMVF~ formulation \cite{lellmann2013total, Vogt2020} uses the right side \emph{after slicing the measures}. 
    As the final step, we note that the variable $q$ in the lifted \PMVF~ energy \cite{Vogt2020}  
should be chosen as 
\begin{equation}
q(x,y) = -g^*(x,y,D_y p(x,y))
\end{equation}
in \eqref{eq:previous_lifted_setting}--\eqref{eq:previous_lifted_setting_constraint} for given $p$. Due to the positivity of $v(x)$, maximizing $q(x,y)$ pointwise will also maximize \eqref{eq:previous_lifted_setting}. This choice of $q$ is possible, since we assume that 
$g^*$ is continuous, thus 
$q=-g^*(\cdot,\cdot,\nabla_y p(\cdot,\cdot)) \in C(\Omega \times \Gamma,\R)$ is feasible and maximizes the integrand pointwise. Inserting this choice for $q$ into \eqref{eq:previous_lifted_setting} and enforcing the necessary boundary conditions onto $p$ leads to our formulation. 
\end{proof}
    In summary, our formulation lies between currents and \PMVF s. While we emphasize the geometric viewpoint by considering measures in $\Omega \times \Gamma$ concentrated on the entire function graphs, we argue that explicitly including the orientation, as in current-based formulations, is redundant for our purposes. Implicitly, we do retain 
    information about the distributional derivative $Du$, which yields the corresponding orientation for graph measures $\mu_u$, via the dual variables $p$ in the supremum \eqref{eq:lifted_prob}. While our formulation is equivalent to the \PMVF~setting, it allows us to efficiently prove the existence of minimizers and to characterize the connections to other lifting approaches by reformulating the problem in terms of Young measures. Moreover, the compact formulation 
    serves as a starting point for efficient optimization. 
\section{Numerical Details}


\subsection{Specialized Integrands}
In our numerical experiments, we consider integrands $g: \Omega \times \Gamma \times \R^{k \times n} \to \R$ of the special form
\begin{align}
    g(x,y,D) = s(x,y)+ r(D),
\end{align}
consisting of a data term $s:\Omega \times \Gamma \to \R $ and a regularization term $r:\R^{k \times n} \to \R $.
The convex conjugate $g^*$ with respect to the last component then becomes
\begin{align}
    g^*(x,y,D) = -s(x,y)+ r^*(D).
\end{align}
Substituting this expression into \eqref{eq:lifted_prob} leads to
\begin{align}
    \F(\mu) =& \int_{\Omega \times \Gamma} s(x,y) \; d\mu(x,y)  &(S)\label{eq:easy_lifted_prob} \\&+ \sup_{p \in C_0^1(\Omega \times \Gamma, \R^n)} \int_{\Omega \times \Gamma} -\ddiv_x p(x,y) -r^*(D_yp(x,y)) \; d\mu(x,y), &(P) \nonumber
\end{align}
i.e., the objective also splits into two terms.
The data term $s$ appears as a simple linear term $(S)$ with respect to the pairing with the Young measure $\mu$, and is independent of the dual vector field $p$, which affects only the regularization term. This is convenient, since the minimum/maximum of a linear functional over the convex feasible set $A$ 
is attained at the extreme points of $A$ in the sense of convex sets. In our case, these vertices are simply the graph measures $\mu_u$ of functions $u: \Omega \to \Gamma$, which can later be projected onto possible solutions of the original problem. This shows that, at least in the case of no regularization (i.e., $r \equiv 0$), the solution of the lifted problem $\F$ consists of convex combinations of graph measures \eqref{eq:orig_prob}, which can be related to functions but not necessarily $C^1$ functions.

In our experiments, we employed regularization terms of the form
\begin{align}\label{eq:regularizers}
    r(D)= \frac{\|D\|_F^p}{p}, \quad r^*(D)= \frac{\|D\|_F^q}{q}, \quad \frac{1}{p}+\frac{1}{q}=1,
\end{align}
where $\|\cdot\|_F$ denotes the rotation-invariant Frobenius matrix norm.

\subsection{Collapsing the Young measure to an integral solution}
The relationship between solutions of the lifted and original problems is notoriously difficult to determine and varies from setting to setting. In the most general sense, we would like to define a map $K: A \to \{u:\Omega \to \Gamma\}$ that maps solutions of the lifted problem (i.e., measures) to feasible points of the original problem \eqref{eq:orig_prob} (i.e., functions) -- ideally in a way that preserves optimality. One theoretical limitation is that we do not establish conditions ensuring that $K(\mu)$ lies in the right function space, which would require further work and results, nor do we provide an energy bound between the lifted energy and the energy of the collapsed state. 
Naturally, if a measure is concentrated on the graph of a function, this map should recover the function itself,
\begin{align}
    K(\mu_u)=u.
\end{align}
Previous approaches \cite{Vogt2020,mollenhoff2019lifting} satisfy this property by taking the center of mass for each $x \in \Omega$.
Restated in the language of Young measures, this becomes
\begin{align}
(K_{\text{mean}}\mu)(x):= \int_\Gamma y \; d\mu_x(y), \label{eq:barycenter_collapse}
\end{align}
which can be defined for $\Leb$-almost every $x \in\Omega$ by disintegration.
This, however, is by no means the only way to preserve graph measures. 
As a comparison, we also investigate a peak-picking approach: We fix a neighborhood size $\eps>0$ and compute a peak of the (windowed) density,
\begin{align}
y_{\text{peak}} \in \arg\max_{y \in \Gamma} \mu_x \left( B_\epsilon(y) \right). \label{eq:calculating peak}
\end{align}
If more than one maximizer exists, we arbitrarily choose one.
The center of mass is then computed locally around the peak:
\begin{align}
(K_{\text{peak}}\mu)(x) &:= \frac{1}{\mu_x \left( B_\epsilon(y_{\text{peak}}) \right) }\int_{B_\epsilon(y_{\text{peak}})} y \; d\mu_x(y). \label{eq:barycenter_peak} 
\end{align}
This approach is targeted towards multimodal distributions, where the plain center of mass can generate points far from any peak in the distribution.

In our numerical experiments, we choose $\eps$ to correspond to a $2\times2$ window over the discretized two-dimensional range $\Gamma \subset \R^2$, which aligns with the parametrization of the measure in the section below.

\subsection{Discretization}
In order to formulate the parametrization of $\mu$ and $p$, we denote their discretized counterparts by $\mu^h$ and $p^h$. This, of course, relies heavily on the discretization of $\Omega$ and $\Gamma$. As we will see, the latter adapts to the different purposes. In Fig.~\ref{fig:grids}, we display the three types of grids we use. 
\subsubsection{Grids}
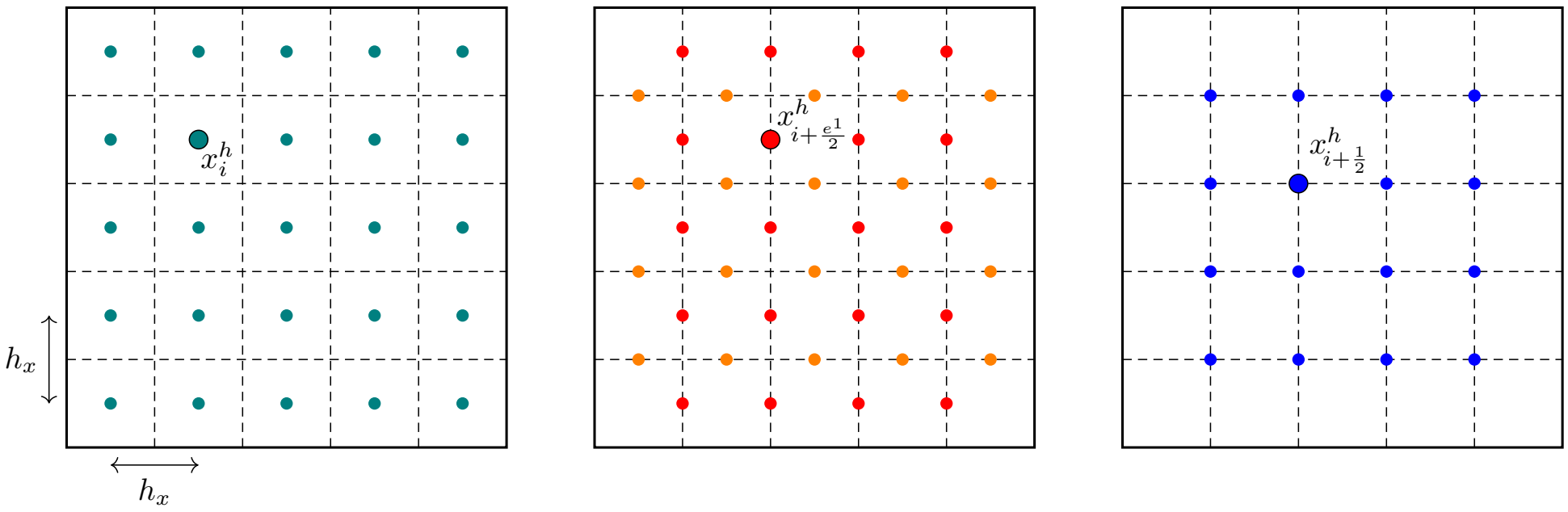
\begin{figure}[tbp]
\centering
\resizebox{\linewidth}{!}{
\begin{tikzpicture}[
]

\begin{scope}[shift={(0.5,0.5)}]
        
        \def\n{4}
        \def\h{1}
    \draw[thick]
        (-0.5,-0.5) rectangle (4.5,4.5);

        \foreach \i in {0,...,3}{
            \draw[densely dashed] ({\i+0.5},-0.5)--({\i+0.5},{\n+0.5});
            \draw[densely dashed] (-0.5,{\i+0.5})--({\n+0.5},{\i+0.5});
        }
        
        \foreach \i in {0,...,4}{
            \foreach \j in {0,...,4}{
                \fill[teal] (\i,\j) circle (2pt);
            }
        }
        
        \filldraw[fill=teal, draw=black] (1,3) circle (3pt);
        \node(Labelxi)[below right] at (0.9,3.1) {$x_i^h$};
        
        \draw[<->] (0,-0.7) -- (1,-0.7);
        \node at (0.5,-1) {$h_x$};
        
        \draw[<->] (-0.7,0) -- (-0.7,1);
        \node[left] at (-0.7,0.5) {$h_x$};
        

\end{scope}

\begin{scope}[shift={(6.5,0.5)}]
        
        \def\n{4}
        \def\h{1}
    \draw[thick]
        (-0.5,-0.5) rectangle (4.5,4.5);

        \foreach \i in {0,...,3}{
            \draw[densely dashed] ({\i+0.5},-0.5)--({\i+0.5},{\n+0.5});
            \draw[densely dashed] (-0.5,{\i+0.5})--({\n+0.5},{\i+0.5});
        }
        
        \foreach \i in {0,...,3}{
            \foreach \j in {0,...,4}{
                \fill[red] ({\i+0.5},\j) circle (2pt);
            }
        }

        \foreach \i in {0,...,4}{
            \foreach \j in {0,...,3}{
                \fill[orange] (\i,{\j+0.5}) circle (2pt);
            }
        }

        \filldraw[fill=red, draw=black] (1.5,3) circle (3pt);
        \node(Labelxi)[right] at (1.45,3.18) {$x_{\!i+\frac{e^1}{2}}^h$};

\end{scope}

\begin{scope}[shift={(12.5,0.5)}]
        
        \def\n{4}
        \def\h{1}
    \draw[thick]
        (-0.5,-0.5) rectangle (4.5,4.5);

        \foreach \i in {0,...,3}{
            \draw[densely dashed] ({\i+0.5},-0.5)--({\i+0.5},{\n+0.5});
            \draw[densely dashed] (-0.5,{\i+0.5})--({\n+0.5},{\i+0.5});
        }
        
        \foreach \i in {0,...,3}{
            \foreach \j in {0,...,3}{
                \fill[blue] ({\i+0.5},{\j+0.5}) circle (2pt);
            }
        }

        \filldraw[fill=blue, draw=black] (1.5,2.5) circle (3pt);
        \node(Labelxi)[above right] at (1.5,2.5) {$x_{\!i+\frac{1}{2}}^h$};
\end{scope}

\end{tikzpicture}
}

\caption{Grids used for discretization of the lifted problem: The (primal) measures $\mu^h$ use a cell-centered grid $\Omega^h$ (left), while the dual variables $p^h$ are discretized on a staggered grid $\Omega^h_\mathfrak{s}$ (center). The convex conjugate $r^*$ in \eqref{eq:easy_lifted_prob} is evaluated on a nodal grid $\Omega^h_\mathfrak{n}$ (right).
This construction generalizes to arbitrary dimensions.}
\label{fig:grids}
\end{figure} 
We start by introducing $\Omega^h$ and $\Gamma^h$, \emph{cell-centered} grids on the domain and range with spacing $h_x$ and $h_y$, respectively (Fig.~\ref{fig:grids}). 
We parametrize individual grid points  $x^h_i \in \Omega^h \subset \R^n$ and  $y^h_j \in \Gamma^h \subset \R^k$ with multiindices $i$,$j$ from the sets 
\begin{align}
    [m_x]&:= \big\{(i_1,i_2,\dots,i_n):\
    i_1 \in \{1,2,\dots,m_{x_1}\} ,  \dots , i_n \in \{1,2,\dots,m_{x_n}\} \big\}, \\
    [m_y]&:= \big\{(j_1,j_2,\cdots,j_k): \
    j_1 \in \{1,2,\dots,m_{y_1}\} ,  \dots , j_k \in \{1,2,\dots,m_{y_k}\} \big\},
\end{align}
so that $x^h_i - x^h_k = h_x(i_1 - k_1, ..., i_n - k_n)^\top$.
The integers $m_{x_1}, \ldots, m_{x_n}$ and $m_{y_1}, \dots, m_{y_k}$ describe the number of grid points on the individual dimensions of $\Omega$ and $\Gamma$.
Thus we can describe the grids on $\Omega$ and $\Gamma$ as
\begin{align}
    \Omega^h = \{x^h_i: i \in [m_x]\} \subset \Omega \quad \text{ and } \quad \Gamma^h := \{y^h_j: j\in[m_y]\} \subset \Gamma.
\end{align}
To differentiate, we will denote the grid $\Gamma^h$ on $\Gamma$ as the label grid. 
The full regular grid over $\Omega \times \Gamma$ takes the form
\begin{align}
    \Omega^h \times \Gamma^h := \left\{(x^h_i,y^h_j) \in \Omega \times \Gamma: \; i\in [m_x], j\in [m_y]\right\}.
\end{align}
The grid points in $\Omega^h$ can be understood as centers of cells partitioning $\Omega$ with the volume $V_x= h_x^n$. This quantity will reappear in the discretized lifted energy. 

We will also encounter \emph{staggered grids} on $\Omega$, with grid points located on the cell faces. Their construction is performed by shifting regular grid points $x_i^h \in \Omega^h$ by $\frac{h_x}{2}$ along the coordinate axes. In detail, staggering along the $l$-th axis yields the grid we denote by $\Omega^h + \frac{e^l}{2}$, 
where $e^l$ is the $l$-th unit vector in $\R^n$. In order to parametrize the resulting grid points, we introduce non-integer multiindices by
\begin{align}
    x^h_{i+\frac{e^l}{2}}:= \frac{x^h_{i}+x^h_{i+e^l}}{2}.
\end{align}
To make the notation rigorous, let
\begin{align}
    \left[m_x+ \frac{e^l}{2}\right] := \left\{i+\frac{e^l}{2}: i \in [m_x], i_l < m_{x_l}\right \}
\end{align}
and therefore 
\begin{align}
    \Omega^h + \frac{e^l}{2} := \left\{ x_i^h \in \Omega : i \in \left[m_x+ \frac{e^l}{2}\right] \right\}.
\end{align}
The (entirely) staggered grid is then given by $\Omega^h_{\mathfrak s} := \bigcup_{l=1}^n (\Omega^h + \frac{e^l}{2})$.


Additionally, we need to define interpolation centers, in which we later evaluate the Jacobian matrix of the dual vector field. For this purpose, we use a \emph{nodal grid}, given by grid points
\begin{align}
    x^h_{i+\frac{1}{2}}:= x^h_{i}+\frac{h_x}{2} \mathbf{1},
\end{align}
rigorously defining
\begin{align}
    \left[m_x+ \frac12 \right] := \left\{ i+\frac12: i \in [m_x], i_l < m_{x_l} \forall l \in \{1,\dots, n\} \right\}
\end{align}
and therefore 
\begin{align}
    \Omega^h_{\mathfrak n} := 
    \left\{ x_i^h \in \Omega : i \in \left[m_x+ \frac12 \right] \right\}.
\end{align}

\subsubsection{Discretization of the primal variables $\mu$}\label{sec:measure_param}
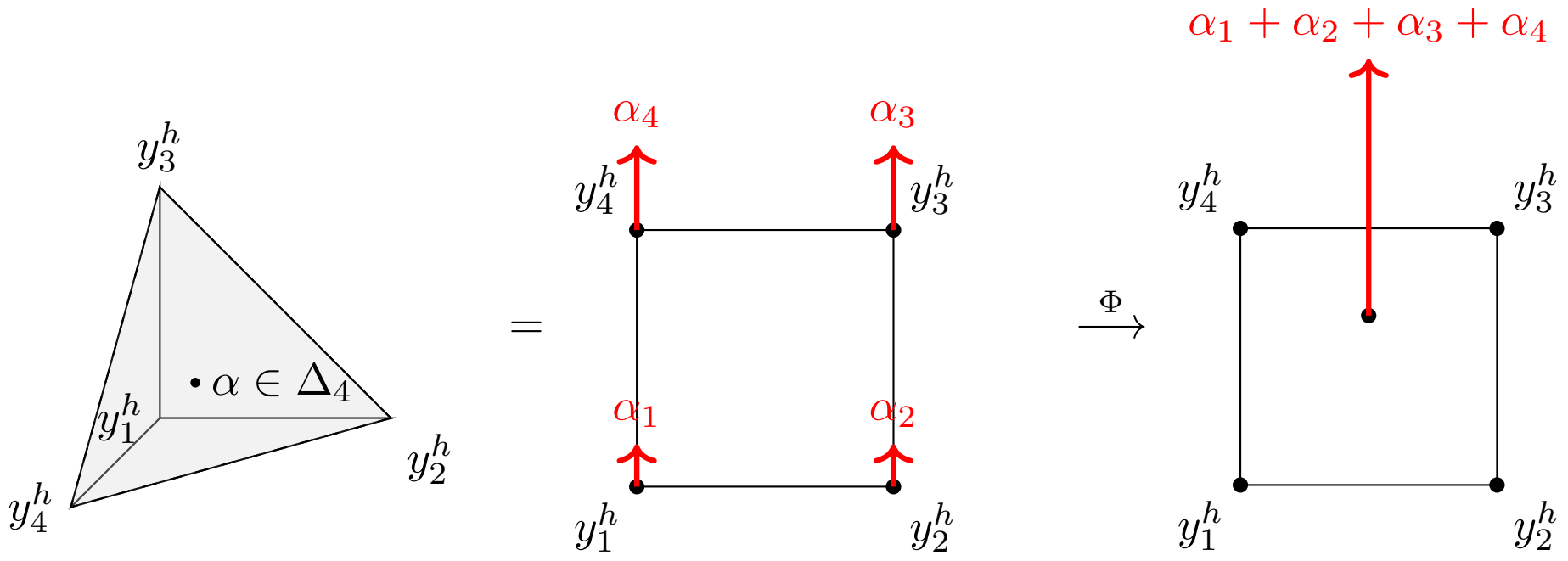
\begin{figure}
\centering

\begin{minipage}[c]{0.3\linewidth}
\tdplotsetmaincoords{70}{135}
\begin{tikzpicture}[scale=1.8]

  \coordinate (A) at (0,0,0);
  \coordinate (B) at (1,0,0);
  \coordinate (C) at (0,1,0);
  \coordinate (D) at (0,0,1);

  \node[below right] at (B) {$y^h_2$};
  \node[above]       at (C) {$y^h_3$};
  \node[left]       at (D) {$y^h_4$};

  \filldraw[fill=gray!10,draw=black] (A)--(B)--(C)--cycle;
  \filldraw[fill=gray!10,draw=black,opacity=0.9] (A)--(B)--(D)--cycle;
  \filldraw[fill=gray!10,draw=black,opacity=0.9] (A)--(C)--(D)--cycle;
  \filldraw[fill=gray!10,draw=black,opacity=0.3] (B)--(C)--(D)--cycle;

  \draw[dashed] (B)--(C);
  \draw[dashed] (B)--(D);
  \draw[dashed] (C)--(D);
  
  \node[left]  at (A) {$y^h_1$};

  \coordinate (X) at (0.25,0.25,0.25);
  \fill (X) circle (0.6pt) node[right] {$\alpha \in \Delta_4$};
\end{tikzpicture}
\end{minipage}
$=$
\begin{minipage}[c]{0.3\linewidth}
\begin{tikzpicture}[scale=2]

  \draw (0,0) rectangle (1,1);

  \fill (0,0) circle (0.03) node[below left] {$y_1^h$};
  \fill (1,0) circle (0.03) node[below right] {$y^h_2$};
  \fill (1,1) circle (0.03) node[above right] {$y^h_3$};
  \fill (0,1) circle (0.03) node[above left] {$y^h_4$};

  \draw[->,very thick,red] (0,0) -- ++(0,0.33/2) node[above] {$\alpha_1$};
  \draw[->,very thick,red] (1,0) -- ++(0,0.33/2) node[above] {$\alpha_2$};
  \draw[->,very thick,red] (1,1) -- ++(0,0.66/2) node[above] {$\alpha_3$};
  \draw[->,very thick,red] (0,1) -- ++(0,0.66/2) node[above] {$\alpha_4$};


\end{tikzpicture}
\end{minipage}
$\overset{\Phi}{\longrightarrow}$
\raisebox{0.37cm}
{\begin{minipage}[c]{0.3\linewidth}
\begin{tikzpicture}[scale=2]

  \draw (0,0) rectangle (1,1);

  \fill (0,0) circle (0.03) node[below left] {$y^h_1$};
  \fill (1,0) circle (0.03) node[below right] {$y^h_2$};
  \fill (1,1) circle (0.03) node[above right] {$y^h_3$};
  \fill (0,1) circle (0.03) node[above left] {$y^h_4$};

  \coordinate (XC) at (0.5,0.66);
  \fill (XC) circle (0.03);

  \draw[->,very thick,red] (XC) -- ++(0,1) 
    node[above] {$\alpha_1+\alpha_2+\alpha_3+\alpha_4$};


\end{tikzpicture}
\end{minipage}}
\caption{In order to represent probability measures on $\Gamma$, we employ a vector $\alpha$ of positive weights on the nodes of a grid on $\Gamma$, which can be viewed as a point in the unit simplex (left). However, the corresponding measure is not simply assumed to be a linear combination of Dirac measures at the grid points (center), as this would introduce grid bias. Instead, we use a map $\Phi$ that allows the locations of the Diracs to shift from their grid points, ultimately allowing us to parameterize Dirac measures at arbitrary locations in $\Gamma$ (right).
}
\label{fig:parametrize}
\end{figure}

The parameterization of the set $A$ in \eqref{eq:Measureset} deserves a more detailed discussion, as it is crucial in order to obtain accurate solutions. As a first step, after fixing the cell-centered grid  $\Omega^h$, we assign to each point $x^h_i\in\Omega^h$ a parametrized probability measure $\mu_i^h$ on the range $\Gamma$, ensuring that the projection constraint in~\eqref{eq:Measureset} is satisfied.

However, parameterizing the set of probability measures on the range $\Gamma$ is more intricate. The straightforward approach of fixing a cell-centered label grid $\Gamma^h$ 
and parameterizing the probability measures as a weighted sum of Dirac measures on the label grid,
\begin{equation}
\mu_i^h = \sum_{j\in [m_y]} \alpha_{i,j} \delta_{y^h_j}. \label{eq:diracs-on-labels}
\end{equation}
or, alternatively, as a piecewise constant density over some partition of $\Gamma$, typically yields discretized problems that can be formulated as finite-dimensional linear programs for the lifted data term. In fact, the lifted term (S) in \eqref{eq:easy_lifted_prob} can be understood as an infinite-dimensional linear program in the continuous setting. As linear programs tend to have solutions on the vertices of the constraint set, this drives the solution towards probability measures that are located exactly on labels~\cite{mollenhoff2016sublabel}. This severely limits the resolution of the integrand $g$ \eqref{eq:lifted_prob} with respect to $y \in \Gamma$ and can cause the recovered functions to exhibit piecewise-constant behavior, especially if a total variation regularizer is used.

In this work, we propose a discretization of $\mathcal{P}(\Gamma)$ that accounts for this issue.
Analogously to \eqref{eq:diracs-on-labels}, we start with the cell-centered label grid $\Gamma^h$ and parameterize (a subset of) the probability measures on $\Gamma$ by starting with a vector $\gamma\in\R^{m_y}$. Since $\gamma$ is not subject to any constraints, it can be easily generated, for example, via a general neural architecture.

We map $\gamma\in\R^{m_y}$ to the (open) finite probability simplex
\begin{align}
\Delta_{m_y}:= \{\alpha \in \R^{m_y}: \alpha > 0, {\textstyle\sum_{j \in [m_y]} \alpha_j=1} \}\label{eq:finitesimplexs} 
\end{align}
via the softmax function
\begin{align}
    \softmax: \R^{m_y} \to \Delta_{m_y},\quad \softmax(\gamma)_i := \frac{e^{\gamma_i}}{\sum_{j \in [m_y]} e^{\gamma_j}}.
\end{align}
In a second step, we map from the finite probability simplex to a discrete probability measure that is \emph{no longer} only supported on the labels $y^h_j$ by the nonlinear map (Fig.~\ref{fig:parametrize})
\begin{align}
\Phi&: \Delta_{m_y} \to \Prob(\Gamma),\\
\Phi(\alpha)&:= \sum_{j \in [m_y]}    \alpha_j \delta_{M_\alpha(j)}, \quad M_\alpha(j) = \frac{1}{\sum_{\ell \in N(\alpha_j)} \alpha_\ell }\sum_{\ell \in N(\alpha_j)} \alpha_\ell y^h_\ell \in \Gamma. \label{eq:shift}
\end{align}
The operator $M$ computes the local center of mass, while only accounting for the values at the label $y^h_j$ itself and its neighbors. In our implementation, we used a rectangular grid and 8-neighborhoods for a two-dimensional range $\Gamma$.

This approach yields a sum of Dirac measures, with the height of each Dirac measure equal to the value of the corresponding coordinate in the finite simplex. However, and crucially, the position of each Dirac impulse is shifted from the original rectangularly arranged labels in $\Gamma^h$ depending on the weights assigned to the neighboring labels in the grid. Our final discretization is thus given by $\Gamma^h_\alpha = \{M_\alpha(j): j \in [m_y]\}$ for some $\alpha \in \Delta_{m_y}$. 

This differs profoundly from the classical parameterization \eqref{eq:diracs-on-labels}, which restricts the probability measures to a sum of Diracs at fixed positions, thereby forming a linear finite-dimensional subset. In contrast, \eqref{eq:shift} defines a nonlinear parametrization of probability measures over $\Gamma$: The image of $\Phi$ forms a finite-dimensional \emph{nonlinear} structure comparable to a finite-dimensional ``manifold'' embedded in $\Prob(\Gamma)$.

Moreover, the range of $\Phi$ contains all Dirac measures $\delta_y, y \in \Gamma$ if one considers the \emph{closed} finite probability simplex $\overline{\Delta}_{m_y}$ as the underlying domain: Taking $\Gamma\subset\R$, for example, in order to represent $\delta_y$, it suffices to find $j$ so that $y\in[y^h_j,y^h_{j+1}]$ and set 
\begin{align}
\alpha_{j+1}&=\frac{y-y^h_j}{y^h_{j+1}-y^h_j} \in [0,1] \quad\text{and}\\
\alpha_j &= 1-\alpha_{j+1},\label{eq:lift-u}
\end{align}
so that $y=\alpha_j y^h_j + \alpha_{j+1} y^h_{j+1} \in \Gamma$. For higher-dimensional $\Gamma$, a similar method can be applied where $y$ is represented as a convex combination of adjacent labels $y^h_j$. This allows us to approximate any integral solution, and thus to obtain ``sublabel-accurate'' solutions not limited by the resolution of the label set $\Gamma^h$ used for discretizing the range, as demonstrated by the numerical results.




With these definitions, the fully-discretized data term (S) in \eqref{eq:easy_lifted_prob} becomes
\begin{align}
 \sum_{(i,j)\in [m_x]\times [m_y]}  \alpha_j(x_i) s(x_i,M_{\alpha(x_i)}(j)) V_x.
\end{align}
The non-linearity in the parameterization -- the $\alpha(x_i)$ appear not only as a linear factor, but also inside the original energy $s$ in the term $M_{\alpha(x_i)}$ -- is both a blessing and a curse: It introduces a localized non-convexity if the data term is non-convex, since the positions of the Dirac measures can change within local neighborhoods, so that ``localized'' non-convexities in the original energy can be carried over to the lifted problem. However, the lifted problem may still be much more favorable to solve, and the parameterization allows for achieving arbitrary precision in the range $\Gamma$, even with a finite label grid -- in fact, the choice of grid mostly influences the amount of over-parameterization afforded in order to reduce the effect of local minima in the data term, rather than the resolution of the range. 
Moreover, implementation is not substantially more difficult when using automatic differentiation.




\subsubsection{Discretization of the dual variables $p$} \label{sec:vecfield_param}
\begin{figure}[tbp]
    \centering
    \subfloat[$m_y=6, E=1.271192$]{
    \includegraphics[height=50pt,width=0.3\linewidth]{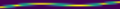}   } 
    \subfloat[$m_y=20, E=1.269284$]
    {\includegraphics[height=50pt,width=0.3\linewidth]{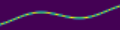}}
    \subfloat[$m_y=60, E=1.269277$]{
    \includegraphics[height=50pt,width=0.3\linewidth]{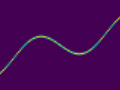}}
    \caption{Lifting the analytic test function $u(x):=0.43\sin(x)-0.345\sin(3.985x)$ defined on $\Omega= [-1,1], \Gamma =[-1,1]$ to discretized Young measures $\mu_u^h$ using $m_y$ equidistantly spaced labels over $\Gamma$ by equation \eqref{eq:lifting_functions}. Using the proposed discretization, the value of the finite differences approximation of the regularization term in the original energy -- $1.269277$ for the quadratic regularizer (P) in \eqref{eq:easy_lifted_prob} -- can be recovered accurately and almost independently of the chosen number of labels.  See also Table~\ref{tab:differentp}.
    }
    \label{fig:resolution}
\end{figure}
\begin{table}[tbp]
    \begin{center}
    \begin{sc}
        \begin{tabular}{lccc}
        \toprule
        Labels & $p=1.3$ & $p=2$ & $p=5$ \\
        \midrule
        10 & 1.63325 & 1.26928 & 1.56599 \\
        20 & 1.63323 & 1.26927 & 1.56598 \\
        40 & 1.63323 & 1.26927 & 1.56598 \\
        numeric &  1.63323 & 1.26927 & 1.56598 \\
        analytic & 1.63357 & 1.26970 & 1.56747\\
        \bottomrule
        \end{tabular}
    \end{sc}
    \end{center}
    \caption{Results of the lifted regularization terms for the test function $u$ (Fig.~\ref{fig:resolution}) for different choices of the exponent $p$ in the regularizer \eqref{eq:regularizers}. As in Fig.~\ref{fig:resolution}, the energy (last row) can be recovered accurately even with a low number of labels, with a precision similar to a numerical finite differences approximation of the original energy (second last row).}
    \label{tab:differentp}
\end{table}

The differential operators $\ddiv_x$ and $D_y$ appear in the lifted problem \eqref{eq:lifted_prob} and require careful handling in the discretized setting. Simple forward differencing schemes can often result in a setting in which the supremum in \eqref{eq:lifted_prob} becomes infinity. Our discretization scheme of the dual variables $p^h$ on the (partially) staggered grid $\Omega^h_{\mathfrak s} \times \Gamma^h$ (Fig.~\ref{fig:grids}) avoids this issue. 
The first term of (P) in \eqref{eq:easy_lifted_prob}, including the negative divergence, is reformulated using \emph{summation by parts} 
such that
\begin{align}
    &\int_{\Omega \times \Gamma} -\ddiv_x p(x,y)\; d\mu(x,y)  \\
    & \qquad \approx  
    \sum_{l=1}^n \ \sum_{(i,j) \in \big[m_x+ \frac{e^l}{2}\big] \times [m_y]} \!\!\left(\mu^h_{i+ \frac{e^l}{2},j}-\mu^h_{i- \frac{e^l}{2},j}\right) p^h_{l,i,j} \frac{V_x}{h_x}, \nonumber
\end{align}
calculating the differences in the primal variables $\mu^h$ corresponding to the discretized Young measures. In this way, the zero boundary conditions of $p$ in \eqref{eq:easy_lifted_prob} are directly fulfilled.

The second part of (P) in \eqref{eq:easy_lifted_prob} is discretized as follows:
First, we need to form the discretized Jacobian matrix $\tilde{D}_yp^h$ storing both the absolute values of the forward and backward differences in the $\Gamma$ direction:
\begin{align}
(\tilde D_y p^h)_{i,j}
&:= \frac{1}{h_y}
\left(
  \Big(
    |p^h_{r,i,j+e^s}-p^h_{r,i,j}|,
    |p^h_{r,i,j}-p^h_{r,i,j-e^s}|
  \Big)
\right)_{\substack{r=1,\dots,n\\ s=1,\dots,k}},
\\
& \qquad i \in \bigcup_{l=1}^n \left[m_x+\frac{e^l}{2}\right],  \nonumber
\ 
j \in [m_y].
\label{eq:conjugatepart}
\end{align}
Finally, we locally determine whether to use forward or backward differences based on which of the two will \emph{maximize} $r^*$. As $r^*$ has the form $\frac{\|\cdot\|^q}{q}$ in our experiments, this can be achieved by maximizing the absolute value elementwise, i.e.,
\begin{equation}
    \big((D_yp^h)_{i,j}\big)_{l,\ell}  = \max \big((\tilde{D}_yp^h)_{i,j}\big)_{l,\ell} \label{eq:max_slope}.
\end{equation}

At the boundary of $\Gamma$, only either forward or backward differences are possible, so no comparison is needed. 
Still, the quantities in $D_yp$ and $\mu^h$ live on different grids, so we interpolate at the nodal points $x_i \in \Omega_{\mathfrak n}^h$ (Fig.~\ref{fig:grids}), such that
\begin{align}
     &\int_{\Omega \times \Gamma}  -r^*(D_yp(x,y)) \; d\mu(x,y) \\
     &\qquad \approx  \sum_{(i,j) \in [m_x+ \frac12] \times [m_y] } - r^*\left(\Int_{\mathfrak s}((D_yp^h))_{i,j}\right) \Int_{\mathfrak c}(\mu^h_{i,j}) V_z,   \nonumber
\end{align}
where $\Int_{\mathfrak s}$ denotes the interpolation operator around a neighborhood in the staggered grid $\Omega_{\mathfrak s}^h$, and $\Int_{\mathfrak c}$ in the cell centered grid $\Omega^h$.
The chosen ``max-winding'' scheme is mostly responsible for achieving accurate results for the supremum in \eqref{eq:easy_lifted_prob}, since in this way \eqref{eq:max_slope} leads to a further decrease of the total energy in \eqref{eq:easy_lifted_prob} than using one-sided (forward/backward) differences. In contrast, fixed forward- or backward-winding schemes for $\tilde{D}_yp^h$ led to quite drastic overestimation of the discretized lifted energy in our experiments.


In the continuous setting, Lemma~\ref{lemma:1} ensures that the lifted energy coincides with the original one on graph measures. After discretization, this is much harder to predict. However, it is possible to at least get some intuition by taking some function $u$ on the grid used for discretizing $\Omega$, lifting each value $u_i, i\in[m_x]$ into the unit simplex so that it represents the discretization of $\delta_{u_i}$ according to \eqref{eq:shift}, and comparing the original energy computed from $u$ with the lifted energy computed from the lifted representation of $u$.

In 1D, the lifting can be explicitly achieved following \eqref{eq:lift-u}, which leads to 
\begin{align}
    \alpha_{u}(x_i,y_j) = \max \left( 1-\frac{|y_j-u(x_i)|}{h_y},0 \right) \label{eq:lifting_functions} .
\end{align}
With this operation, both methods \eqref{eq:barycenter_collapse} and \eqref{eq:barycenter_peak} for collapsing the measure will recover the initial function $u$.

Fig.~\ref{fig:resolution} and Table~\ref{tab:differentp} show the exemplary energies. The lifted energy was calculated by solving a convex optimization problem using \texttt{cvxpy} \cite{diamond2016cvxpy,agrawal2018rewriting}. Encouragingly, the original and lifted energies agree to within the solver precision, irrespective of the number of labels. Therefore, we argue that we need to incorporate the nonlinear map $\Phi$ \eqref{eq:shift} only into the discretization of the data term \eqref{eq:easy_lifted_prob} (S), while the dual variables and the supremum \eqref{eq:easy_lifted_prob} (P) can be calculated using the weights on the initial equidistant grid. This drastically simplifies the implementation and decreases computational effort. 

\subsection{Optimization}
For the final optimization, we rely on basic alternating gradient descent/ascent on the primal/dual variables, using RMSProp with a step size of $0.001$ in all experiments. We found momentum-based optimizers, such as Adam, to behave in a less stable way. We always used a uniform distribution to initialize the Young measures. By using learnable $3\times3$ convolutions over the full grid on $\Omega \times \Gamma$ with a shifted $\arctan$ nonlinearity on the convolution weights before mapping to the probability simplex and on the dual variables, one can reduce the number of iterations required for convergence, and we therefore include this extra ``convolutional layer".
\section{Numerical Results}\label{sec2}
\subsection{Benchmark Metrics}
To quantify the effectiveness of the approach, we use the following metrics for comparison:
\begin{itemize}
    \item \emph{Mean Concentration:}
        Ideally, in order to be able to collapse the lifted solution $\mu$ to a function $u$ in the original problem, \eqref{eq:orig_prob}, $\mu$ should be as close as possible to a graph measure.
        We quantify this distance to graph measures using the mean concentration. This metric describes the total mass of a measure that fits inside a (moving) ball of radius $\epsilon$.
        
        In a continuous setting, we define the $\epsilon$-concentration rate of a given measure $\mu_x \in \Prob(\Gamma,\borel(\Gamma))$ as
        \begin{align}
            \alpha_\epsilon(\mu_x) := \max_{y \in \Gamma} \mu_x \left( B_\epsilon(y) \right) \in [0,1],
        \end{align}
        similar to \eqref{eq:calculating peak}.
        The mean $\epsilon$-concentration is obtained by averaging over $\Omega$:
        \begin{align}
            \MC_\epsilon(\mu) = \frac{1}{|\Omega|}\int_\Omega \alpha_\epsilon(\mu_x) \;dx \in [0,1].
        \end{align}
        A concentration close to $1$ indicates that most of the mass concentrates near the graph of a function as desired.
        
        In the discretized setting, 
        we work with the discretized measures $\mu^h$ and the size of $\epsilon$-balls is limited by the given resolution. Considering this, we choose $\epsilon\approx h_y$ and compute the maximal mass that can be fit inside a $2^k$-neighborhood: For a one-dimensional range,
        \begin{align}
            \MC(\mu^h):=  \frac{1}{m_x} \sum_{i=1}^{m_x} \max_j(\mu^h_{i,j}+\mu^h_{i,j+1})  \in [0,1], 
        \end{align}
        with the obvious extension to a $2\times 2$ neighborhood for a two-dimensional range.
        This is justified by the fact that under our interpretation of the discretization, two (1D) or four (2D) non-zero values at neighboring (label) grid points suffice to represent any Dirac measure (Fig.~\ref{fig:parametrize}).
    \item \emph{Original Energy:} The solution quality of the overall method, including solving the lifted problem and collapsing the lifted solution to a feasible point of the original problem using some mapping $K$, is characterized by the original energy:
    \begin{align}
        \OEE(K,\mu):= f(K(\mu))=\int_\Omega g(x, K(\mu)(x), DK(\mu)(x))\; dx.
    \end{align}
    This value indicates how well the lifting approach minimizes the original energy; the lower, the better. 
    \item \emph{Average Endpoint Error:} 
    If a ground truth or global solution $u_{\text{ref}}:\Omega \to \Gamma$ of the original problem is available, we can directly measure the error in terms of distance to the ground truth solution:
    \begin{align}
        \AEE(K,\mu, u_{\text{ref}}):= \frac{1}{|\Omega|}\int_\Omega \|K(\mu)(x)-u_{\text{ref}}(x)\|\; dx, 
    \end{align}
    The discrepancy is measured in the Euclidean norm $\|\cdot\|$; the lower the value, the better. In practice, we do not have access to a true solution, so we use a proxy. 
\end{itemize}
\subsection{1D Synthetic Example}
\begin{figure}[tbp]
     \centering
    \begin{tabular*}{.85\linewidth}{@{\extracolsep{\fill}}ccccc}
        $k=500$ &
        $k=1000$ &
        $k=2000$ &
        $k=3000$ &
        $k=8000$
    \end{tabular*}
     \subfloat[$\epsilon=0.02$]{\includegraphics[width=0.19\linewidth]{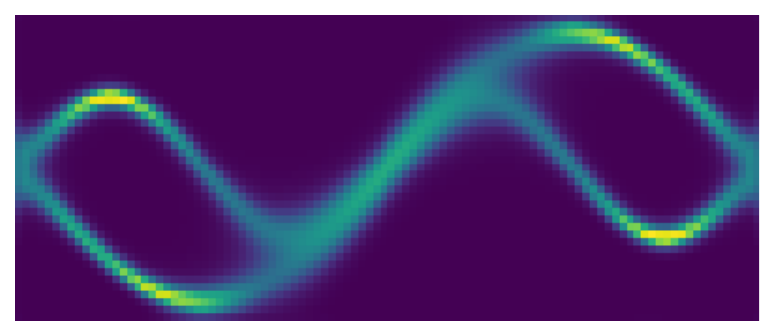}}
     \subfloat[]{\includegraphics[width=0.19\linewidth]{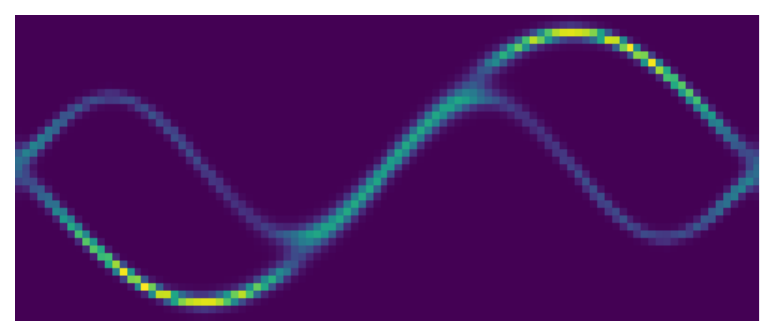}}
     \subfloat[]{\includegraphics[width=0.19\linewidth]{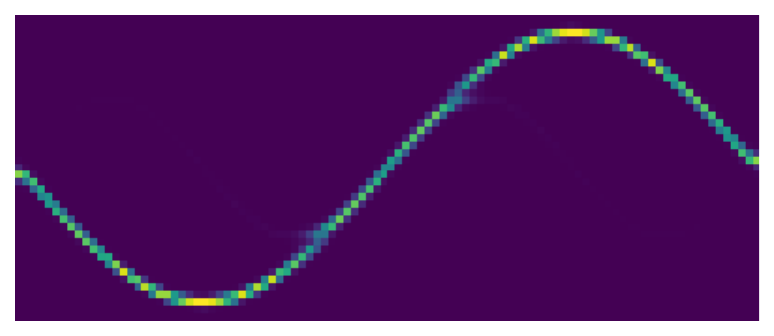}}
     \subfloat[]{\includegraphics[width=0.19\linewidth]{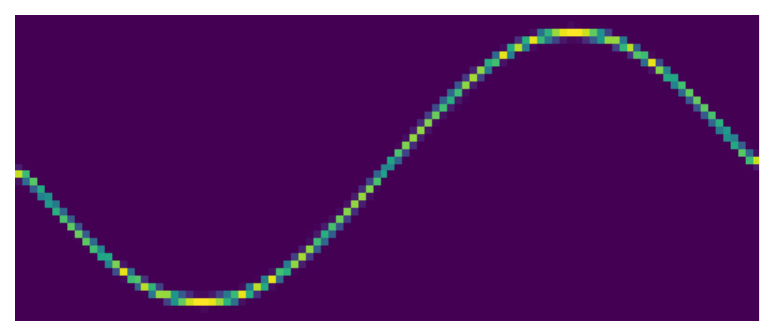}}
     \subfloat[]{\includegraphics[width=0.19\linewidth]{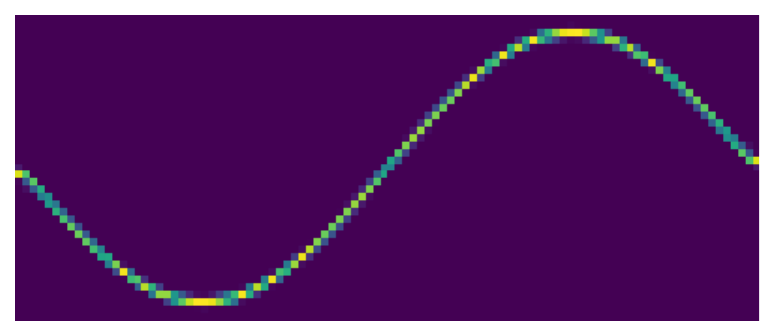}}\\

     \subfloat[$\epsilon=-0.02$]{\includegraphics[width=0.19\linewidth]{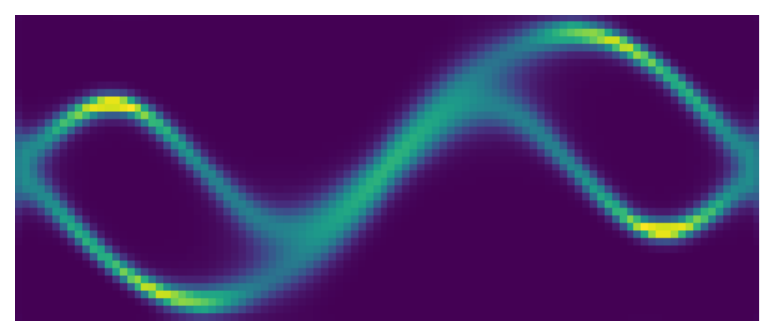}}
     \subfloat[]{\includegraphics[width=0.19\linewidth]{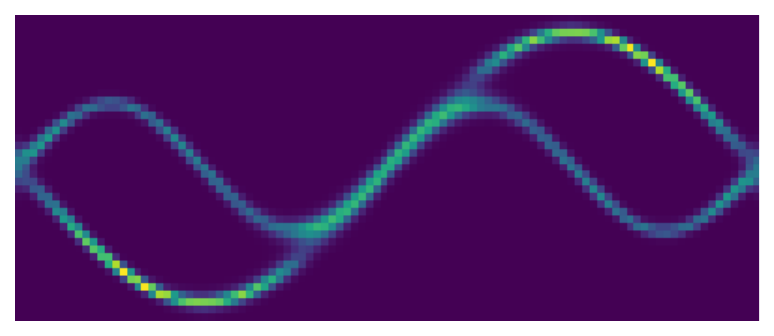}}
     \subfloat[]{\includegraphics[width=0.19\linewidth]{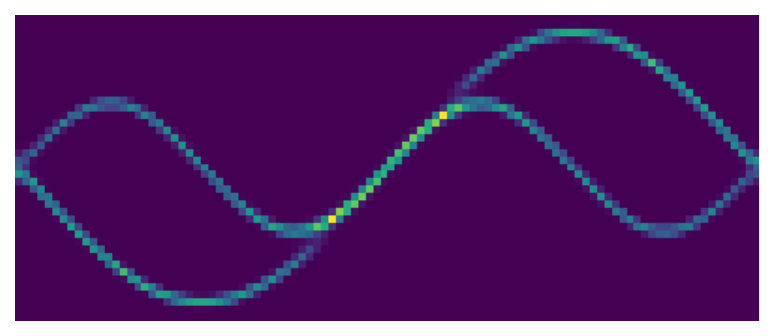}}
     \subfloat[]{\includegraphics[width=0.19\linewidth]{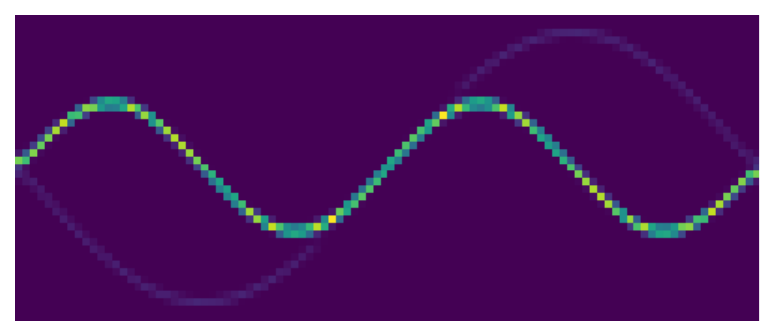}}
     \subfloat[]{\includegraphics[width=0.19\linewidth]{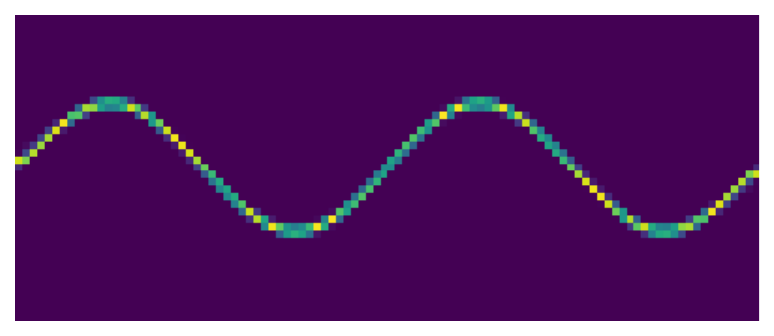}}\\

     \subfloat[$\epsilon=0$]{\includegraphics[width=0.19\linewidth]{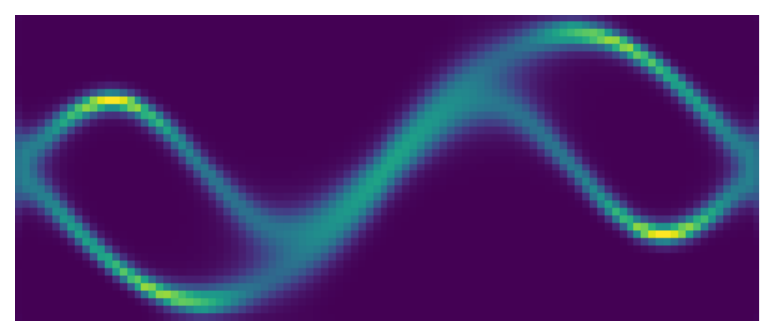}}
     \subfloat[]{\includegraphics[width=0.19\linewidth]{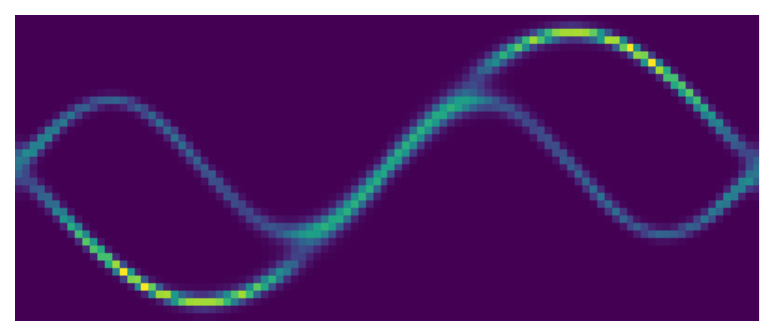}}
     \subfloat[]{\includegraphics[width=0.19\linewidth]{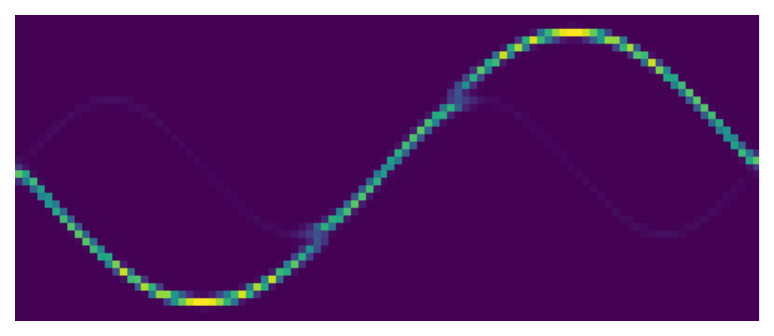}}
     \subfloat[]{\includegraphics[width=0.19\linewidth]{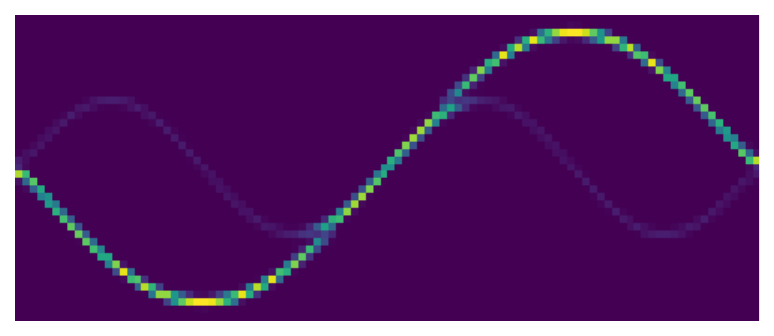}}
     \subfloat[]{\includegraphics[width=0.19\linewidth]{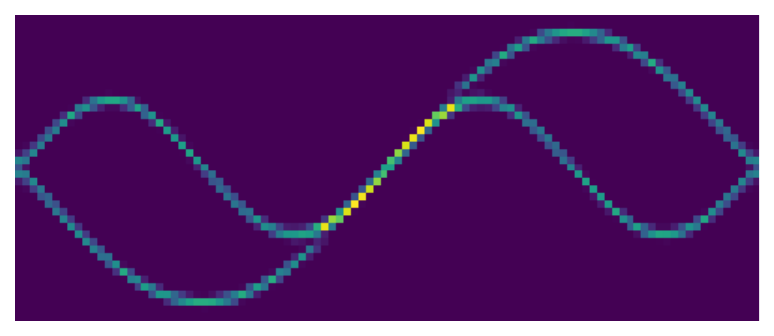}}\\

     
     \subfloat[]{\includegraphics[width=0.19\linewidth]{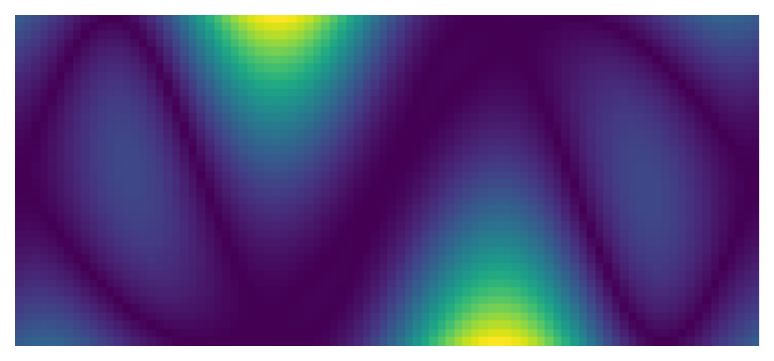}}\\
     \caption{Convergence behavior of the lifted 1D synthetic problem \eqref{eq:1D-var} at iterations $k\in\{500,1000,2000,3000,8000\}$. 
     In the first two rows, the parameter $\epsilon$ is chosen so that there are two solutions $u_1$ and $u_2$ with almost identical energy, but a very slight preference towards one of them that is only caused by the regularization term. Consequently, the iteration evolves from a superposition, mostly driven by the data term, to the global solution, showing that the proposed method can finely distinguish between such solutions. The final result (rightmost column) is virtually integral, i.e., it is only supported on two neighboring labels (vertical direction) at every point in the domain (horizontal direction), and can thus be precisely collapsed to a solution of the original problem.
     For $\epsilon=0$, the result is a superposition of the graphs of both -- now equally valid -- solutions (last row).
     Image (p) shows the lifted data term $s_0$; $u_1$ and $u_2$ appear as valleys in the data loss landscape. 
     }
     \label{fig:1D-Problem}
\end{figure}
To directly inspect and accurately visualize the lifted functions, we begin with an experiment in which both the domain $\Omega$ and the range $\Gamma$ are one-dimensional, such that the discretized measures $\mu \in A$ over $\Omega \times \Gamma$ can be represented as images (Fig.~\ref{fig:resolution}).
We consider the variational problem 
\begin{align}
\inf_{u \in C^1([-1,1])} f(u), \quad  f(u):= \int_{-1}^{1} s_\epsilon(x,u(x))\; dx+  \frac{\lambda}{2} \int_{-1}^{1} |u'(x)|^2\; dx \label{eq:1D-var}
\end{align}
with the non-convex and non-differentiable data term
\begin{align}
    s_\epsilon(x,u(x))=\big|0.9\sin(\pi x)-u(x)\big|\cdot \big|(0.45+\epsilon)\sin(2\pi x)-u(x)\big|. 
\end{align} 
The energies $f(u_1)$ and $f(u_2)$ of the functions $u_1:=0.9\sin(\pi \cdot)$ and $u_2:=(0.45+\epsilon)\sin(2\pi \cdot)$ only differ slightly in the second term involving the derivatives, while the first term is identically zero, and therefore minimal, in both cases. For $\epsilon<0$ and $\lambda \downto 0$, the unique solution of $f$ approaches $u_2$, while for $\epsilon>0$, it approaches $u_1$. For $\epsilon=0$, both are equivalent. For small $\epsilon \neq 0$, this creates a challenging situation in which two possible solutions exist that differ only slightly. 

Lifting the problem to the space of Young measures leads to
\begin{align}
    \inf_{\mu \in A} \F(\mu), \quad  
    \F(\mu)&:=   \int_{\Omega \times \Gamma} s_\epsilon(x,y)\; d\mu(x,y)  \label{example_lifted_prob_1D} \\
    &\qquad + \lambda \sup_{p \in C_0^1(\Omega \times \Gamma)} -\int_{\Omega \times \Gamma} \partial_x p(x,y) +\frac{(\partial_y p(x,y))^2}{2} \; d\mu(x,y). \nonumber
\end{align}
Fig.~\ref{fig:1D-Problem} shows the results for 41 equidistantly spaced labels on $\Gamma=[-1,1]$, resulting in a label spacing of $h_y=0.05$. 
The results show that the approach can accurately distinguish the two possible solutions for small $\epsilon=\pm 0.02$, which corresponds to a function value difference below the label spacing $h_y$, indicating again that the accuracy of the discretized lifted regularizer is sublabel-accurate and not restricted by the spacing between labels.  
For $\epsilon=0$, the method can converge to a superposition of the (equally valid) solutions, such that there is no trivial way to recover the two constituting graph measures.

\begin{table}[tbp]
\caption*{Results of the one-dimensional experiment.}
\label{tab:1D Experiment}
  \begin{center}
    \begin{small}
      \begin{sc}
        \begin{tabular}{clcccc}
          \toprule
           $\epsilon$& &  concentration  & original energy& lifted energy  & $\AEE$ \\
          \midrule
          $0.02$ & initial & 4.9\% & 0.3461 & 0.8692 &  0.5553 \\
          & final & 99.4\%  &  0.0079 & 0.0079 & 0.0013 \\
          $-0.02$ & initial & 4.9\% & 0.3167 & 0.8584 &  0.2663 \\
          & final & 99.8\%  &  0.0072 & 0.0071 & 0.0028 \\
          $0$ & initial & 4.9\% & 0.3314 & 0.8636 &  - \\
          & final & 60.4\%  &  0.2569 & 0.0077 & - \\
          \bottomrule
        \end{tabular}
      \end{sc}
    \end{small}
    \caption{In the presence of an obvious unique minimizer ($\epsilon=0.02, \epsilon=-0.02$), the lifted solution settles into a near-integral solution indicated by a high mean concentration. In these cases, the lifted energies and the original energy after collapsing the Young measure to the graph of a function closely align. In the balanced case $\epsilon=0$, the lifted solution stays in the superposition with a lower mean concentration, and collapsing this Young measure leads to a high discrepancy between the lifted and original energies. 
    The final average endpoint error is much lower than the label spacing of $0.05$, indicating that this approach produces solutions far more accurate than the label spacing would normally dictate.
    }
  \end{center}
\end{table}

\subsection{Application to optical flow estimation/image registration}
\begin{figure}[tbp]
    \centering
    \includegraphics[width=0.32\linewidth]{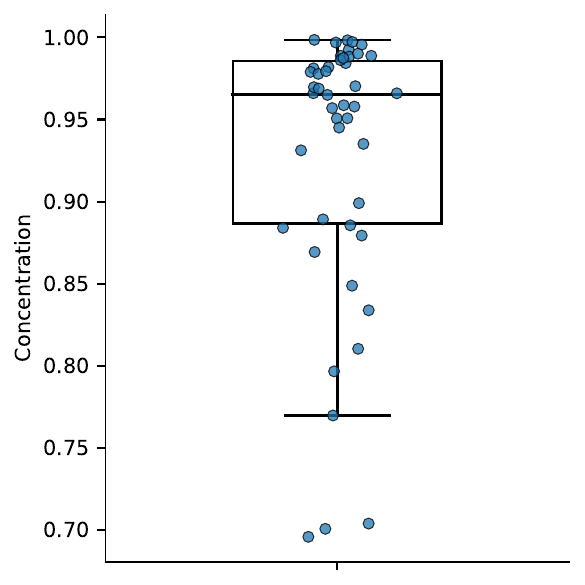}
    \includegraphics[width=0.32\linewidth]{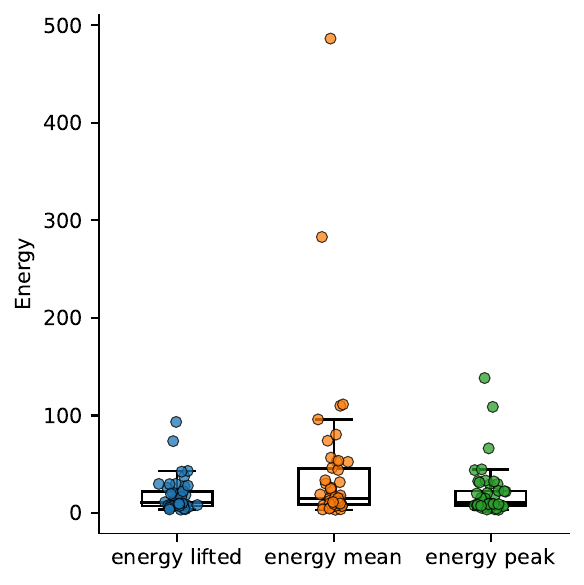}
    \includegraphics[width=0.32\linewidth]{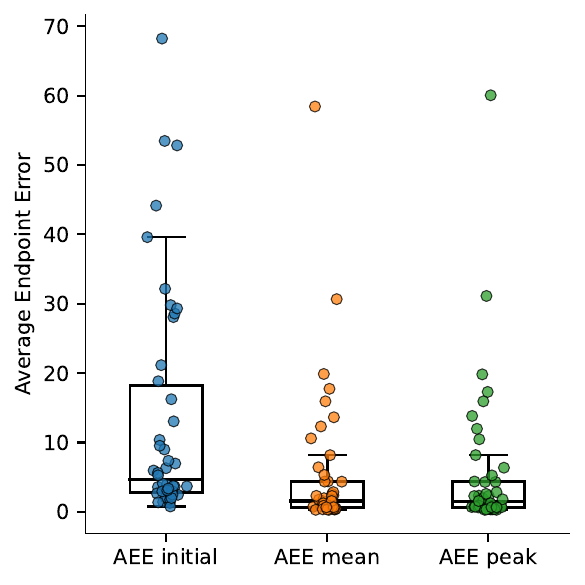}
    \caption{Concentration, energies, and average endpoint error (AEE) for image registration on $46$ image pairs taken from $23$ scenes of the Sintel dataset \cite{Butler:ECCV:2012}. 
    Error bars indicate the first and third quartiles and the median.
    In every case, the final mean concentration is over the expected value of $0.5$, 
    with a median of over $0.95$, indicating that the approach produces solutions that are close to integral (left).
    The peak-picking approach performs better at minimizing the original energy than taking the mean in this experiment (center). 
    Collapsing the Young measures by taking the mean and peak-picking yields results that are approximately the same with respect to the AEE (right). Both methods robustly decrease the average endpoint error for both small and large initial displacements.}
    \label{fig:boxplots}
\end{figure}

To assess the viability of the approach on real-world data, we evaluate our model on the MPI-Sintel optical-flow dataset \cite{Butler:ECCV:2012}, which comprises rendered synthetic movie scenes for flow estimation and ground-truth displacement fields. Due to memory limitations, we work with $3\times$ downsampled images but always evaluate the resulting flow estimates at full resolution. We choose the energy
\begin{align}
    E(u)&=\text{MSE}(I_{\text{ref}}, I_{\text{temp}}\circ (\id+u)) +  \frac{\lambda}{p}\int_\Omega \|Du(x)\|^p\; dx
\end{align}
with mean squared error data fidelity and a smoothness term that penalizes large gradients of the displacement field. In the experiments, we set $p=1.1$ and $\lambda=0.001$.

An inherent issue of this method is that we must constrain the range $\Gamma$ in advance and are limited by a maximal number of labels due to computational resources. To ensure that the expected solution is feasible in a two-dimensional setting, we adapted the domain of $\Gamma$ in the first evaluation for each image pair separately, since the maximum displacement was known from the Sintel training set. We used up to a $53 \times 53$ grid of labels, ensuring that the label spacing is at least one pixel in the downsampled regime, corresponding to three pixels at full resolution. 

\begin{figure}[t]
    \centering
    \subfloat[Reference]{\includegraphics[width=0.32\linewidth]{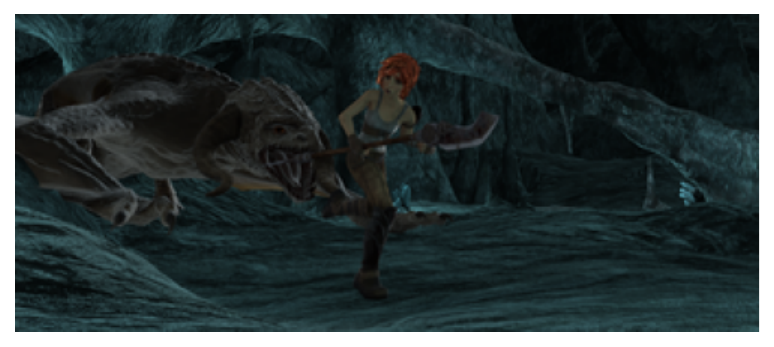}}
    \subfloat[Template]{\includegraphics[width=0.32\linewidth]{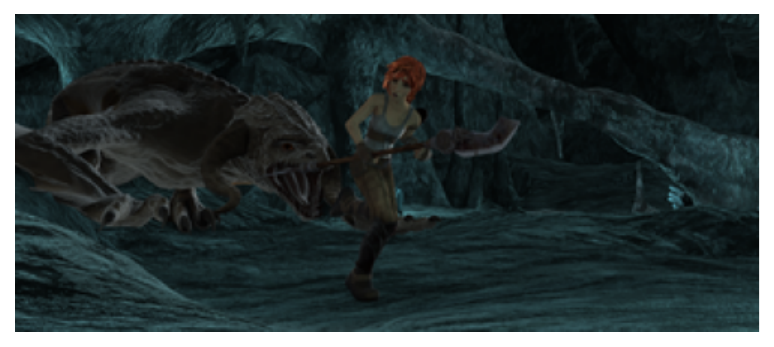}}
    \subfloat[Difference]{\includegraphics[width=0.32\linewidth]{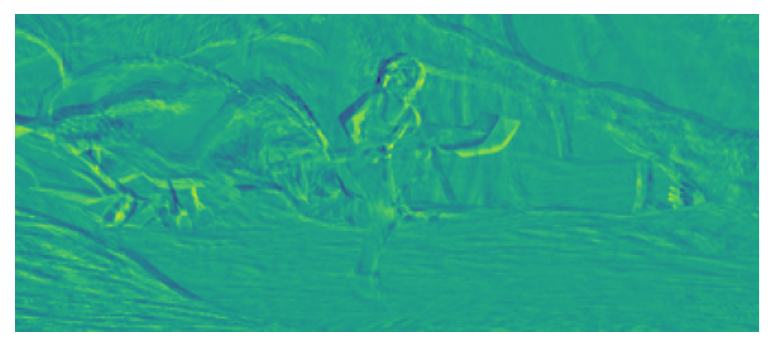}}\\
    \subfloat[GT Flow]{\includegraphics[width=0.32\linewidth]{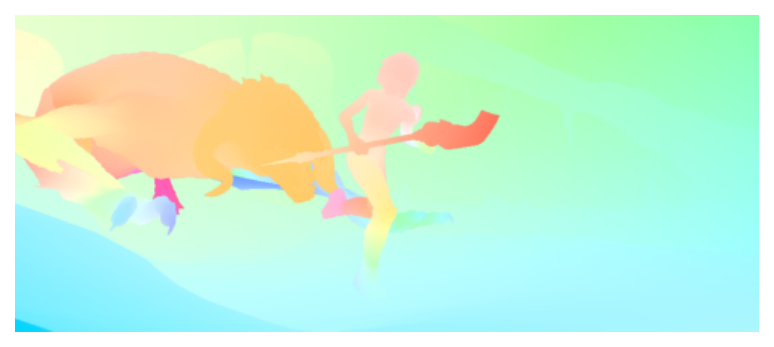}}
    \subfloat[Our Result (mean)]{\includegraphics[width=0.32\linewidth]{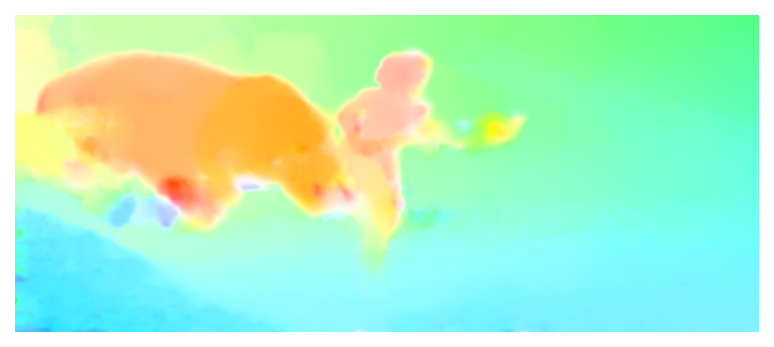}}
    \subfloat[Our Result (peak)]{\includegraphics[width=0.32\linewidth]{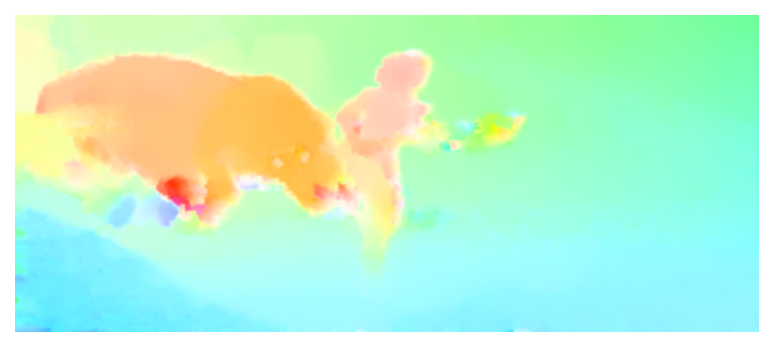}}
    \\
    
    \subfloat[Energies]{\includegraphics[width=0.32\linewidth]{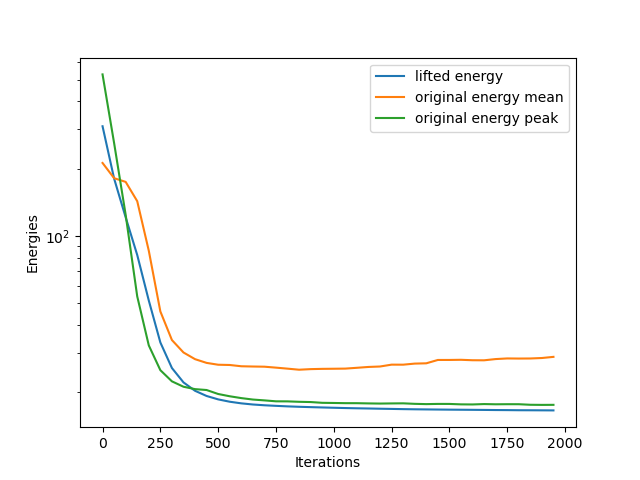}}
    \subfloat[Mean Concentration]{\includegraphics[width=0.32\linewidth]{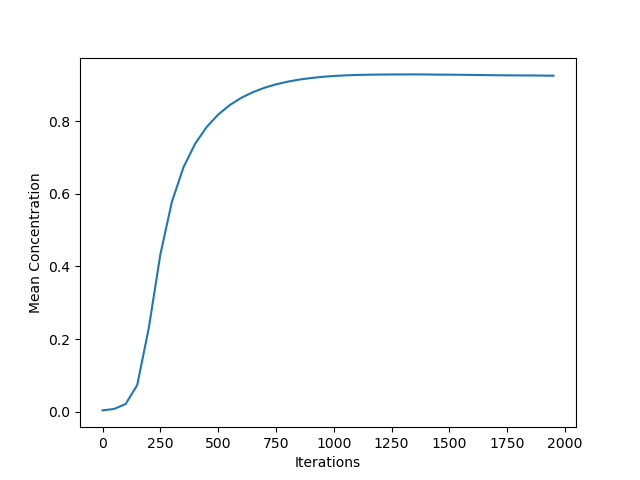}}
    \subfloat[Average Endpoint Error]{\includegraphics[width=0.32\linewidth]{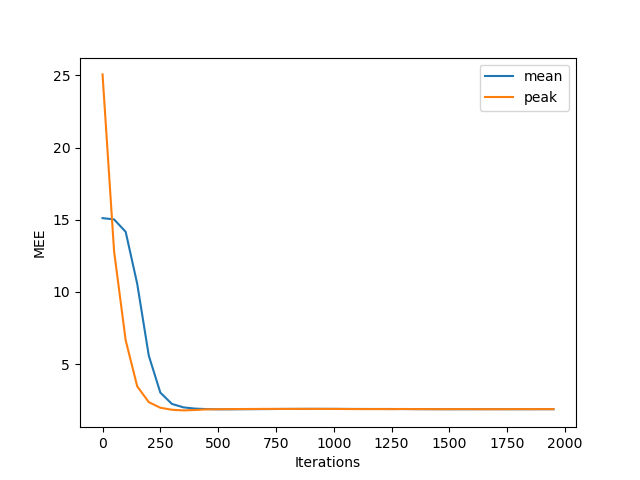}}\\
    \caption{Qualitative results on the Sintel training set ~\cite{Butler:ECCV:2012}, which comes with dense ground truth displacement fields.
    This figure shows an application of the proposed lifting approach for image registration. The reference (a) and template image (b) show a rendered scene of a chase, while the difference image is depicted in (c). The synthetic ground truth flow field is shown in (d). Images (e) and (f) show the results of the lifting approach for the two different methods for collapsing a measure into a function.
    Chrominance indicates the direction of the displacement, while luminance indicates its magnitude. The lifted energy and the energy of the solution collapsed using peak picking decrease monotonically during the optimization (g). The mean concentration~(h) increases monotonically,
    indicating that the final measure is mostly concentrated on the graph of a function. Inspecting the average endpoint error (i)
    shows that the final endpoint error is considerably lower than the label spacing of $3$ pixels, 
    indicating a sublabel-accurate solution.}
    \label{fig:optical_flow}
\end{figure}

Remarkably, our results indicate that collapsing the Young measures via peak picking outperforms the center-of-mass approach, which has been used by most previous lifting approaches, in terms of minimizing the original energy 
(Figs.~\ref{fig:boxplots}--\ref{fig:optical_flow}). While this does not translate into a significant improvement in the average endpoint error, this is not unusual behavior for such a relatively simple energy, as average endpoint error measures the end-to-end quality of the solver \emph{and} the model. 

The displacement fields obtained by peak picking are less smooth and arguably less visually appealing (Fig.~\ref{fig:optical_flow}). This is expected since the peak picking relies on the non-smooth $\argmax$ operation. Closer inspection of the components of the loss shows that the ``mean" collapse reduces the discretized original regularizer term more strongly, while the peak approach fares better with the data term.

Across most of our 2D experiments, our approach achieves a median concentration above $0.9$ (Fig.~\ref{fig:boxplots}), indicating a solution that is well-concentrated on the graph of a function. We do not expect to obtain a concentration of $1$, as the regularizer strongly encourages continuous/connected Young measures, which may result in smearing across discontinuities in the ground-truth flow.

The original energy, after collapsing the measure with peak-picking, settles at the end of the optimization (Fig.~\ref{fig:optical_flow}), and is also near its lifted counterpart, indicating agreement between the lifted and original energy. In general, peak-picking yields a faster decline in energy and in the average endpoint error early in the optimization, most likely because this way of collapsing the measures is more sensitive to the initial concentration effects of the Young measures around the graph of a solution.

\emph{Comparison on the Middlebury dataset}
To quantitatively compare our method with another relaxation method in the literature, we compared it on the Middlebury dataset \cite{baker2011database} with the approach in \cite{ye2023cutting}, a projection-based, sublabel-accurate relaxation method with available source code.
To make a reasonably fair comparison, we also always use the factor-2 downsampled images and choose the same symmetric range $\Gamma:=[-d,d]^2$ for both methods, based on the maximum ground-truth displacement. These differences in the label range $\Gamma$ and the accompanying changed label spacing may contribute to the different values reported in \cite{ye2023cutting}.
Additionally, we found a rescaling issue in the \cite{ye2023cutting} repository when comparing the downsampled and upsampled displacement fields to the ground truth, and we fixed it in this comparison. This may contribute to differences in the reported average endpoint error (AEE) and average angular error (AAE) in \cite{ye2023cutting}. The metrics are always calculated at full resolution. Apart from that, we used their proposed parameter choices and iteration count with 50 outer and 1000 inner iterations. 
For our method, we adopted their \(\ell_1\) data term but replaced the componentwise TV regularizer with our regularizer with $p=1.1$, keeping $\lambda=0.04$. We still use their reference energy with the componentwise TV-term as the common evaluation metric, computed after recovering the displacement fields from the lifted solution using the center-of-mass approach. Our method uses $2000$ ascent-descent steps, and we present the comparison in Table~\ref{tab:middlebury}.

\begin{table}[tbp]
\centering
\caption{shows the common reference energy and errors to the ground-truth displacement fields over the 8 image pairs in \cite{baker2011database} and $L$ equidistantly spaced labels for each dimension, resulting in $L^2$ labels for our method. We report memory cost as peak load using CUDA. Green marks a strictly lower value for ours; otherwise, the corresponding value for Ye~\cite{ye2023cutting} is red. Time and memory differences across image pairs are due to different resolutions. Mean relative value is the unweighted mean of $100 \frac{\mathrm{ours}}{\mathrm{comparison}}$ over the eight image pairs, separately for each $L$; values below $100\%$ favor our method.}

\label{tab:middlebury}
\resizebox{\linewidth}{!}{%
\begin{tabular}{llcrrrrrrr}
\toprule
Image pair & Method & $L$ & $D_{\ell_1}$ & $\lambda R$ & $E$ & AEE [px] & AAE [rad] & Time [s] & Memory [MiB] \\
\midrule
Dimetrodon & Ye \cite{ye2023cutting} & 3 & 5627.612 & 649.504 & 6277.116 & 1.437 & 0.684 & 206.713 & 902.708 \\
 & ours & 3 & 3364.434 & 1049.660 & \textcolor{green!50!black}{4414.094} & \textcolor{green!50!black}{0.289} & \textcolor{green!50!black}{0.101} & \textcolor{green!50!black}{53.479} & \textcolor{green!50!black}{73.248} \\
 & Ye \cite{ye2023cutting} & 11 & 3699.810 & 569.535 & 4269.346 & 0.319 & 0.105 & 493.505 & 4008.764 \\
 & ours & 11 & 3306.463 & 679.938 & \textcolor{green!50!black}{3986.401} & \textcolor{green!50!black}{0.262} & \textcolor{green!50!black}{0.087} & \textcolor{green!50!black}{113.284} & \textcolor{green!50!black}{1109.423} \\
 & Ye \cite{ye2023cutting} & 19 & 3490.240 & 526.668 & 4016.908 & 0.275 & 0.090 & 770.197 & 10709.349 \\
 & ours & 19 & 3303.540 & 667.475 & \textcolor{green!50!black}{3971.015} & \textcolor{green!50!black}{0.261} & \textcolor{green!50!black}{0.087} & \textcolor{green!50!black}{342.447} & \textcolor{green!50!black}{3358.167} \\
\midrule
Grove2 & Ye \cite{ye2023cutting} & 3 & 11378.059 & 1657.622 & 13035.681 & 1.513 & 0.511 & 225.345 & 1220.922 \\
 & ours & 3 & 5410.150 & 3049.745 & \textcolor{green!50!black}{8459.895} & \textcolor{green!50!black}{0.501} & \textcolor{green!50!black}{0.127} & \textcolor{green!50!black}{53.695} & \textcolor{green!50!black}{99.288} \\
 & Ye \cite{ye2023cutting} & 11 & 6964.449 & 1750.069 & 8714.518 & 0.723 & 0.155 & 561.506 & 5429.760 \\
 & ours & 11 & 5105.617 & 2422.128 & \textcolor{green!50!black}{7527.745} & \textcolor{green!50!black}{0.424} & \textcolor{green!50!black}{0.102} & \textcolor{green!50!black}{177.542} & \textcolor{green!50!black}{1503.401} \\
 & Ye \cite{ye2023cutting} & 19 & 6363.460 & 1816.420 & 8179.881 & 0.732 & 0.162 & 887.165 & 14526.959 \\
 & ours & 19 & 5147.069 & 2393.163 & \textcolor{green!50!black}{7540.232} & \textcolor{green!50!black}{0.411} & \textcolor{green!50!black}{0.099} & \textcolor{green!50!black}{539.664} & \textcolor{green!50!black}{4551.132} \\
\midrule
Grove3 & Ye \cite{ye2023cutting} & 3 & 22765.232 & 3325.355 & \textcolor{red}{26090.587} & 2.586 & 0.553 & 229.193 & 1219.970 \\
 & ours & 3 & 16268.785 & 11299.809 & 27568.594 & \textcolor{green!50!black}{1.965} & \textcolor{green!50!black}{0.472} & \textcolor{green!50!black}{57.378} & \textcolor{green!50!black}{99.588} \\
 & Ye \cite{ye2023cutting} & 11 & 12428.830 & 3487.790 & 15916.620 & 1.332 & 0.272 & 564.426 & 5429.760 \\
 & ours & 11 & 6509.992 & 3732.781 & \textcolor{green!50!black}{10242.773} & \textcolor{green!50!black}{0.853} & \textcolor{green!50!black}{0.164} & \textcolor{green!50!black}{177.369} & \textcolor{green!50!black}{1503.604} \\
 & Ye \cite{ye2023cutting} & 19 & 9785.596 & 3302.268 & 13087.864 & 1.106 & 0.214 & 897.786 & 14526.959 \\
 & ours & 19 & 6745.233 & 3524.188 & \textcolor{green!50!black}{10269.422} & \textcolor{green!50!black}{0.825} & \textcolor{green!50!black}{0.158} & \textcolor{green!50!black}{544.731} & \textcolor{green!50!black}{4551.132} \\
\midrule
Hydrangea & Ye \cite{ye2023cutting} & 3 & 14685.941 & 1520.856 & 16206.797 & 2.456 & 0.726 & 204.199 & 902.708 \\
 & ours & 3 & 5612.543 & 3459.270 & \textcolor{green!50!black}{9071.814} & \textcolor{green!50!black}{0.591} & \textcolor{green!50!black}{0.147} & \textcolor{green!50!black}{53.802} & \textcolor{green!50!black}{73.248} \\
 & Ye \cite{ye2023cutting} & 11 & 7653.567 & 1376.581 & 9030.148 & 0.886 & 0.111 & 492.143 & 4008.764 \\
 & ours & 11 & 4334.747 & 1586.647 & \textcolor{green!50!black}{5921.393} & \textcolor{green!50!black}{0.306} & \textcolor{green!50!black}{0.067} & \textcolor{green!50!black}{113.322} & \textcolor{green!50!black}{1109.423} \\
 & Ye \cite{ye2023cutting} & 19 & 5311.419 & 1292.972 & 6604.391 & 0.345 & 0.076 & 781.500 & 10709.349 \\
 & ours & 19 & 4366.437 & 1535.615 & \textcolor{green!50!black}{5902.052} & \textcolor{green!50!black}{0.305} & \textcolor{green!50!black}{0.067} & \textcolor{green!50!black}{342.619} & \textcolor{green!50!black}{3358.167} \\
\midrule
RubberWhale & Ye \cite{ye2023cutting} & 3 & 6245.102 & 956.395 & 7201.496 & 0.847 & 0.533 & 204.822 & 902.708 \\
 & ours & 3 & 3977.125 & 1181.479 & \textcolor{green!50!black}{5158.604} & \textcolor{green!50!black}{0.263} & \textcolor{green!50!black}{0.149} & \textcolor{green!50!black}{54.371} & \textcolor{green!50!black}{75.742} \\
 & Ye \cite{ye2023cutting} & 11 & 4842.926 & 659.311 & 5502.237 & 0.278 & 0.158 & 493.038 & 4008.764 \\
 & ours & 11 & 3973.581 & 1127.717 & \textcolor{green!50!black}{5101.298} & \textcolor{green!50!black}{0.259} & \textcolor{green!50!black}{0.147} & \textcolor{green!50!black}{116.667} & \textcolor{green!50!black}{1109.423} \\
 & Ye \cite{ye2023cutting} & 19 & 4494.610 & 702.321 & 5196.931 & \textcolor{red}{0.259} & 0.148 & 773.831 & 10709.349 \\
 & ours & 19 & 3950.397 & 1165.765 & \textcolor{green!50!black}{5116.163} & 0.261 & \textcolor{green!50!black}{0.147} & \textcolor{green!50!black}{353.619} & \textcolor{green!50!black}{3358.167} \\
\midrule
Urban2 & Ye \cite{ye2023cutting} & 3 & 15821.277 & 1946.789 & \textcolor{red}{17768.066} & \textcolor{red}{5.124} & 0.755 & 227.152 & 1220.922 \\
 & ours & 3 & 11000.611 & 11306.804 & 22307.415 & 6.144 & \textcolor{green!50!black}{0.592} & \textcolor{green!50!black}{55.425} & \textcolor{green!50!black}{99.288} \\
 & Ye \cite{ye2023cutting} & 11 & 10807.145 & 1770.988 & 12578.132 & 2.825 & 0.292 & 563.520 & 5429.760 \\
 & ours & 11 & 3595.212 & 1921.261 & \textcolor{green!50!black}{5516.473} & \textcolor{green!50!black}{0.624} & \textcolor{green!50!black}{0.094} & \textcolor{green!50!black}{177.515} & \textcolor{green!50!black}{1503.401} \\
 & Ye & 19 & 6601.104 & 1161.740 & 7762.844 & 0.935 & 0.164 & 907.434 & 14526.959 \\
 & ours & 19 & 3618.431 & 1742.948 & \textcolor{green!50!black}{5361.378} & \textcolor{green!50!black}{0.596} & \textcolor{green!50!black}{0.096} & \textcolor{green!50!black}{539.841} & \textcolor{green!50!black}{4551.132} \\
\midrule
Urban3 & Ye \cite{ye2023cutting} & 3 & 14207.943 & 2486.683 & 16694.626 & 5.313 & 0.783 & 226.177 & 1219.970 \\
 & ours & 3 & 7362.992 & 6756.739 & \textcolor{green!50!black}{14119.732} & \textcolor{green!50!black}{2.573} & \textcolor{green!50!black}{0.357} & \textcolor{green!50!black}{56.798} & \textcolor{green!50!black}{99.288} \\
 & Ye \cite{ye2023cutting} & 11 & 7259.909 & 1611.015 & 8870.924 & 2.122 & 0.341 & 566.504 & 5429.760 \\
 & ours & 11 & 4855.140 & 2033.376 & \textcolor{green!50!black}{6888.516} & \textcolor{green!50!black}{1.334} & \textcolor{green!50!black}{0.219} & \textcolor{green!50!black}{176.518} & \textcolor{green!50!black}{1503.401} \\
 & Ye \cite{ye2023cutting} & 19 & 5973.797 & 1759.010 & 7732.807 & 1.650 & 0.251 & 900.063 & 14526.959 \\
 & ours & 19 & 4565.098 & 1862.141 & \textcolor{green!50!black}{6427.239} & \textcolor{green!50!black}{1.126} & \textcolor{green!50!black}{0.182} & \textcolor{green!50!black}{539.645} & \textcolor{green!50!black}{4551.132} \\
\midrule
Venus & Ye \cite{ye2023cutting} & 3 & 9934.210 & 1489.729 & 11423.939 & 1.903 & 0.492 & 189.614 & 637.091 \\
 & ours & 3 & 7480.861 & 2409.351 & \textcolor{green!50!black}{9890.212} & \textcolor{green!50!black}{0.739} & \textcolor{green!50!black}{0.200} & \textcolor{green!50!black}{54.623} & \textcolor{green!50!black}{52.437} \\
 & Ye \cite{ye2023cutting} & 11 & 7519.597 & 879.976 & 8399.573 & 0.663 & \textcolor{red}{0.141} & 452.662 & 2822.122 \\
 & ours & 11 & 6526.021 & 936.981 & \textcolor{green!50!black}{7463.001} & \textcolor{green!50!black}{0.526} & 0.145 & \textcolor{green!50!black}{81.447} & \textcolor{green!50!black}{776.026} \\
 & Ye \cite{ye2023cutting} & 19 & 7023.830 & 844.291 & 7868.121 & 0.598 & \textcolor{red}{0.135} & 687.069 & 7549.702 \\
 & ours & 19 & 6594.648 & 902.511 & \textcolor{green!50!black}{7497.159} & \textcolor{green!50!black}{0.516} & 0.141 & \textcolor{green!50!black}{239.437} & \textcolor{green!50!black}{2357.604} \\
\midrule
\multicolumn{2}{l}{Mean relative value (\%)} & 3 & 59.67\% & 256.33\% & 83.15\% & 48.93\% & 42.24\% & 25.74\% & 8.18\% \\
\multicolumn{2}{l}{Mean relative value (\%)} & 11 & 67.58\% & 124.04\% & 76.59\% & 62.12\% & 70.13\% & 26.67\% & 27.66\% \\
\multicolumn{2}{l}{Mean relative value (\%)} & 19 & 79.96\% & 126.59\% & 88.10\% & 79.14\% & 81.64\% & 51.23\% & 31.33\% \\
\bottomrule
\end{tabular}%
}
\end{table}
Our method often compares favorably in many metrics, except on the unlifted, weighted TV term $\lambda R$. Because our method uses a different regularizer in the lifted setting and does not explicitly minimize componentwise TV, the balance between the data and smoothness terms may well vary; still, it can often compete on the total reference energy $E$ taken from \cite{ye2023cutting}.
Our relative advantage is generally most prominent at low label counts; this may be because the choice of discretizations "between the labels" matters then most, and the differences between the two methods shrink as the number of labels increases. 
We think a moderate number of labels, $\sim 11^2$, seems preferable here, balancing satisfactory accuracy with manageable computational effort. 
For other datasets or problems, this might well differ. Moreover, \cite{ye2023cutting} is expected to scale better for larger $L$ because of its product-space approach, an advantage over our method, and we think both methods are worthwhile to further explore depending on the problem at hand.
\section{Conclusion and Discussion}\label{sec:conclude}
We found that formulating lifting approaches in the language of Young measures provides an appealing view that clarifies connections to \PMVF- and current-based approaches. 

A major avenue for future work is the multitude of problems that are not of integral type, such as image reconstruction with general linear operators and data terms involving normalized cross-correlation.
While the methods in this work are not directly applicable to such problems due to their nonlocal structure, we hope that our results can also serve as a starting point for convexifying problems with more global dependencies of this kind.

\section*{Acknowledgments}
The TikZ code used to generate Figures (\ref{fig:measure_def},\ref{fig:disentangle},\ref{fig:bifurkation},\ref{fig:grids},\ref{fig:parametrize}), the visualization code used to produce the box plots in Figure~\ref{fig:boxplots} and the code for the comparison on the Middlebury dataset were assisted by large language models.
The authors assume responsibility for all content.

\bibliographystyle{siamplain}
\bibliography{references}

@book{ambrosio2005gradient,
  title={Gradient flows: in metric spaces and in the space of probability measures},
  author={Ambrosio, Luigi and Gigli, Nicola and Savar{\'e}, Giuseppe},
  year={2005}
}

@article{alberti2003calibration,
  title={The calibration method for the Mumford-Shah functional and free-discontinuity problems},
  author={Alberti, Giovanni and Bouchitt{\'e}, Guy and Dal Maso, Gianni},
  journal={Calculus of Variations and Partial Differential Equations},
  volume={16},
  number={3},
  pages={299--333},
  year={2003},
  publisher={Springer}
}

@article{baker2011database,
  title={A database and evaluation methodology for optical flow},
  author={Baker, Simon and Scharstein, Daniel and Lewis, James P and Roth, Stefan and Black, Michael J and Szeliski, Richard},
  journal={International journal of computer vision},
  volume={92},
  number={1},
  pages={1--31},
  year={2011},
  publisher={Springer}
}

@article{bauermeister2023functional,
  title={Functional lifting, direct approaches and applications of nonconvex optimization in computer vision},
  author={Bauermeister, Hartmut},
  year={2023}
}

@article{carioni2016convex,
  title={A convex decomposition formula for the Mumford-Shah functional in dimension one},
  author={Carioni, Marcello},
  journal={arXiv preprint arXiv:1610.01846},
  year={2016}
}

@article{chambolle2011first,
  title={A first-order primal-dual algorithm for convex problems with applications to imaging},
  author={Chambolle, Antonin and Pock, Thomas},
  journal={Journal of mathematical imaging and vision},
  volume={40},
  number={1},
  pages={120--145},
  year={2011},
  publisher={Springer}
}

@article{pock2010global,
  title={Global solutions of variational models with convex regularization},
  author={Pock, Thomas and Cremers, Daniel and Bischof, Horst and Chambolle, Antonin},
  journal={SIAM Journal on Imaging Sciences},
  volume={3},
  number={4},
  pages={1122--1145},
  year={2010},
  publisher={SIAM}
}

@article{ye2023cutting,
  title={A Cutting-Plane Method for Sublabel-Accurate Relaxation of Problems with Product Label Spaces},
  author={Ye, Zhenzhang and Haefner, Bjoern and Qu{\'e}au, Yvain and M{\"o}llenhoff, Thomas and Cremers, Daniel},
  journal={International Journal of Computer Vision},
  volume={131},
  number={1},
  pages={346--362},
  year={2023},
  publisher={Springer}
}

@article{meyersmith,
  title={On Smith-Volterra-Cantor sets and their measure},
  author={Meyer, James R},
  journal={url: https://www. jamesrmeyer. com/pdfs/svc-sets-and-measure. pdf}
}

@incollection{whitney1992analytic,
  title={Analytic extensions of differentiable functions defined in closed sets},
  author={Whitney, Hassler},
  booktitle={Hassler Whitney Collected Papers},
  pages={228--254},
  year={1992}
}

@article{michel1994large,
  title={Large deviations for Young measures and statistical mechanics of infinite-dimensional dynamical systems with conservation law},
  author={Michel, Julien and Robert, Raoul},
  year={1994}
}

@phdthesis{2020-PhD-Vogt,
  Author = {Thomas Vogt},
  Title = {Measure-Valued Variational Models with Applications in Image Processing},
  School = {Institute of Mathematics and Image Computing, University of L\"ubeck},
  Year = {2020},
}

@article{chierchia2012epigraphical,
  title={Epigraphical projection and proximal tools for solving constrained convex optimization problems: Part i},
  author={Chierchia, Giovanni and Pustelnik, Nelly and Pesquet, Jean-Christophe and Pesquet-Popescu, B{\'e}atrice},
  year={2012}
}

@article{diamond2016cvxpy,
  author  = {Steven Diamond and Stephen Boyd},
  title   = {{CVXPY}: {A} {P}ython-embedded modeling language for convex optimization},
  journal = {Journal of Machine Learning Research},
  year    = {2016},
  volume  = {17},
  number  = {83},
  pages   = {1--5},
}

@article{strekalovskiy2014convex,
  title={Convex relaxation of vectorial problems with coupled regularization},
  author={Strekalovskiy, Evgeny and Chambolle, Antonin and Cremers, Daniel},
  journal={SIAM Journal on Imaging Sciences},
  volume={7},
  number={1},
  pages={294--336},
  year={2014},
  publisher={SIAM}
}

@inproceedings{laude2016sublabel,
  title={Sublabel-accurate convex relaxation of vectorial multilabel energies},
  author={Laude, Emanuel and M{\"o}llenhoff, Thomas and Moeller, Michael and Lellmann, Jan and Cremers, Daniel},
  booktitle={European conference on computer vision},
  pages={614--627},
  year={2016},
  organization={Springer}
}

@article{agrawal2018rewriting,
  author  = {Agrawal, Akshay and Verschueren, Robin and Diamond, Steven and Boyd, Stephen},
  title   = {A rewriting system for convex optimization problems},
  journal = {Journal of Control and Decision},
  year    = {2018},
  volume  = {5},
  number  = {1},
  pages   = {42--60},
}

@article{venter2010review,
  title={Review of optimization techniques},
  author={Venter, Gerhard},
  year={2010},
  publisher={John Wiley \& Sons Ltd.}
}

@article{goldluecke2013tight,
  title={Tight convex relaxations for vector-valued labeling},
  author={Goldluecke, Bastian and Strekalovskiy, Evgeny and Cremers, Daniel},
  journal={SIAM Journal on Imaging Sciences},
  volume={6},
  number={3},
  pages={1626--1664},
  year={2013},
  publisher={SIAM}
}

@inproceedings{mollenhoff2016sublabel,
  title={Sublabel-accurate relaxation of nonconvex energies},
  author={Mollenhoff, Thomas and Laude, Emanuel and Moeller, Michael and Lellmann, Jan and Cremers, Daniel},
  booktitle={Proceedings of the IEEE Conference on Computer Vision and Pattern Recognition},
  pages={3948--3956},
  year={2016}
}

@article{ishikawa2003exact,
  title={Exact optimization for {Markov} random fields with convex priors},
  author={Ishikawa, Hiroshi},
  journal={IEEE transactions on pattern analysis and machine intelligence},
  volume={25},
  number={10},
  pages={1333--1336},
  year={2003},
  publisher={IEEE}
}

@inproceedings{komodakis2008beyond,
  title={Beyond loose {LP}-relaxations: Optimizing {MRFs} by repairing cycles},
  author={Komodakis, Nikos and Paragios, Nikos},
  booktitle={European conference on computer vision},
  pages={806--820},
  year={2008},
  organization={Springer}
}

@article{komodakis2007approximate,
  title={Approximate labeling via graph cuts based on linear programming},
  author={Komodakis, Nikos and Tziritas, Georgios},
  journal={IEEE transactions on pattern analysis and machine intelligence},
  volume={29},
  number={8},
  pages={1436--1453},
  year={2007},
  publisher={IEEE}
}

@InProceedings{zach12,
author="Zach, Christopher
and Kohli, Pushmeet",
editor="Fitzgibbon, Andrew
and Lazebnik, Svetlana
and Perona, Pietro
and Sato, Yoichi
and Schmid, Cordelia",
title="A Convex Discrete-Continuous Approach for Markov Random Fields",
booktitle="Computer Vision -- ECCV 2012",
year="2012",
publisher="Springer Berlin Heidelberg",
address="Berlin, Heidelberg",
pages="386--399",
isbn="978-3-642-33783-3"
}

@misc{ruder2017overviewgradientdescentoptimization,
      title={An overview of gradient descent optimization algorithms}, 
      author={Sebastian Ruder},
      year={2017},
      eprint={1609.04747},
      archivePrefix={arXiv},
      primaryClass={cs.LG}
}

@article{bouchitte2018duality,
  title={A duality theory for non-convex problems in the calculus of variations},
  author={Bouchitt{\'e}, Guy and Fragal{\`a}, Ilaria},
  journal={Archive for Rational Mechanics and Analysis},
  volume={229},
  number={1},
  pages={361--415},
  year={2018},
  publisher={Springer}
}

@article{lavenant2023lifting,
  title={Lifting functionals defined on maps to measure-valued maps via optimal transport},
  author={Lavenant, Hugo},
  journal={arXiv preprint arXiv:2309.02260},
  year={2023}
}

@Inbook{Vogt2020,
author="Vogt, Thomas
and Strekalovskiy, Evgeny
and Cremers, Daniel
and Lellmann, Jan",
editor="Grohs, Philipp
and Holler, Martin
and Weinmann, Andreas",
title="Lifting Methods for Manifold-Valued Variational Problems",
bookTitle="Handbook of Variational Methods for Nonlinear Geometric Data",
year="2020",
publisher="Springer International Publishing",
address="Cham",
pages="95--119",
isbn="978-3-030-31351-7"
}

@inproceedings{lellmann2013total,
  title={Total variation regularization for functions with values in a manifold},
  author={Lellmann, Jan and Strekalovskiy, Evgeny and Koetter, Sabrina and Cremers, Daniel},
  booktitle={Proceedings of the IEEE International Conference on Computer Vision},
  pages={2944--2951},
  year={2013}
}

@article{vogt2018measure,
  title={Measure-valued variational models with applications to diffusion-weighted imaging},
  author={Vogt, Thomas and Lellmann, Jan},
  journal={Journal of Mathematical Imaging and Vision},
  volume={60},
  number={9},
  pages={1482--1502},
  year={2018},
  publisher={Springer}
}

@inproceedings{schoenemann2009curvature,
  title={Curvature regularity for region-based image segmentation and inpainting: A linear programming relaxation},
  author={Schoenemann, Thomas and Kahl, Fredrik and Cremers, Daniel},
  booktitle={2009 IEEE 12th International Conference on Computer Vision},
  pages={17--23},
  year={2009},
  organization={IEEE}
}

@article{hansen2002relaxation,
  title={Relaxation methods for supervised image segmentation},
  author={Hansen, Michael W and Higgins, William E},
  journal={IEEE Transactions on Pattern Analysis and Machine Intelligence},
  volume={19},
  number={9},
  pages={949--962},
  year={2002},
  publisher={IEEE}
}

@inproceedings{chekuri2001approximation,
  title={Approximation algorithms for the metric labeling problem via a new linear programming formulation.},
  author={Chekuri, Chandra and Khanna, Sanjeev and Naor, Joseph and Zosin, Leonid},
  booktitle={SODA},
  volume={1},
  pages={109--118},
  year={2001}
}

@book{buttazzo2014variational,
  title={Variational Analysis in Sobolev and BV spaces: Applications to PDEs and optimization},
  author={Buttazzo, Giuseppe and Attouch, H and Michaille, G},
  volume={17},
  year={2014}
}

@book{rockafellar1998variational,
  author    = {Rockafellar, R. Tyrrell and Wets, Roger J.-B.},
  title     = {Variational Analysis},
  publisher = {Springer},
  year      = {1998},
  series    = {Grundlehren der mathematischen Wissenschaften},
  volume    = {317},
  doi       = {10.1007/978-3-642-02431-3}
}

@article{young1942generalized,
  title={Generalized surfaces in the calculus of variations},
  author={Young, Laurence Chisholm},
  journal={Annals of mathematics},
  volume={43},
  number={1},
  pages={84--103},
  year={1942},
  publisher={JSTOR}
}

@article{mora2002calibration,
  title={The calibration method for free-discontinuity problems on vector-valued maps},
  author={Mora, Maria Giovanna},
  journal={Journal of Convex Analysis},
  volume={9},
  number={1},
  pages={1--30},
  year={2002},
  publisher={HELDERMANN VERLAG, LANGER GRABEN 13D, 32657 LEMGO, GERMANY}
}

@article{avants2008symmetric,
  title={Symmetric diffeomorphic image registration with cross-correlation: evaluating automated labeling of elderly and neurodegenerative brain},
  author={Avants, Brian B and Epstein, Charles L and Grossman, Murray and Gee, James C},
  journal={Medical image analysis},
  volume={12},
  number={1},
  pages={26--41},
  year={2008},
  publisher={Elsevier}
}

@article{matache2003higher,
  title={Higher-order convex approximations of Young measures in optimal control},
  author={Matache, Ana-Maria and Roub{\'\i}{\v{c}}ek, Tom{\'a}{\v{s}} and Schwab, Christoph},
  journal={Advances in Computational Mathematics},
  volume={19},
  number={1},
  pages={73--97},
  year={2003},
  publisher={Springer}
}

@article{chuzhoy2007hardness,
  title={The hardness of metric labeling},
  author={Chuzhoy, Julia and Naor, Joseph},
  journal={SIAM Journal on Computing},
  volume={36},
  number={5},
  pages={1376--1386},
  year={2007},
  publisher={SIAM}
}

@article{pogodaev2016optimal,
  title={Optimal control of continuity equations},
  author={Pogodaev, Nikolay},
  journal={Nonlinear Differential Equations and Applications NoDEA},
  volume={23},
  number={2},
  pages={21},
  year={2016},
  publisher={Springer}
}

@article{diperna1987oscillations,
  title={Oscillations and concentrations in weak solutions of the incompressible fluid equations},
  author={DiPerna, Ronald J and Majda, Andrew J},
  journal={Communications in mathematical physics},
  volume={108},
  number={4},
  pages={667--689},
  year={1987},
  publisher={Springer}
}

@inproceedings{tartar1979compensated,
  title={Compensated compactness and applications to partial differential equations},
  author={Tartar, Luc},
  booktitle={Nonlinear analysis and mechanics: Heriot-Watt symposium},
  volume={4},
  pages={136--212},
  year={1979}
}

@inproceedings{ball2005version,
  title={A version of the fundamental theorem for Young measures},
  author={Ball, John M},
  booktitle={PDEs and Continuum Models of Phase Transitions: Proceedings of an NSF-CNRS Joint Seminar Held in Nice, France, January 18--22, 1988},
  pages={207--215},
  year={2005},
  organization={Springer}
}

@article{prokhorovstheorem,
author = {Prokhorov, Yu. V.},
title = {Convergence of Random Processes and Limit Theorems in Probability Theory},
journal = {Theory of Probability \& Its Applications},
volume = {1},
number = {2},
pages = {157-214},
year = {1956}
}

@misc{mityagin2015zerosetrealanalytic,
      title={The Zero Set of a Real Analytic Function}, 
      author={Boris Mityagin},
      year={2015},
      eprint={1512.07276},
      archivePrefix={arXiv},
      primaryClass={math.CA}
}

@article{houchmandzadeh2020hamilton,
  title={The Hamilton--Jacobi equation: an alternative approach},
  author={Houchmandzadeh, Bahram},
  journal={American Journal of Physics},
  volume={88},
  number={5},
  pages={353--359},
  year={2020},
  publisher={AIP Publishing}
}

@inproceedings{Butler:ECCV:2012,
title = {A naturalistic open source movie for optical flow evaluation},
author = {Butler, D. J. and Wulff, J. and Stanley, G. B. and Black, M. J.},
booktitle = {European Conf. on Computer Vision (ECCV)},
editor = {A. Fitzgibbon et al. (Eds.)},
series = {Part IV, LNCS 7577},
pages = {611--625},
year = {2012}
}

@article{harvey1982calibrated,
  title={Calibrated geometries},
  author={Harvey, Reese and Lawson, H Blaine},
  year={1982}
}

@inproceedings{pock2009convex,
  title={A convex relaxation approach for computing minimal partitions},
  author={Pock, Thomas and Chambolle, Antonin and Cremers, Daniel and Bischof, Horst},
  booktitle={2009 IEEE conference on computer vision and pattern recognition},
  pages={810--817},
  year={2009},
  organization={IEEE}
}

@article{federer1974real,
  title={Real flat chains, cochains and variational problems},
  author={Federer, Herbert},
  journal={Indiana University Mathematics Journal},
  volume={24},
  number={4},
  pages={351--407},
  year={1974},
  publisher={JSTOR}
}

@article{carstensen2000numerical,
  title={Numerical approximation of young measures in non-convex variational problems},
  author={Carstensen, Carsten and Roub{\'\i}{\v{c}}ek, Tom{\'a}{\v{s}}},
  journal={Numerische Mathematik},
  volume={84},
  number={3},
  pages={395--415},
  year={2000},
  publisher={Springer}
}

@inproceedings{mollenhoff2019lifting,
  title={Lifting vectorial variational problems: a natural formulation based on geometric measure theory and discrete exterior calculus},
  author={Mollenhoff, Thomas and Cremers, Daniel},
  booktitle={Proceedings of the IEEE/CVF Conference on Computer Vision and Pattern Recognition},
  pages={11117--11126},
  year={2019}
}

@article{agmon54,
    author = {S. Agmon},
    title = {The Relaxation Method for Linear Inequalities.},
    journal = {Canadian Journal of Mathematics.},
    year = {1954}
}

@misc{safko2002classical,
  title={Classical mechanics},
  author={Safko, JL and Goldstein, Herbert and Poole, C},
  year={2002},
  publisher={Pearson Education, Inc}
}

@article{joas2009classical,
  title={The classical roots of wave mechanics: Schr{\"o}dinger's transformations of the optical-mechanical analogy},
  author={Joas, Christian and Lehner, Christoph},
  journal={Studies in History and Philosophy of Science Part B: Studies in History and Philosophy of Modern Physics},
  volume={40},
  number={4},
  pages={338--351},
  year={2009},
  publisher={Elsevier}
}
\end{document}